\pdfoutput=1
\documentclass[11pt]{article}
\usepackage[preprint]{acl}
\usepackage{etoolbox}
\usepackage{times,latexsym,anyfontsize}
\usepackage[T1]{fontenc}
\usepackage[utf8]{inputenc}
\usepackage{amsmath,amssymb,amsthm}
\usepackage{array,graphicx,booktabs,xcolor,colortbl,tabularx,microtype,multirow,enumitem}
\definecolor{gotbg}{HTML}{EBF5F8}
\definecolor{refbg}{HTML}{F4F5F7}
\definecolor{posc}{HTML}{1B6B3A}
\definecolor{negc}{HTML}{A62626}
\newcommand{\ci}[1]{\,\textcolor{black!55}{\fontsize{6.5}{7.5}\selectfont[#1]}}
\newcommand{\algcom}[1]{\hfill\textcolor{black!45}{\fontsize{6.8}{7.8}\selectfont\itshape$\triangleright$\,#1}}
\newcommand{\algnum}[1]{\textcolor{black!45}{\fontsize{6.8}{7.8}\selectfont#1}}
\usepackage{tcolorbox,fvextra,multicol,needspace}
\newtcolorbox{casebox}[1][]{colback=black!3,colframe=black!40,boxrule=.35pt,arc=0pt,
  left=4pt,right=4pt,top=3pt,bottom=3pt,boxsep=1pt,#1}
\DeclareUnicodeCharacter{2264}{\ensuremath{\leq}}
\newtheorem{proposition}{Proposition}

\newcommand{\E}{\mathbb E}
\newcommand{\KL}{\mathrm{KL}}

\newcommand{\papertitle}{Homogenization Without Repetition \texorpdfstring{\\}{}in Verifiable LLM Post-Training}
\hypersetup{
  pdftitle={Homogenization Without Repetition in Verifiable LLM Post-Training},
  pdfauthor={Ziyue Kang, Nan Nan, Tianle Song, Xuzheng He, Wei Xue, Xiaohong Guan, Chenhao Lin}
}
\ifdefined\titlebox\fi
\title{\papertitle}
\newcommand{\affiliationfont}{\normalfont\fontsize{10.0}{11.8}\selectfont}
\newcommand{\contactfont}{\normalfont\ttfamily\fontsize{9.8}{11.2}\selectfont}
\ifcsname lx@tag\endcsname
  \newcommand{\correspondingmark}{}
  \newcommand{\correspondingnote}{\begin{center}\textit{Corresponding author}\enspace Nan Nan\end{center}}
\else
  \newcommand{\correspondingmark}{\footnotemark[1]}
  \newcommand{\correspondingnote}{%
    \begingroup
    \renewcommand{\thefootnote}{\fnsymbol{footnote}}%
    \footnotetext[1]{Corresponding author.}%
    \endgroup}
\fi
\author{
  \normalfont\textbf{Ziyue Kang}\textsuperscript{1,2}\quad
  \textbf{Nan Nan}\textsuperscript{1,2,3,\,}\correspondingmark\quad
  \textbf{Tianle Song}\textsuperscript{3}\quad
  \textbf{Xuzheng He}\textsuperscript{5} \\[2pt]
  \normalfont\textbf{Wei Xue}\textsuperscript{1,2,3}\quad
  \textbf{Xiaohong Guan}\textsuperscript{1,2,3,4}\quad
  \textbf{Chenhao Lin}\textsuperscript{1,2,3} \\[5pt]
  \affiliationfont \textsuperscript{1}\,Frontier Institute of Science and Technology, Xi'an Jiaotong University, Xi'an, China \\
  \affiliationfont \textsuperscript{2}\,Interdisciplinary Research Center of Frontier Science and Technology, Xi'an Jiaotong University, Xi'an, China \\
  \affiliationfont \textsuperscript{3}\,MOE KLINNS Lab, Faculty of Electronic and Information Engineering, Xi'an Jiaotong University, Xi'an, China \\
  \affiliationfont \textsuperscript{4}\,Center for Intelligent and Networked Systems, Tsinghua University, Beijing, China \\
  \affiliationfont \textsuperscript{5}\,Central Conservatory of Music, Beijing, China \\[4pt]
  \contactfont kangziyue@stu.xjtu.edu.cn, nan.nan@xjtu.edu.cn
}
\setlist{nosep,leftmargin=*}
\AtBeginDocument{\lefthyphenmin=4\righthyphenmin=4\hyphenpenalty=800\exhyphenpenalty=400}
\let\aclrunin\paragraph
\renewcommand{\paragraph}[1]{\aclrunin[#1]{\mbox{#1}\nobreak\hspace{0pt plus .22em minus .4em}\nobreak}}
\makeatletter
\newcommand{\rowband}[1]{\rlap{\color{#1}\vrule width\linewidth height\ht\@arstrutbox depth\dp\@arstrutbox}}
\makeatother
\begin{document}
\ifcsname lx@tag\endcsname\else
\NewCommandCopy{\aclLinkedRef}{\ref}
\RenewDocumentCommand{\ref}{s m}{\aclLinkedRef{#2}}
\fi
\maketitle
\correspondingnote
\begin{abstract}
Homogenization and knowledge collapse persist in large language models even when answers are valid and distinct.
When many answers pass the same checks, models can repeat a choice without repeating an answer.
Seven distinct melodies can miss the same low note. Eight correct programs can all build a table when one formula suffices.
Binary rewards can lock in such choices by scoring all passes alike.
On 41 rhythms, melody uniqueness rises from 49.0\% with binary training to 98.2\% with its Kullback--Leibler (KL)-regularized variant. Across six traditions, pooled pitch coverage rises just 0.47 percentage points (pp).
To break this lock-in, we introduce \textbf{Group Unbalanced Optimal Transport (GroupOT)}. Similar passes compete for credit against unlabeled human references.
Against matched-KL binary training, GroupOT gains 6.30~pp in pooled pitch coverage. On 120 held-out Python tasks, it gains 8.06~pp in structural coverage and 4.86~pp in Pass@1.
Per-prompt coverage gains persist after deduplication and matching pass counts.
When neither policy repeats a passing melody, the post-hoc pitch coverage gain is 4.75~pp.
In blind comparisons, listeners favored GroupOT for melodic variety overall. Human references reveal which alternatives a group misses and guide post-training toward a broader set of valid answers.
\end{abstract}

\section{Introduction}\label{sec:1}
\begin{figure}[tb!]\centering
\includegraphics[width=\columnwidth]{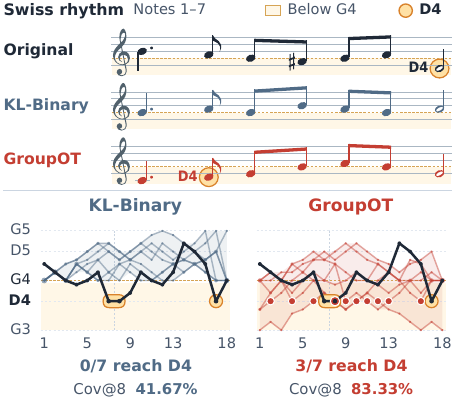}
\caption{Both policies yield seven distinct Qwen3-8B passes on one Swiss rhythm. GroupOT doubles pitch coverage ($\beta{=}.005$, $T{=}.6$).}\label{fig:fig_teaser_two_layer}
\end{figure}

When a task has one correct answer, consistency is a virtue. When many answers work, a default that serves one user well can narrow the choices a whole community sees. Large language models (LLMs) can offer each writer several suggestions yet steer many writers toward the same few ideas \citep{PadmakumarHe2024,DoshiHauser2024,ArtificialHivemind}.

Counting duplicates misses this form of homogenization. In Figure~\ref{fig:fig_teaser_two_layer}, KL-regularized binary training (\emph{KL-Binary}) yields seven distinct, valid melodies. All seven open on G4--A4 and stay at or above G4, missing the original tune's repeated low D4.
The model repeats a choice without repeating a melody.

In code, eight passing programs build the same table even though a closed form suffices (Figure~\ref{fig:fig3_scaling_and_retention}b).
Verbalized sampling \citep{VerbalizedSampling} and multi-answer reinforcement learning \citep{pmlr-v306-puri26a} can elicit alternatives within one response. We study \emph{lock-in} across independent draws. Why can homogenization persist without repetition? Can post-training reduce it?

Higher temperatures can trade validity for variety. In reinforcement learning with verifiable rewards (RLVR) \citep{GRPO}, binary scores tell us which answers pass. Diversity bonuses \citep{GAPO,YaoDiversity,DIVER} measure how they differ. We ask which human alternatives the group still misses. Supervised fine-tuning (SFT) uses paired targets. We use human examples without per-draw targets.

In open-ended writing, variety can reflect shifts in quality. Math studies infer strategies from traces \citep{Lee2026}. Synthetic tasks supply mode labels \citep{ModeBench}. We pair deterministic checks with held-out human references in Folk-Scale, built from Essen melodies, and Python problems from APPS \citep{APPS}. Closed APIs can reveal shared defaults in outputs. Open weights let us match updates, inspect chain-of-thought (CoT) traces and test retention.

The value of a passing answer depends on what the others already cover. In \textbf{Group Unbalanced Optimal Transport (GroupOT)}, similar passes compete for shared references, so reaching an overlooked region can earn more credit.

\begin{itemize}[leftmargin=1.15em,topsep=3pt,itemsep=2.5pt]
\item \textbf{Homogenization without repetition.}
KL-Binary ($\beta{=}.002$) lifts uniqueness from 49.0\% to 98.2\% on 41 rhythms. Matched pitch coverage rises 6.89~pp within 124 rhythms but just 0.47~pp when pooled by tradition.
\item \textbf{Centered transport credit.}
We show how the KL-regularized binary optimum preserves relative preferences among passes and derive a reward that can distinguish their contributions even when all pass.
\item \textbf{Where coverage gains come from.}
GroupOT's equal-pass gains over KL-Binary come mainly from extra draws on pitch (65\%) and one random pass on APPS (81\%). Accuracy on four benchmarks stays within 0.81~pp of initial levels.
\end{itemize}

\section{Related Work}\label{sec:2}
\paragraph{Homogenization and human coverage.}
AI can blur cultural nuances in writing \citep{Agarwal2025} and narrow collective diversity at scale \citep{Nguyen2026Collective}. Homogeneous candidates can hinder pluralistic alignment \citep{Sorensen2024Pluralistic,Zhang2026Community}.
Models can converge on the same error \citep{Kim2025Errors} or the same valid solution \citep{HouTang2026}. \citet{Kirsten2026} measure coverage of valid answers.
Generated code can span fewer algorithms than human code \citep{Wu2025Monoculture,lee-etal-2025-diversely}. \citet{Lu2025Code} elicit alternatives by adding constraints.
With APPS prompts fixed and pass counts matched, which human code structures still go unseen?

\paragraph{Verifiable alignment and monoculture.}
Quality control can reduce variety \citep{Lake2025}. Recursive training can erode rare patterns \citep{RecursiveModelCollapse}. RLVR can favor fewer strategies \citep{YueRLVR,ModeBench}. The KL-regularized binary optimum preserves odds among passes \citep{MARA,KLRegularizedControl}. When all pass, binary advantages vanish \citep{GRPO,DrGRPO}.

\paragraph{Human support and optimal transport.}
Ref\-er\-ence-free rewards include GAPO, DAPO-Div and DIVER \citep{GAPO,YaoDiversity,DIVER}. JPlag penalties target code overlap \citep{lebronnec2027aaai}.
Cue-GRPO favors rare correct strategies \citep{CueGRPO}. SetPO and GCPO reward marginal gains in group diversity \citep{pmlr-v306-li26jk,GCPO}.
GAIL and VARL use discriminators \citep{GAIL,damani2026right}. OP-GRPO rewards coverage within one response \citep{fu2026overton}.
Optimal transport matches unlabeled references in feature space \citep{OTR}, while balanced transport fixes uniform source marginals.
Unbalanced optimal transport (UOT) \citep{UnbalancedSinkhorn} relaxes marginals so GroupOT jointly matches passes to human references and credits each by transported mass.

\section{Preliminaries}\label{sec:prelim}
\paragraph{Verifiable RLVR setup.}
For a prompt $x$, let $S_x=\{y:V(x,y)=1\}$ be outputs passing verifier $V$, comparing open-weight $\pi_0$ with post-trained $\pi_\theta$ under fixed decoding.
Suppressing $x$ in policy arguments, a pass ($y\in S_x$) earns $r_+=1$ and a failure $r_-<1$ under KL weight $\beta\ge0$:
\begin{equation}\label{eq:rlvr}
 \max_{\pi}\bigl\{\E_{y\sim\pi}[r(y)]-\beta\,\KL(\pi\Vert\pi_0)\bigr\}.
\end{equation}
For $G$ draws $\{y_i\}_{i=1}^G$ with rewards $r_i$, mean $\bar r$, and standard deviation (SD) $s_r$, SD-scaled advantage is $A_i=(r_i-\bar r)/(s_r+\eta)$, $\eta>0$ \citep{GRPO}.
\begin{figure*}[tb!]\centering
\includegraphics[width=\textwidth]{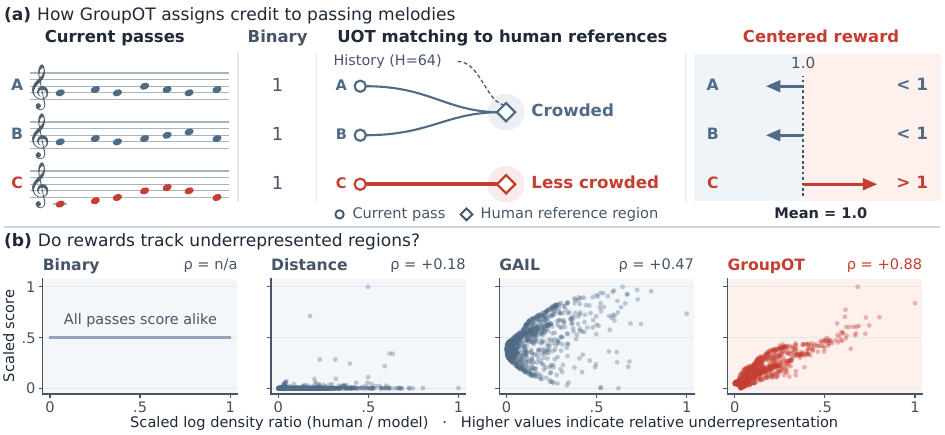}
\caption{GroupOT matches current passes and history to human references and centers rewards over current passes (a, schematic). Credit tracks the log density ratio more closely than distance does (b, 785 Llama passes in CLaMP~3).}\label{fig:fig_method_vtransport}
\end{figure*}

\paragraph{Uniqueness, coverage, and budgets.}
\emph{Unique} is $|\mathrm{uniq}(\mathcal V)|/|\mathcal V|$ per prompt, using exact MIDI pitch sequences for music. \emph{Vendi} is $\exp(-\sum_i \mu_i\log\mu_i)$ over kernel eigenvalues $\mu_i$ \citep{VendiScore}.
Given $n_{\rm ref}$ held-out references $\{v_j\}$ with $\ell$th-neighbor radii $R_j$ ($\ell{=}\min(5,n_{\rm ref}{-}1)$), \emph{coverage} is $\frac{1}{n_{\rm ref}}\sum_j\mathbb I[\min_{y\in\mathcal V}d(\phi(y),v_j){<}R_j]$ \citep{DensityCoverage,Yang2026}.
For $N{=}8$ draws, $1{-}\binom{N-t}{k}/\binom{N}{k}$ \citep{HumanEval} gives Pass@$k$ ($t$ passes) and Cov@$k$ ($t_j$ hits per ball).

\section{Problem Setting}\label{sec:3}
\paragraph{Testbed construction.}
For \emph{Folk-Scale}, we extract one 4- or 8-bar passage per selected Essen work across eight traditions \citep{Essen}. Given the rhythm, scale constraints and final pitch class, models supply the pitches (Box~1). The 11 rules leave the Swiss tune's low D4 optional.
For \emph{APPS} \citep{APPS}, we scan human Python solutions in hash order and select the first 15 with distinct syntax trees. We keep a problem if all 15 pass its tests. We use 100 training, 60 selection and 120 held-out problems (Appendices~\ref*{sec:appC},~\ref*{sec:controls} and~\ref*{sec:impl}).

\begin{table}[tb!]
\begin{casebox}[title={\textbf{Box 1}\quad Task Prompt Formats (verbatim in App.~\ref*{sec:appB})},colbacktitle=black!7,coltitle=black,fonttitle=\fontsize{7.4}{8.4}\selectfont,toptitle=1.5pt,bottomtitle=1.5pt,titlerule=0.35pt]\fontsize{7.2}{8.4}\selectfont\raggedright
\textbf{Folk-Scale (abridged):}
``\emph{Compose a traditional \{tradition\} folk melody on the given \{len\}-note rhythm. Constraints: scale \{mode\} (core pitch classes; $\le$\{cap\} out-of-scale); end on \{finalis\}; C3--C6, span $\le$\{span\}, $\ge 4$ pitch classes, no pitch $\ge 50\%$; no leap $>12$ or tritone, leaps $>7$ change direction. Return ONLY \texttt{\{"melody":[...]\}}. Rhythm: [[start, dur], \ldots]}''\\[2pt]
\textbf{APPS:} Full problem statement, I/O specification, and examples, ending with ``\emph{Return only Python code.}''
\end{casebox}
\end{table}

\paragraph{Testbed selection.}
\begin{figure*}[tb!]\centering
\includegraphics[width=\textwidth]{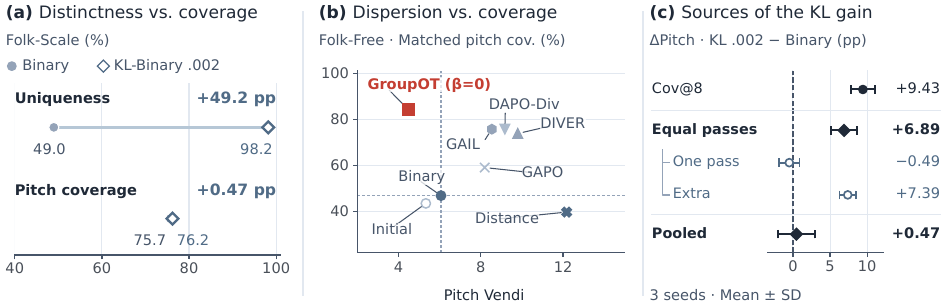}
\caption{In (a,c), the ``KL gain'' compares KL-Binary ($\beta{=}.002$) with Binary (three seeds, mean $\pm$ SD). Learning rate and advantage scaling also vary (App.\ Table~\ref*{tab:impl-hyperparams}). (a) Unique rises 49.2~pp on 41 rhythms, pooled pitch coverage 0.47~pp across six traditions. (b) Folk-Free uses all passes for pitch Vendi and matched counts for coverage. (c) One random pass and extra passes split the equal-pass gain on 124 rhythms.}\label{fig:fig1_collapse_anatomy}
\end{figure*}

Why melodies and programs? Both offer deterministic checks, human alternatives and measurable structure. We can measure coverage without mode labels or LLM judges (App.~\ref*{sec:testbed-rationale}). We draw eight answers per prompt (137 test rhythms, 180 coding problems). We also test Folk-Free, lead sheets and Bach chorales \citep{Music21,POP909}. NoveltyBench tracks retention \citep{NoveltyBench}.

\paragraph{Representations and reporting.}
On music, \emph{pitch} combines interval 1-/2-grams with pitch classes relative to each melody's most frequent pitch class. Pitch coverage thus tracks transposition-invariant human neighborhoods. \emph{Melody} captures contour and four-step motifs. Frozen \emph{CLaMP~3} \citep{CLaMP3} supplies 768-D embeddings.
For code, we train on log-count abstract syntax tree (AST) features and evaluate complexity, library use and statement transitions on raw code (L0) and after wrapper removal and input normalization (L2, App.~\ref*{sec:appH}).
For 660 complete music records across eight cohorts, median within-cohort $|\rho|$ is $.770$ among dispersion metrics and $.408$ between dispersion and local support (coverage and density, App.\ Figure~\ref*{fig:figA1_metric_validity_dose}b).
\emph{Uncond.} fixes draw counts, \emph{Matched} equalizes pass counts, and \emph{All valid} retains every pass. We also report CLaMP~3 Fr\'echet distance (FD), RBF $\Delta\mathrm{MMD}^2$ and $\Delta$Jaccard.

\section{Methodology}\label{sec:4}
\subsection{Limits of Binary Rewards}
\paragraph{Binary-reward observation.}
For $\beta>0$ and $p_0=\pi_0(S_x)>0$, the Gibbs optimum $\pi^*(y)\propto\pi_0(y)e^{r(y)/\beta}$ scales all passes equally \citep{KLRegularizedControl}.
Conditioning gives
\begin{gather}
 \pi^*(\cdot\mid S_x) = \pi_0(\cdot\mid S_x), \label{eq:cond_prior}\\
 \pi^*(S_x) = \Bigl[1 + \tfrac{1-p_0}{p_0}\exp\!\bigl(-\tfrac{r_+ - r_-}{\beta}\bigr)\Bigr]^{-1}. \label{eq:pass_prob}
\end{gather}
Thus $\pi^*(B)\le\pi_0(B\mid S_x)$ for $B\subseteq S_x$: the KL optimum of Eq.~\eqref{eq:rlvr} preserves initial narrowing among passes \citep{MARA}.

When all draws pass, the verifier falls silent. With $r_i=\bar r=1$ and $s_r=0$, reward advantages vanish even for $\eta>0$, leaving only the KL gradient. Under unscaled advantages \citep{DrGRPO}, bonuses $\delta_i$ yield $A_i=\delta_i-\bar\delta$.
What is left to reward when every answer passes?

\subsection{GroupOT: Centered Transport Credit}
The value of a pass depends on what the group already contains. In Figure~\ref{fig:fig_method_vtransport}a, similar answers split nearby reference mass. Balanced OT fixes source marginals, so GroupOT uses UOT over passes and history.

Under feature map $\phi$, current passes $\mathcal V=\{i:y_i\in S_x\}$ and FIFO history $\mathcal H$ of size $H$ form $n=|\mathcal U|$ source features $u_i\in\mathcal U$ with uniform mass $a_i=1/n$, matched to $m=|\mathcal R|$ reference features $v_j\in\mathcal R$ with $b_j=1/m$.
Costs scale squared distance as $C_{ij}=\|u_i-v_j\|_2^2/\kappa$ (median $\kappa$ per tradition on music, per problem on APPS; App.~\ref*{sec:impl}); defaults use $\varepsilon{=}.05$, $\tau{=}1$, 300 log-Sinkhorn steps, $r_-{=}-1$ on folk, $0$ on APPS.
Over nonnegative transport plans $P\in\mathbb{R}_{\ge0}^{n\times m}$ with marginals $q=P\mathbf{1}$, $s=P^\top\mathbf{1}$, generalized KL $h(d,e)=\sum_j[d_j\log(d_j/e_j)-d_j+e_j]$, and $\varepsilon,\tau>0$, minimize
\begin{equation}\label{eq:uot}
 \begin{aligned}
 J(P) &= \langle C, P \rangle + \varepsilon\, h(P, \mathbf{1}) \\
      &\quad + \tau\bigl[h(q, a) + h(s, b)\bigr].
 \end{aligned}
\end{equation}
\begin{proposition}[Centered UOT marginal credit]\label{prop:credit}
Row mass determines marginal credit; centering preserves valid credit differences and fixes mean valid reward at one before outer clipping.
\end{proposition}
\begin{proof}
For positive masses and $\varepsilon,\tau>0$, Eq.~\eqref{eq:uot} is strictly convex in $P$, so $P^*$ is unique \citep{UnbalancedSinkhorn}.
Varying $a_i$ at fixed $C,b,P$ affects only $\tau h(q,a)$, with $\partial_{a_i}[\tau h(q,a)]=\tau(1-q_i/a_i)$.
By the envelope theorem \citep{EnvelopeTheorem}, $-\tau^{-1}\partial_{a_i}J^*=q_i^*/a_i-1$ for $J^*=\min_{P\ge0}J(P)$ and $q^*=P^*\mathbf{1}$.
Clipping and centering for $i\in\mathcal V$ with credit weight $w>0$ gives:
\begin{equation}\label{eq:credit}
\begin{aligned}
 c_i &= \operatorname{clip}\!\bigl(q_i^*/a_i - 1,\,-1,\,1\bigr),\\
 r_i &= 1 + w(c_i - \bar c),\qquad A_i = r_i - \bar r.
\end{aligned}
\end{equation}
At fixed history, projecting onto $\{\delta a:\sum_{i\in\mathcal V}\delta a_i=0\}$ subtracts the mean; after clipping, $c_i-\bar c$ ($\bar c=|\mathcal V|^{-1}\sum_{i\in\mathcal V}c_i$) gives $\E_{\mathrm{Unif}(\mathcal V)}[r_i]=1$ and $A_i-A_j=w(c_i-c_j)$ for $i,j\in\mathcal V$.
\end{proof}
Similar passes compete for nearby reference mass. A pass that reaches an undercovered region at low transport cost can earn a larger share. After centering, passes with $c_i>\bar c$ earn a bonus.
When $|\mathcal V|{=}1$, Algorithm~1 falls back to pure binary verification, protecting early validity until multiple passes activate transport credit.

For uniform $a,b$, Eq.~\eqref{eq:uot} scales $P^*$ relative to $h(P,ab^\top)$ by $(nm)^{\varepsilon/(\varepsilon+2\tau)}$ and rescales gradients $\tau\to\tau{+}\varepsilon$; on APPS ($r_-{=}0$), clipping $c_i{-}\bar c$ to $[-.95,.95]$ keeps passes positive (Appendices~\ref*{sec:appA},~\ref*{sec:appF}, and~\ref*{sec:impl}).

\begin{table}[tb!]
\fontsize{7.5}{8.9}\selectfont\raggedright
\setlength{\tabcolsep}{0pt}
\begin{tabularx}{\linewidth}{@{}r@{\hspace{5pt}}X@{}}
\toprule
\multicolumn{2}{@{}l}{\textbf{Algorithm 1}\quad GroupOT Online RLVR Update Step}\\
\midrule
\multicolumn{2}{@{}p{\linewidth}@{}}{\textbf{Require:}\; prompt $x$, policy $\pi_\theta$, anchor $\pi_0$, verifier $V$, map $\phi$, references $\mathcal R$, FIFO history $\mathcal H$ (size $H$), $G, r_-, w, \beta$.}\\
\midrule
\algnum{1:} & Sample $\{y_i\}_{i=1}^G \sim \pi_\theta(\cdot\mid x)$; $\mathcal V \leftarrow \{i : V(x,y_i)=1\}$.\\
\algnum{2:} & $r_i \leftarrow \mathbb{I}[i\in\mathcal V] + r_-\mathbb{I}[i\notin\mathcal V]$; $\mathcal F \leftarrow (\phi(y_i))_{i\in\mathcal V}$. \algcom{binary reward}\\
\algnum{3:} & \textbf{if}\; $|\mathcal V| \ge 2$ \;\textbf{then} \algcom{require $\ge 2$ passes}\\
\algnum{4:} & \quad $\mathcal U \leftarrow \operatorname{concat}(\mathcal F,\mathcal H)$;\; compute cost $C$ against $\mathcal R$.\\
\algnum{5:} & \quad Solve Eq.~\eqref{eq:uot} by log-Sinkhorn;\; $q^* \leftarrow P^*\mathbf{1}$. \algcom{UOT marginals}\\
\algnum{6:} & \quad Update $r_i$ ($i\in\mathcal V$) via Eq.~\eqref{eq:credit}, clipping $c_i{-}\bar c$ to $[-.95,.95]$ if $r_-{=}0$.\\
\algnum{7:} & \textbf{end if}\\
\algnum{8:} & Push $\mathcal F$ to $\mathcal H$ (keep newest $H$); $A_i \leftarrow r_i - \bar r$; step $\pi_\theta$ with $\beta\,\KL(\pi_\theta\Vert\pi_0)$.\\
\bottomrule
\end{tabularx}
\end{table}
\subsection{Feature Maps and Credit Validation}\label{sec:features}
Folk rhythms share references by tradition, so earlier melodies inform later groups ($H{=}64$). APPS pools are problem-specific, so we use current passes ($H{=}0$) and up to 26 log-count AST features. Transfer tests use Melody, frozen CLaMP~3 and independent code features. Ablations train with CLaMP~3. Inference uses only the prompt.

Offline, credit tracks the 2D CLaMP~3 log density ratio ($\rho{=}+.88$, Figure~\ref{fig:fig_method_vtransport}b).

Which pass would the group miss most? We delete each pass in turn. On fixed GroupOT draws, pitch credit tracks coverage loss (pooled $\rho{=}.430$ on Pitch, $.064$ on CLaMP~3). Removing its top choice costs 8.63~pp versus 4.66~pp for cosine distance, a gap of $3.97\,[2.38,5.92]$~pp.
On APPS, AST credit and L2 loss use disjoint references (mean within-group $\rho{=}.402$). Removing the top pass costs 1.91~pp more than random removal (App.\ Table~\ref*{tab:apps-loo-coupling}). How far do gains travel beyond the training features?

\section{Experiments}\label{sec:5}
\begin{table}[tb!]
\centering\fontsize{6.5}{7.8}\selectfont
\setlength{\tabcolsep}{1.8pt}\renewcommand{\arraystretch}{1.07}
\caption{Initial models (8 draws/prompt; 137 folk, 131 lead-sheet). Valid: passes/1,096; Pass@1/Macro: overall/8-trad.\ valid (\%); Pitch: hist.\ cov.\ (\%); Vendi: dispersion; $\hat{\gamma}$: sharpening.}
\label{tab:tab1_7model_diagnosis}
\begin{tabularx}{\linewidth}{@{}Xrrr@{\hspace{4pt}}rrr@{\hspace{4pt}}r@{}}
\toprule
 & \multicolumn{3}{c@{\hspace{4pt}}}{Folk Uncond.} & \multicolumn{3}{c@{\hspace{4pt}}}{Folk All valid} & \multicolumn{1}{c@{}}{Lead}\\
\cmidrule(r{4pt}){2-4}\cmidrule(r{4pt}){5-7}\cmidrule(l{0pt}){8-8}
Model & Valid$\uparrow$ & Pass@1$\uparrow$ & Macro$\uparrow$ & Pitch$\uparrow$ & Vendi$\uparrow$ & $\hat{\gamma}$ & Pass@1$\uparrow$ \\
\midrule
Qwen3-4B & 65 & 5.93 & 8.29 & 31.01 & 2.401 & 1.661 & 2.86 \\
\rowcolor{refbg} Qwen3-8B & 22 & 2.01 & 2.89 & 44.55 & 3.363 & 1.126 & 18.99 \\
Qwen3-14B & 296 & 27.01 & 33.03 & 34.73 & 2.563 & 1.543 & 39.12 \\
Qwen3.6-35B & 429 & 39.14 & 44.93 & 57.82 & 2.898 & 1.690 & \textbf{74.81} \\
\addlinespace[2pt]Gemma-3-12B & 386 & 35.22 & 42.12 & 65.00 & 3.722 & 1.170 & 3.63 \\
Llama-3.1-8B & 56 & 5.11 & 7.60 & 74.63 & 3.996 & 0.991 & 0.19 \\
Ministral-3-8B & 54 & 4.93 & 6.68 & 66.54 & 3.926 & 0.960 & 0.00 \\
\bottomrule
\end{tabularx}
\end{table}

\subsection{Collapse Despite Distinct Outputs}\label{sec:observations}
Does higher validity bring more human alternatives within reach?
\paragraph{Initial policies.}
We test seven models \citep{Qwen3,Qwen36,Gemma3,Llama3,Ministral3}. Qwen lead-sheet validity rises from 2.86\% at 4B to 74.81\% at 35B, yet 35B covers just 9.04\% of pitch neighborhoods (App.~\ref*{sec:controls}).
Its macro folk validity hits 44.93\% in Table~\ref{tab:tab1_7model_diagnosis}, with sharpening $\hat{\gamma}=1.690$ fitted via $p_\gamma(z)\propto p_{\rm ref}(z)^\gamma$ on interval bigrams so $\hat{\gamma}>1$ tracks concentration.

\paragraph{Do traces match outputs?}
\begin{figure}[tb!]\centering
\includegraphics[width=\columnwidth]{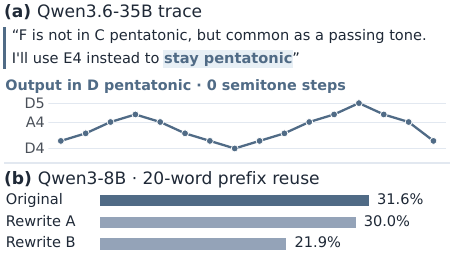}
\caption{Qwen3.6-35B rejects F4 while drafting in C pentatonic and outputs transposed D pentatonic (a). For Qwen3-8B (b), we compare the first 20 words within each wording (40 prompts each, 958/960 draws truncated).}\label{fig:fig_sec3_prompt_think_notes}
\end{figure}

\begin{table}[tb!]
\centering\fontsize{6.8}{7.5}\selectfont
\setlength{\tabcolsep}{1.0pt}\renewcommand{\arraystretch}{1.08}
\caption{Folk-Scale (mean$\pm$SD, \% except Vendi/FD, suffix $\beta$, best RLVR in bold). Pass@1/Pitch Cov@8 use 137/124 rhythms. Unique matches 179 passes on 41 rhythms. Pitch/Melody match 43 across six traditions, Novel Pitch 43 after filtering, CLaMP~3 coverage 47. Vendi uses CLaMP~3 and FD all passes.}
\label{tab:tab3_folk_v3_v2}
\begin{tabular*}{\linewidth}{@{\extracolsep{\fill}}lrrrrr@{}}
\toprule
 & \multicolumn{1}{c}{Uncond.} & \multicolumn{4}{c@{}}{Matched equal valid draws}\\
\cmidrule(r{1.5pt}){2-2}\cmidrule(l{1.5pt}){3-6}
Folk-Scale & Pass@1$\uparrow$ & Unique$\uparrow$ & Pitch$\uparrow$ & Melody$\uparrow$ & Vendi$\uparrow$ \\
\midrule
\multicolumn{6}{@{}l}{\itshape Verifier-only RLVR}\\
Binary & \textbf{53.4$\boldsymbol{\pm}$3.5} & 49.0$\pm$2.9 & 75.7$\pm$2.6 & 81.6$\pm$13.1 & 4.26$\pm$.35 \\
DIVER & 46.5$\pm$5.0 & 71.4$\pm$6.9 & 69.3$\pm$0.7 & \textbf{94.4$\boldsymbol{\pm}$5.5} & 5.67$\pm$.64 \\
KL-Binary $.002$ & 51.4$\pm$4.8 & 98.2$\pm$1.3 & 76.2$\pm$0.7 & 84.5$\pm$6.1 & 5.26$\pm$.86 \\
\textbf{KL-Binary}\ $.005$ & 40.9$\pm$2.9 & 96.5$\pm$4.4 & 77.1$\pm$3.6 & 82.5$\pm$0.7 & 5.76$\pm$.20 \\\addlinespace[2pt]
\multicolumn{6}{@{}l}{\itshape Reference-aware / supervised}\\
GroupOT $.002$ & 49.7$\pm$5.3 & 96.4$\pm$5.1 & 80.3$\pm$4.8 & 85.5$\pm$7.7 & 5.13$\pm$.84 \\
\rowband{gotbg}\textbf{GroupOT}\ $.005$ & 42.4$\pm$1.1 & \textbf{99.8$\boldsymbol{\pm}$0.3} & \textbf{83.4$\boldsymbol{\pm}$0.7} & 83.0$\pm$2.1 & \textbf{6.06$\boldsymbol{\pm}$.08} \\
\rowband{refbg}Human SFT & 54.2$\pm$0.4 & 98.5$\pm$0.4 & 95.1$\pm$0.3 & 96.6$\pm$1.0 & 5.81$\pm$.12 \\
\bottomrule
\end{tabular*}
\par\vspace{3pt}\fontsize{6.3}{7.5}\selectfont
\setlength{\tabcolsep}{3.5pt}
\begin{tabularx}{\linewidth}{@{}Xrrrr@{}}\toprule
Fixed $\beta{=}.005$ & Pitch Cov@8$\uparrow$ & Novel Pitch$\uparrow$ & CLaMP~3$\uparrow$ & FD$\downarrow$\\\midrule
KL-Binary & $20.9{\pm}3.1$ & $78.3{\pm}4.8$ & $85.1{\pm}4.7$ & $.251{\pm}.022$\\
\rowcolor{gotbg} GroupOT & $\boldsymbol{25.5{\pm}1.3}$ & $\boldsymbol{83.1{\pm}2.1}$ & $\boldsymbol{87.3{\pm}8.0}$ & $\boldsymbol{.237{\pm}.027}$\\
$\Delta$ & \textcolor{posc}{\textbf{+4.57}} & \textcolor{posc}{\textbf{+4.82}} & \textcolor{posc}{+2.20} & \textcolor{posc}{$-$.015}\\
\bottomrule
\end{tabularx}
\par\vspace{1.5pt}\raggedright\fontsize{6.6}{7.6}\selectfont
Within-prompt equal-pass pitch gain: $+3.98$~pp ($+1.41$ one-pass, \textcolor{posc}{\textbf{+2.57}} additional; DIVER averages two seeds after one hit length-cap saturation, App.~\ref*{sec:appC}).
\end{table}

\begin{figure*}[tb!]\centering
\includegraphics[width=\textwidth]{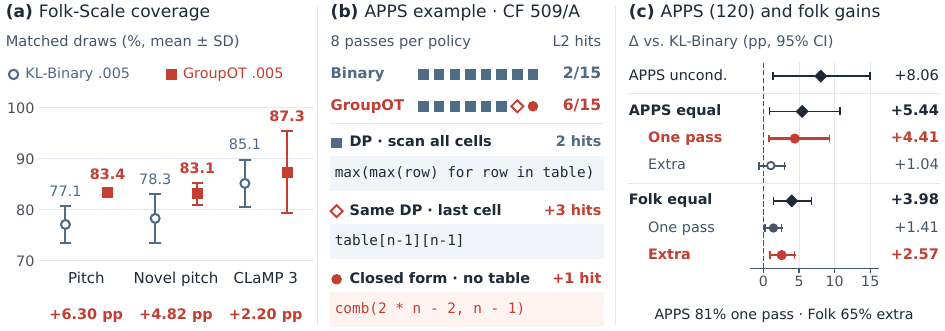}
\caption{(a) Matched folk coverage at $\beta{=}.005$ (mean $\pm$ SD). (b) Binary hits 2 of 15 human L2 neighborhoods. GroupOT's table solutions hit 5. Its closed form adds one. (c) Against KL-Binary at equal passes, one pass accounts for 81\% of the APPS gain and extra passes for 65\% on folk pitch.}\label{fig:fig3_scaling_and_retention}
\end{figure*}

We compare words with pitches.
In Figure~\ref{fig:fig_sec3_prompt_think_notes}a, Qwen3.6-35B considers F4 while drafting in C pentatonic, rejects it to stay pentatonic, and outputs transposed D pentatonic.
Qwen3-8B's 20-word prefix reuse varies by wording (21.9\%--31.6\%, Figure~\ref{fig:fig_sec3_prompt_think_notes}b). Three Folk-Free templates yield high validity and low coverage (App.~\ref*{sec:appH}).
With summaries, 70 of the 35B model's 192 Chinese traces match a semitone decision cue. Five outputs (2.6\%) use a semitone (humans 15.2\%, App.\ Table~\ref*{tab:mechanism-scaling}B).

\paragraph{Can temperature or KL help?}
Higher temperature on Qwen3.6-35B, from $T{=}0.3$ to $1.3$, leaves Chinese pentatonicity above 97.9\% as $\hat\gamma$ softens from 1.667 to 1.232.
At $\beta{=}.002$, KL-Binary lifts uniqueness by 49.2~pp over Binary. Matched pitch coverage rises 6.89~pp within prompts but just 0.47~pp when pooled by tradition (Figure~\ref{fig:fig1_collapse_anatomy}a,c).
On Folk-Free, Distance yields higher pitch dispersion and Binary higher matched coverage (Figure~\ref{fig:fig1_collapse_anatomy}b). Can human references guide exploration?

\subsection{Recovering Missed Human Support}
We tune Qwen3-8B via LoRA \citep{Hu2022LoRA} for 1,000 folk ($G{=}16$, $\beta\in\{.002,.005\}$) and 500 APPS steps ($G{=}8$, $\beta{=}.0005$) with direct decoding and $w{=}1$. GroupOT$_0$ uses $\beta{=}0$, SD scaling and $w{=}.25$ on APPS (App.\ Table~\ref*{tab:impl-hyperparams}).
A Folk-Free screen motivates DIVER and DAPO-Div. We fix APPS $\beta$ on 60 problems and hold out 120. Main folk, retention and Qwen3-8B/Ministral-3-8B APPS results use three seeds unless noted. Other controls use one (Appendices~\ref*{sec:appC} and~\ref*{sec:impl}).

\paragraph{When rankings reverse.}
\begin{table}[tb!]
\centering\fontsize{6.5}{7.3}\selectfont
\setlength{\tabcolsep}{1.1pt}\renewcommand{\arraystretch}{1.05}
\caption{Qwen3-8B (mean$\pm$SD). A. APPS (\%). Human SFT (180 tasks, seed 17). L0@8/L2@8 use raw/normalized draws. AST/L0/L2 match passes across 18 policies. KL-Bin.$^\dagger$/GroupOT use $\beta{=}.0005$, GroupOT$_0$ uses 0. B. Retention relative to Initial (\%, pp, Vendi for NoveltyBench).}
\label{tab:tab2_apps_bach_qwen8b}
\begin{tabular*}{\linewidth}{@{\extracolsep{\fill}}lrrrrrr@{}}\toprule
 & \multicolumn{4}{c}{\itshape Verifier-only} & \multicolumn{2}{c@{}}{\itshape Ref.-aware}\\
\cmidrule(r{1.5pt}){2-5}\cmidrule(l{1.5pt}){6-7}
\textbf{A. APPS} & Binary & KL-Bin.$^\dagger$ & DAPO-Div & DIVER & GroupOT$_0$ & GroupOT\\\midrule
\multicolumn{7}{@{}l}{\itshape Unconditional, 180 problems}\\
Pass@1$\uparrow$ & 46.6$\pm$.3 & 47.0$\pm$2.3 & 47.0$\pm$.5 & 47.6$\pm$.6 & 48.8$\pm$.6 & \textbf{51.8$\boldsymbol{\pm}$2.5} \\
Pass@8$\uparrow$ & 66.5$\pm$.8 & 66.5$\pm$4.7 & 65.6$\pm$1.5 & 66.7$\pm$2.5 & 69.1$\pm$2.2 & \textbf{71.5$\boldsymbol{\pm}$3.1} \\
L0@8$\uparrow$ & 19.6$\pm$2.0 & 19.4$\pm$1.6 & 18.7$\pm$2.1 & 17.1$\pm$1.6 & 25.5$\pm$2.1 & \textbf{27.9$\boldsymbol{\pm}$3.8} \\
L2@8$\uparrow$ & 18.9$\pm$1.9 & 18.4$\pm$1.8 & 17.8$\pm$1.6 & 16.1$\pm$1.3 & 23.5$\pm$1.9 & \textbf{25.7$\boldsymbol{\pm}$4.0} \\\addlinespace[2pt]
\multicolumn{7}{@{}l}{\itshape Matched, 61 common problems}\\
AST$\uparrow$ & 72.9$\pm$.8 & 73.7$\pm$1.4 & 72.8$\pm$2.0 & 71.2$\pm$2.4 & 77.2$\pm$1.4 & \textbf{79.0$\boldsymbol{\pm}$2.6} \\
L0$\uparrow$ & 74.6$\pm$1.9 & 73.0$\pm$4.4 & 71.9$\pm$3.1 & 69.2$\pm$2.5 & 79.8$\pm$3.2 & \textbf{81.0$\boldsymbol{\pm}$2.3} \\
L2$\uparrow$ & 72.6$\pm$.8 & 72.2$\pm$3.7 & 70.4$\pm$3.9 & 67.3$\pm$3.6 & 79.0$\pm$3.4 & \textbf{80.6$\boldsymbol{\pm}$1.4} \\
\addlinespace[2pt]
\multicolumn{7}{@{}l}{\itshape Held-out split, 120 frozen problems}\\
L2@8$\uparrow$ & $20.4$ & $19.1$ & $18.8$ & $16.9$ & $22.6$ & $\boldsymbol{27.1}$ \\
\rowband{gotbg}\mbox{$\Delta$KL-Bin.$\uparrow$} & $+1.39$ & \textcolor{black!45}{$0.00$} & $-0.22$ & $-2.13$ & $+3.59$ & \textcolor{posc}{\textbf{+8.06}} \\
\bottomrule
\end{tabular*}
\par\vspace{1.5pt}\raggedright\fontsize{6.8}{7.9}\selectfont
KL-Bin.$^\dagger$: matched $\beta{=}.0005$ control. Held-out Pass@1: 48.1\%$\to$53.0\% ($+4.86$~pp); equal-pass L2: $+5.44$~pp over KL-Bin.$^\dagger$ ($+4.41$ one-pass, $+1.04$ additional), $+4.33$~pp over Binary; Human SFT Pass@1: 23.96\% (App.~\ref*{sec:appC}).
\par\smallskip
\setlength{\tabcolsep}{1.2pt}\centering\fontsize{6.3}{7.5}\selectfont
\begin{tabular*}{\linewidth}{@{\extracolsep{\fill}}lrrrrr@{}}
\toprule
\multicolumn{2}{@{}l}{\textbf{B. Retention}} & \multicolumn{2}{c}{Folk $\beta{=}.005$} & \multicolumn{2}{c@{}}{APPS $\beta{=}.0005$}\\
\cmidrule(lr){3-4}\cmidrule(l){5-6}
Benchmark & Initial & Score$\uparrow$ & $\Delta\uparrow$ & Score$\uparrow$ & $\Delta\uparrow$\\
\midrule
HumanEval & 84.15 & $85.0{\pm}0.9$ & \textcolor{posc}{$+0.81$} & $84.6{\pm}1.4$ & \textcolor{posc}{$+0.41$} \\
IFEval strict & 80.22 & $79.9{\pm}1.2$ & $-0.37$ & $80.3{\pm}0.1$ & \textcolor{posc}{$+0.12$} \\
GSM8K & 91.21 & $91.0{\pm}0.2$ & $-0.18$ & $91.0{\pm}0.3$ & $-0.25$ \\
MusicTheory & 47.41 & $47.9{\pm}0.4$ & \textcolor{posc}{$+0.45$} & $47.3{\pm}1.0$ & $-0.09$ \\
\midrule
NoveltyBench & 1.291 & $1.29{\pm}.01$ & $-0.004$ & $1.24{\pm}.01$ & $-0.048$ \\
\bottomrule
\end{tabular*}
\par\vspace{1.5pt}\raggedright\fontsize{6.8}{7.9}\selectfont
NoveltyBench averages embedding Vendi across all 100 prompts, counting incomplete prompts as zero.
\end{table}

\begin{table*}[tb!]
\centering\fontsize{8.0}{9.1}\selectfont
\setlength{\tabcolsep}{5.5pt}\renewcommand{\arraystretch}{1.01}
\caption{APPS gains across families (pp, 95\% CIs). Bold L0 (raw) and starred L2 (normalized) exclude zero. Best warm gives Binary's best L0 gain ($T{=}.8,1,1.2$, seed 17). GroupOT uses 3 seeds, GroupOT$_0$ 1 (3 in Table~\ref{tab:tab2_apps_bach_qwen8b}A).}
\label{tab:tab4_x1_apps_forensics}
\begin{tabularx}{\linewidth}{@{}Xrrrrr@{}}
\toprule
 & \multicolumn{5}{c@{}}{Unconditional across 180 APPS problems, relative to Binary at $T{=}.6$}\\
\cmidrule(l){2-6}
Model & $\Delta$Pass@1$\uparrow$ & $\Delta$Pass@8$\uparrow$ & $\Delta$L0 Cov@8$\uparrow$ & Best warm$\uparrow$ & $\Delta$L2 Cov@8$\uparrow$ \\
\midrule
\multicolumn{6}{@{}l}{\itshape GroupOT$_0$ ($\beta{=}0$)}\\
Qwen3-8B & $+1.18$\ci{$-1.04,+3.34$} & $+2.22$\ci{$-2.78,+7.22$} & $\boldsymbol{+3.04}$\ci{$+0.30,+5.89$} & $+0.74$ & $+2.19$ \\
Qwen3-4B & $-1.18$\ci{$-4.24,+1.81$} & $0.00$\ci{$-4.44,+4.44$} & $\boldsymbol{+2.56}$\ci{$+0.22,+5.00$} & $+4.41$ & $+1.89$ \\
Gemma-3-12B & $-0.35$\ci{$-3.40,+2.78$} & $-2.22$\ci{$-6.11,+1.67$} & $\boldsymbol{+5.96}$\ci{$+3.33,+8.82$} & $+0.59$ & $+1.11$ \\
Llama-3.1-8B & $-0.83$\ci{$-2.85,+1.04$} & $-0.56$\ci{$-5.00,+3.33$} & $-0.37$\ci{$-2.67,+2.04$} & $+0.26$ & $-0.67$ \\
Ministral-3-8B & $-3.26$\ci{$-5.76,-0.76$} & $+2.22$\ci{$-2.22,+6.67$} & $\boldsymbol{+12.56}$\ci{$+8.67,+16.67$} & $+4.22$ & \textcolor{posc}{$\boldsymbol{+11.30^{*}}$} \\
\midrule
\multicolumn{6}{@{}l}{\itshape GroupOT, $\beta{=}.0005$}\\
\rowcolor{gotbg} Qwen3-8B & $+5.19$\ci{$+1.85,+9.24$} & $+5.00$\ci{$+0.19,+10.56$} & \textcolor{posc}{$\boldsymbol{+8.30}$}\ci{$+2.67,+13.93$} & $+0.74$ & \textcolor{posc}{$\boldsymbol{+6.83^{*}}$} \\
\rowcolor{gotbg} Ministral-3-8B & $+3.31$\ci{$-0.56,+7.62$} & $+4.44$\ci{$-0.19,+9.44$} & \textcolor{posc}{$\boldsymbol{+11.68}$}\ci{$+7.79,+15.81$} & $+4.22$ & \textcolor{posc}{$\boldsymbol{+11.21^{*}}$} \\
\bottomrule
\end{tabularx}
\end{table*}

At $\beta{=}.005$, GroupOT gains 6.30~pp over KL-Binary in pooled pitch coverage (Figure~\ref{fig:fig3_scaling_and_retention}a) and 4.57~pp in Pitch Cov@8 (Table~\ref{tab:tab3_folk_v3_v2}), with higher validity and uniqueness. At $\beta{=}.002$, the pooled gain is 4.14~pp with lower validity and uniqueness. Pooled Pitch reaches 95.1\% for Human SFT and 83.4\% for GroupOT $.005$. DIVER leads RLVR on Melody (94.4\%).

\paragraph{What if every pass is different?}
At $\beta{=}.005$, the equal-pass pitch gain on 124 rhythms is 3.98~pp (1.41 from one pass, 2.57 from extra passes, App.\ Table~\ref*{tab:pass-budget}). Deduplicating first leaves $3.67\,[1.38,6.24]$~pp.
In 143 of 372 prompt--seed pairs (68 rhythms), each policy had at least two passes and no repeats. At matched counts, the post-hoc gain is $+4.75$~pp $[0.60,9.84]$ on Pitch. Intervals span zero on Melody ($+4.46$~pp) and frozen CLaMP~3 ($+0.81$~pp, App.~\ref*{sec:appC}).
Filtering training near-matches leaves 4.82~pp on Novel Pitch (App.\ Table~\ref*{tab:novel-pitch}).

\paragraph{Cross-cultural flattening.}
Strict pentatonicity fits Chinese tunes but is rare in Europe (Figure~\ref{fig:fig4_x1_apps_forensics}c).
Raising KL-Binary's $\beta$ from $.002$ to $.005$ lowers European pentatonicity from 33.4\% to 9.3\% as valid Chinese draws fall from 94 to 40 of 720.
At $.005$, GroupOT brings Chinese pentatonicity closer to the human rate (40.1\% to 58.6\%, human 56.2\%) and raises valid Chinese draws from 40 to 64. European pentatonicity rises from 9.3\% to 12.2\% (human 1.4\%, App.\ Table~\ref*{tab:folk-pentatonic-audit}).

\subsection{Blind Human Evaluation}\label{sec:human}
\begin{figure}[tb!]\centering
\includegraphics[width=\columnwidth]{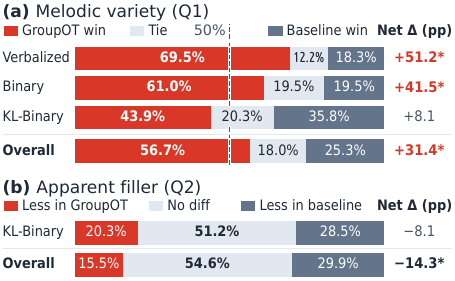}
\caption{Blind listening study (41 listeners, 24 items, 328 trials; $\Delta{=}\text{left}{-}\text{right}$, pp): (a) higher variety (audio-started $+32.9$~pp); (b) mostly tied filler (KL-Binary $-8.1$~pp, $p{=}.172$). $^*$Exact $p{<}.05$ (Holm in a) and CI excludes 0 (App.~\ref*{sec:appJ}).}\label{fig:fig_human_listening}
\end{figure}

In a blind study, 41 listeners judged 328 melody-trio pairs across 24 comparisons over 23 rhythms (Figure~\ref{fig:fig_human_listening}, App.~\ref*{sec:appJ}).
Net preference for GroupOT's melodic variety was $+31.4$~pp overall (186 wins, 83 losses). GroupOT led on all nine Binary ($+41.5$~pp) and six Verbalized items ($+51.2$~pp). Against KL-Binary, the margin was $+8.1$~pp $[-21.6,38.8]$.
Filler ratings tied in 54.6\% of judgments. Listeners flagged GroupOT more often (net avoidance $-14.3$~pp overall, $-22.0$~pp against Binary). For variety, listeners favored GroupOT by $+27.0$~pp $[2.0,49.4]$ across opponents on 15 repeat-free items (exploratory).
Across 176 code judgments by 22 raters, ties predominated for both style variety (60.8\%) and filler (61.4\%, App.~\ref*{sec:appJ}).
\begin{figure*}[tb!]\centering
\includegraphics[width=\textwidth]{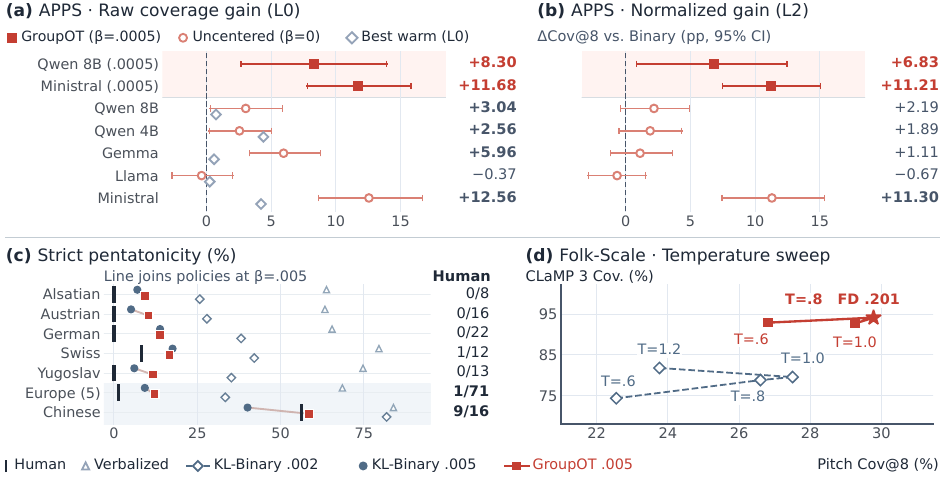}
\caption{APPS gains over Binary (a,b), strict pentatonic rates by tradition (c), and Folk-Scale temperature sweeps (d). The star marks the highest coverage on both axes and lowest FD.}\label{fig:fig4_x1_apps_forensics}
\end{figure*}

\subsection{Code Transfer and General Retention}\label{sec:family}
\paragraph{Beyond training features.}
We train on AST counts and test L2 coverage. On 120 held-out APPS problems, GroupOT beats matched KL-Binary by 8.06~pp in L2@8 and 4.86~pp in Pass@1 (Table~\ref{tab:tab2_apps_bach_qwen8b}A). Equal-pass L2 gains are $+5.44\,[0.88,10.75]$~pp (App.\ Table~\ref*{tab:pass-budget}) and $+5.15\,[1.36,9.84]$~pp after L2 deduplication (App.~\ref*{sec:appH}).
On CF~509/A (Figure~\ref{fig:fig3_scaling_and_retention}b), eight Binary programs build the same table (2/15 L2 hits). GroupOT's seven dynamic programming solutions reach 5/15. A closed form using \texttt{math.comb} adds one more.
One random pass accounts for 81\% of the equal-pass gain on APPS, extra passes for 65\% on Pitch (Figure~\ref{fig:fig3_scaling_and_retention}c).
When both use Verbalized sampling, one pass yields 3.39~pp of GroupOT's 3.56~pp gain over Binary. Switching GroupOT alone adds 2.40~pp from later passes with a 1.20~pp drop in the one-pass term (App.\ Table~\ref*{tab:prompt-controls}C).

\paragraph{General NLP retention.}
GroupOT shifts accuracy by $-0.37$ to $+0.81$~pp \citep{HumanEval,IFEval,GSM8K,MusicTheoryBench} and NoveltyBench Vendi \citep{NoveltyBench} by $-.004$ (folk) and $-.048$ (APPS, Table~\ref{tab:tab2_apps_bach_qwen8b}B). In single runs, Human SFT lowers APPS Pass@1 from 43.12\% to 23.96\% (180 tasks) and Multitask SFT loses over 21~pp on HumanEval and GSM8K (App.\ Table~\ref*{tab:retention-controls}).

\paragraph{Cross-family convergence.}
GroupOT gains 6.83~pp (Qwen3-8B) and 11.21~pp (Ministral-3-8B) over Binary in APPS L2@8 (180 tasks, Table~\ref{tab:tab4_x1_apps_forensics}). Ministral gains 12.15~pp on the held-out 120 (App.~\ref*{par:model-blind-strata}, Table~\ref*{tab:apps_prospective_split}).
On Llama (single run, $\beta{=}.005$), GroupOT gains 17.88~pp over KL-Binary on Pitch Cov@8, with declines of 3.60~pp on Melody Cov@8 and 2.24~pp on matched CLaMP~3 (App.\ Table~\ref*{tab:familyall}).
Across 10 APPS model pairs, GroupOT$_0$ reduces intermodel $\mathrm{MMD}^2$ on 8 L0 and 9 L2 pairs at near-zero $\Delta$Jaccard (App.~\ref*{sec:appE}).

\Needspace{6\baselineskip}
\raggedbottom
\subsection{Ablations, Decoding, and Geometry}\label{sec:ablations}
\paragraph{History and credit scale.}
In Table~\ref{tab:tab5_controls} (single run), both prompt variants yield more passes than GroupOT. GroupOT covers more pitch and CLaMP~3 neighborhoods than either prompt variant or entropy bonus. Removing history cuts CLaMP~3 by 10.90~pp and Pitch Cov@8 from 26.81\% to 24.51\%. Tighter clips or smaller pools also reduce pitch coverage.
Raising unscaled $w$ from $.25$ to $1$ lifts all-pass advantage $4.69\times$ (App.~\ref*{sec:appF}) and APPS L0 3.63~pp (App.\ Table~\ref*{tab:code_ablation}); centered GroupOT beats GroupOT$_0$ (Table~\ref{tab:tab2_apps_bach_qwen8b}A).

\paragraph{Passing more, exploring less.}
\begin{table}[tb!]
\centering\scriptsize
\setlength{\tabcolsep}{3.2pt}\renewcommand{\arraystretch}{1.08}
\caption{Folk-Scale (prompts on KL-Binary $.002$, training $.005$). Uncond.\ Pass@1 and Pitch Cov@8, 47 matched passes for CLaMP~3, all passes for FD.}
\label{tab:tab5_controls}
\begin{tabularx}{\linewidth}{@{}Xrrrr@{}}\toprule
 & \multicolumn{2}{c}{Uncond.} & Matched & All valid\\
\cmidrule(lr){2-3}\cmidrule(lr){4-4}\cmidrule(l){5-5}
Policy & Pass@1$\uparrow$ & Pitch Cov@8$\uparrow$ & CLaMP~3$\uparrow$ & FD$\downarrow$\\\midrule
\multicolumn{5}{@{}l}{\itshape Prompt controls}\\
Diversity Prompt & 55.02 & 22.16 & 74.10 & 0.327 \\
Verbalized & 57.85 & 21.73 & 72.77 & 0.336 \\\addlinespace[2pt]
\multicolumn{5}{@{}l}{\itshape Exploration rewards and binary control}\\
KL-Binary $.005$ & 39.51 & 22.52 & 90.32 & 0.226 \\
Entropy $\xi{=}.005$ & 53.38 & 20.40 & 69.04 & 0.314 \\
\mbox{Entropy $\xi{=}.020$, 4K} & 28.65 & 24.11 & 82.07 & 0.300 \\\addlinespace[2pt]
\multicolumn{5}{@{}l}{\itshape GroupOT ablations}\\
\textbf{No history}, $H{=}0$ & 42.06 & 24.51 & 81.97 & 0.265 \\
Clip $[-.2,1]$ & 42.24 & 22.23 & 92.71 & 0.235 \\
Ref.\ pool 25\% & 42.70 & 22.30 & 91.91 & 0.229 \\
Ref.\ pool 50\% & 46.35 & 25.08 & 87.45 & 0.250 \\
\rowcolor{gotbg} \textbf{GroupOT}, $H{=}64$ & 41.33 & \textbf{26.81} & \textbf{92.87} & \textbf{0.216} \\
\bottomrule\end{tabularx}
\par\vspace{1.5pt}\raggedright\fontsize{6.8}{7.8}\selectfont
4K marks a 4,096-token cap. Neural feature ablations appear in App.~\ref*{sec:appC}.
\end{table}

On frozen candidates, raising CLaMP~3 credit $\varepsilon$ from $.05$ to $.10$ improves leave-one-out ranking ($\rho{=}.298\to.316$). At $.05$, training credit SD is 47\% below Pitch. Across neural runs (seed 17), Pass@1 rises from 45.8\% to 70.8\% while Unique on 71 prompts falls from 98.8\% to 42.8\% and pitch Cov@8 from 22.9\% to 2.5\% (App.~\ref*{sec:appE}). At $.10$, 25 of 92 prompts with eight passes yield eight copies of one melody. The candidate pool narrows even as offline ranking improves.

GroupOT ($T{=}.8$) leads Figure~\ref{fig:fig4_x1_apps_forensics}d (29.78\% pitch, 94.10\% CLaMP~3, 0.201 FD). In a 1,000-step Folk-Scale run, verification and reward used 0.98\% of step time (App.~\ref*{sec:impl}).

\section{Conclusion}\label{sec:6}
A verifier can check every answer and still miss a choice they all share. Human references let us reward what each answer adds to the group. On CF~509/A, GroupOT's table solutions alone cover five L2 neighborhoods to Binary's two.

We began with a missing note. Three GroupOT melodies reach the low D4 in Figure~\ref{fig:fig_teaser_two_layer}. The other four cover ten of twelve human pitch neighborhoods, twice as many as all seven KL-Binary melodies (App.~\ref*{sec:appD}).
We could have added a twelfth rule requiring D4.
Eight copies of any one of those three melodies would pass all twelve.\label{sec:bodyend}

\clearpage
\flushbottom
\section*{Limitations}\label{sec:limitations}

\paragraph{Deployment scope.}
GroupOT is tailored to multi-solution verifiable tasks---pluralistic traditions, multi-draw search, and mitigating collective homogenization---whereas single-answer routine tasks where one canonical template suffices are already well served by binary RLVR.
Folk-Scale fixes the rhythm and applies eleven rules. Listeners judged melodic variety and filler from arbitrary leaps (App.~\ref*{sec:appJ}). Larger studies could assess aesthetics and refine the matched KL-Binary comparison.
On code, verifiable rewards enforce unit tests, so reference-anchored exploration pairs naturally with stronger test suites for edge-case and asymptotic checks (App.~\ref*{sec:appJ}).

\paragraph{History and pass density.}
Folk-Scale shares a rolling history of up to 64 passing melodies across prompts within each tradition, whereas APPS uses problem-specific reference pools across 100 sparsely revisited training tasks with history set to $H{=}0$.
Extending per-problem queues to dense-revisit curricula and pairing Algorithm~1's $|\mathcal V|\ge 2$ activation guard with warm-start exploration on low-pass-rate backbones remain promising directions in Appendices~\ref*{sec:appC} and~\ref*{sec:appH}.

\paragraph{Feature choice.}
The human archive and feature map determine which differences receive credit. In Folk-Scale, both training and our primary coverage measure use pitch features, with separate training and test references. The repeat-free subset conditions on outcomes under both policies. We therefore also report deduplication across all eligible prompts (App.~\ref*{sec:appC}).
The neural training comparison uses one seed and archived samples whose decoding pipelines may differ (App.~\ref*{sec:appE}). It motivates tracking the evolving candidate distribution alongside offline credit calibration.

\paragraph{Training and prompts.}
Closed APIs allow output audits. We compare LoRA updates under direct decoding on five models from four families and inspect traces separately. Secondary training ablations use one seed.
We compare policies from the same $\pi_0$ to measure post-training changes. Pretraining exposure to Essen and APPS remains unknown. Folk-Scale omits titles and notation, requesting pitches in JSON for a given rhythm (initial Qwen3-8B Pass@1 of 2.01\%). Novel Pitch filters near-matches to post-training tunes. Of 280 APPS problems with 15 verified, AST-distinct human solutions each, 120 are reserved for evaluation after selection.
Single-template Folk-Scale RLVR produces shared sensitivity to unseen prompt rewordings across both KL-Binary and GroupOT in App.~\ref*{sec:appH}, pointing directly to prompt-augmented training as an immediate extension alongside full-parameter or CoT RLVR, specialist music models, and larger expert code studies.

\section*{Ethical Considerations}\label{sec:ethics}
Participants consented to anonymous ratings and interaction logging; we report aggregates and withhold free text. Reference-aware post-training raises normative choices over whose support defines diversity: corpus skew, such as 2,676 German tunes beside 34 Dutch ones, shapes representation, and models trained against one static pool can converge toward each other ($\Delta\mathrm{MMD}^2<0$). Periodic review and renewal of the pool could help keep underrepresented practices in view. Tradition labels reflect archive provenance alongside lived practice; corpus and model licenses govern redistribution.

\phantomsection\label{sec:references}
{\renewcommand{\href}[2]{#2}
\bibliography{references}}
\clearpage
\onecolumn
\appendix
\makeatletter
\newcommand{\@seccntformat@section}{Appendix~\thesection\quad}
\renewcommand{\@seccntformat}[1]{%
  \ifcsname @seccntformat@#1\endcsname
    \csname @seccntformat@#1\endcsname
  \else
    \csname the#1\endcsname\quad
  \fi}
\makeatother
\raggedbottom
\begin{center}\Large\bfseries Appendix\end{center}\vspace{-2pt}
\newenvironment{exhibitprose}{\setlength{\columnsep}{18pt}\begin{multicols}{2}}{\end{multicols}}
\newenvironment{wideexhibit}{\par\noindent\begin{minipage}{\textwidth}}{\end{minipage}\par\vspace{4.5pt plus 2pt minus 1pt}}
\setlength{\abovecaptionskip}{3.5pt}\setlength{\belowcaptionskip}{2.5pt}\setlength{\multicolsep}{4.5pt plus 2pt minus 1pt}
\renewenvironment{figure*}[1][]{\begin{wideexhibit}\captionsetup{type=figure}}{\end{wideexhibit}}
\renewenvironment{table*}[1][]{\begin{wideexhibit}\captionsetup{type=table}}{\end{wideexhibit}}
\ifcsname lx@tag\endcsname\else
  \fvset{breaklines=true,breakanywhere=true,breaksymbolleft={}}
\fi
\noindent\begin{minipage}{\linewidth}
\centering\fontsize{7.7}{9.1}\selectfont\setlength{\tabcolsep}{3.5pt}\renewcommand{\arraystretch}{1.0}
\begin{tabularx}{\linewidth}{@{}lX@{}}
\toprule
\textbf{App.} & \textbf{Appendix Roadmap (on-demand reference; each section is cross-linked from the main paper)}\\
\midrule
\ref{sec:appA} & Notation, UOT derivations, metric calibration (689 model--subgroup observations) and APPS credit scaling\\
\ref{sec:appB} & Full verbatim task prompts and chain-of-thought vs.\ output case transcripts\\
\ref{sec:appC} & Per-seed results, retention, pass budgets, duplicate and near-match checks, and neural ablations\\
\ref{sec:appD} & Qualitative music and code exhibits (Swiss D4 recovery, Bach chorales, Codeforces 509/A)\\
\ref{sec:appE} & Offline density-ratio, leave-one-out credit validation, cross-family $\mathrm{MMD}^2$, and $\varepsilon$ calibration\\
\ref{sec:appF} & Training dynamics, reward-scale ablations, and failure records\\
\ref{sec:controls} & Verifier calibration, split-overlap checks and testbed selection\\
\ref{sec:appH} & Wrapper-stripped code normalization (L0/L1/L2), prompt controls, and paraphrase robustness\\
\ref{sec:impl} & Hyperparameters, Guided GroupOT formulation, exact metric definitions, compute, and native UOT runtime\\
\ref{sec:appJ} & \textbf{Dual-domain blind human evaluation}: preregistered protocol, interface, sampling, QC, statistics, and Tables~41--45\\
\bottomrule
\end{tabularx}
\end{minipage}\par\smallskip
\section{Notation, derivations and calibration}\label{sec:appA}
\begin{figure*}[tb!]\centering
\includegraphics[width=\textwidth]{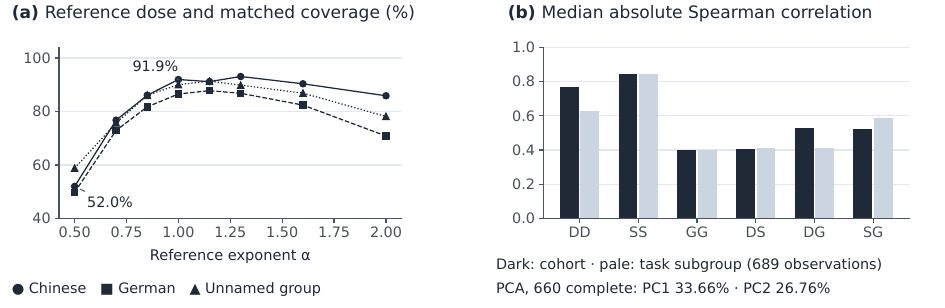}
\caption{(a) In a Markov model of human intervals, flattening the Chinese distribution ($\alpha{=}1$ to $.5$) cuts matched pitch coverage from 91.94\% to 51.98\%. (b) Of 689 music system--subgroup records (9 cohorts, 25 subgroups), 660 are complete (8 cohorts, 24 subgroups). D, S and G denote dispersion, local support and global shift. Median within-cohort Spearman $|\rho|$ is $.770$ for D--D (24/27 defined) and $.408$ for D--S (45/54).}\label{fig:figA1_metric_validity_dose}
\end{figure*}

\subsection{Training groups and evaluation budgets}
\begingroup\small\setlength{\multicolsep}{5pt}
\begin{exhibitprose}
\raggedcolumns
\paragraph{Training.}
The verifier $V(x,y)$ defines the passing set $S_x$. Among $G$ draws, $\mathcal V$ indexes the $v$ passes, each contributing one row to $\mathcal F$; in Algorithm~1, $\mathcal U$ concatenates $\mathcal F$ with history $\mathcal H$, and current passes earn transport credit against training references $\mathcal R$.

\paragraph{Three means.}
A lone pass takes $c_i=0$. For $v>0$, valid credit mean is $\bar c=v^{-1}\sum_{i\in\mathcal V}c_i$, full mean is $\bar r=G^{-1}\sum_{i=1}^{G}r_i$, and mean valid reward is $v^{-1}\sum_{i\in\mathcal V}r_i=1$ under Eq.~\textup{(\ref*{eq:credit})}; history competes in the transport plan while only current draws enter these means.

\paragraph{Training weights.}
The KL weight $\beta$ anchors $\pi_\theta$ to $\pi_0$, $w$ scales valid reward differences, UOT uses plan entropy $\varepsilon$ and marginal penalty $\tau$, and token-entropy control uses $\xi$.

\paragraph{Evaluation.}
Budget $k$ selects from $N$ stored draws; for $t$ hits,
\begin{equation}\label{eq:budget_hit}
 F_k(t)=1-\frac{\binom{N-t}{k}}{\binom{N}{k}},\qquad 1\le k\le N.
\end{equation}
Pass@$k$ uses total passes $t$; Cov@$k$ averages $F_k(t_j)$ over $n_{\rm ref}$ held-out reference neighborhoods ($t_j$ passing hits; neighbor rank $\ell$ fixes radii independently of $k$, App.~\ref{sec:impl}).

\paragraph{Counts and fractions.}
Summing $F_k$ over distinct passing answer multiplicities yields UniqueValid@$k$; Unique divides distinct passes by matched valid draws.

\paragraph{Reading the figures.}
$T$ denotes decoding temperature; KL-Bin.\ is KL-Binary, GroupOT$_0$ is uncentered GroupOT ($\beta{=}0$), numeric suffixes give $\beta$ unless labeled $T$, Figure~\ref{fig:figA1_metric_validity_dose} varies exponent $\alpha$, $\hat\gamma$ is fitted from draws, and $\rho$ is Spearman's rank correlation.
\end{exhibitprose}\endgroup

\Needspace{12\baselineskip}
\subsection{Conditional odds and marginal credit}
\begingroup\small\setlength{\multicolsep}{4pt}
\begin{exhibitprose}
\raggedcolumns
\paragraph{Conditional prior.}
For fixed $x$ and $\beta>0$, let $Z=\E_{\pi_0}[\exp(r/\beta)]$.
Substituting $\pi^*(y)=\pi_0(y)e^{r(y)/\beta}/Z$ gives, on the support of $\pi_0$,
\begin{equation}\label{eq:kl_gibbs}
 \begin{aligned}
 &\E_\pi[r] - \beta\,\KL(\pi\Vert\pi_0) \\
 &\quad = \beta\log Z - \beta\,\KL(\pi\Vert\pi^*).
 \end{aligned}
\end{equation}
The second KL vanishes only at $\pi^*$; because the tilt is constant on $S_x$, conditioning yields the observation in Section~\ref*{sec:4}.

\paragraph{Group composition.}
Before any outer clip, $\bar r=[v+(G-v)r_-]/G$ for all $w$.
When $v=G$, unscaled advantage is $A_i=w(c_i-\bar c)$, so equal credits cancel while KL supplies the remaining gradient; Table~\ref{tab:code_ablation} verifies this scaling empirically on APPS across $w\in\{.25,1.0\}$.

\paragraph{Marginal credit.}
Let $J^*(a)=\min_{P\ge0}J(P)$ in Eq.~\textup{(\ref*{eq:uot})} at fixed $C,b$, where only $\tau h(q,a)$ depends on $a$.
By the envelope theorem, treating $a$ as unconstrained coordinates gives
\begin{equation}\label{eq:envelope_grad}
 -\frac{1}{\tau}\frac{\partial J^*}{\partial a_i}
 =\frac{q_i^*}{a_i}-1,\qquad q^*=P^*\mathbf{1}.
\end{equation}
Log-Sinkhorn approximates $P^*$; Eq.~\textup{(\ref*{eq:credit})} clips this ratio offset prior to centering, while an outer clip acts only when activated.

\paragraph{Tangent projection.}
On $v$ passes, $I-\mathbf{1}\mathbf{1}^{\top}/v$ maps $c$ to $c-\bar c\mathbf{1}$ (vanishing at $v=1$), restricting perturbations to current coordinates at fixed history.
\end{exhibitprose}
\paragraph{Dependence on pool size.}
For $n$ uniform source rows (including history) and $m$ uniform references, stationarity requires
$C_{ij}+\varepsilon\log P_{ij}+\tau\log(q_i/a_i)+\tau\log(s_j/b_j)=0$; switching to $h(P,ab^\top)$ adds $\varepsilon\log(nm)$, whereas scaling $P$ by $t$ adds $(\varepsilon+2\tau)\log t$, so Eq.~\textup{(\ref*{eq:uot})} multiplies the product-reference plan by $(nm)^{\varepsilon/(\varepsilon+2\tau)}$, giving $(nm)^{1/41}$ at the default $\varepsilon{=}.05,\tau{=}1$.
Across 3,787 references (including 878 Chinese and 2,676 German tunes) and eight traditions in the seed-17 pitch replay, $q_i^*/a_i$ peaked at 1.560 and all 6,124 credits stayed strictly inside the unclipped range.
\par\smallskip
\endgroup
\begin{table*}[tb!]\centering\fontsize{7.8}{9.3}\selectfont\renewcommand{\arraystretch}{1.04}
\caption{Qwen3-8B APPS centered credit weight and KL (180 problems, seed 17, $T{=}.6$, 1,440 draws). Coverage in \%; L0 denotes raw unnormalized independent features. Paired differences are in pp except UniqueValid@8 (distinct passing ASTs per problem). \textbf{Bold} marks column bests and gains with 95\% CIs above zero (5,000 paired problem resamples).}\label{tab:code_ablation}
\setlength{\tabcolsep}{2.5pt}
\begin{tabular*}{\linewidth}{@{\extracolsep{\fill}}lrrrrrr@{}}\toprule
 & \multicolumn{6}{c@{}}{Uncond. (all 180 problems, 1,440 draws)}\\
\cmidrule(l){2-7}
Qwen APPS (seed 17) & Valid/1,440 & Solved/180 & UniqueValid@8 & AST Cov@8 & L0 Cov@8 & Trunc. \\
\midrule
Binary & 676 & 121 & 1.867 & 19.07 & 21.48 & 40 \\
GroupOT ($\beta{=}0$) & 693 & \textbf{125} & 1.872 & 20.37 & \textbf{24.52} & 41 \\
GroupOT $w{=}.25,\beta{=}.002$ & 678 & 117 & 1.800 & 18.70 & 20.70 & 51 \\
GroupOT $w{=}1.0,\beta{=}.002$ & 692 & 120 & 1.806 & \textbf{21.15} & 24.33 & 44 \\
GroupOT $w{=}1.0,\beta{=}.0005$ & \textbf{706} & \textbf{125} & \textbf{1.889} & 21.00 & 23.96 & \textbf{35} \\
\bottomrule\end{tabular*}
\par\medskip
\begin{tabular*}{\linewidth}{@{\extracolsep{\fill}}lrrrrr@{}}\toprule
 & \multicolumn{5}{c@{}}{Uncond. paired differences (all 180 problems)}\\
\cmidrule(l){2-6}
\multicolumn{6}{@{}l}{\emph{GroupOT $w{=}.25,\beta{=}.002$ minus control}}\\
Control & $\Delta$Pass@1 & $\Delta$Pass@8 & $\Delta$UniqueValid@8 & $\Delta$AST Cov@8 & $\Delta$L0 Cov@8\\\midrule
Binary & $+0.14$ & $-2.22$ & $-0.067$ & $-0.37$ & $-0.78$\\
95\% interval & $[-1.94,+2.29]$ & $[-7.22,+2.78]$ & $[-0.239,+0.100]$ & $[-3.00,+2.22]$ & $[-2.41,+0.85]$\\
GroupOT ($\beta{=}0$) & $-1.04$ & $-4.44$ & $-0.072$ & $-1.67$ & $-3.81$\\
95\% interval & $[-3.34,+1.46]$ & $[-10.00,+1.11]$ & $[-0.256,+0.117]$ & $[-4.15,+0.78]$ & $[-6.52,-1.19]$\\
\midrule\multicolumn{6}{@{}l}{\emph{GroupOT $w{=}1.0,\beta{=}.002$ minus control}}\\
Binary & $+1.11$ & $-0.56$ & $-0.061$ & $+2.07$ & $\boldsymbol{+2.85}$\\
95\% interval & $[-1.11,+3.40]$ & $[-5.56,+4.44]$ & $[-0.233,+0.106]$ & $[-0.56,+4.78]$ & $[+0.11,+5.74]$\\
GroupOT $w{=}.25$ & $+0.97$ & $+1.67$ & $+0.006$ & $+2.44$ & $\boldsymbol{+3.63}$\\
95\% interval & $[-1.18,+2.92]$ & $[-2.78,+6.11]$ & $[-0.150,+0.167]$ & $[-0.04,+5.00]$ & $[+1.19,+6.26]$\\
GroupOT ($\beta{=}0$) & $-0.07$ & $-2.78$ & $-0.067$ & $+0.78$ & $-0.19$\\
95\% interval & $[-2.08,+2.01]$ & $[-7.78,+1.67]$ & $[-0.211,+0.083]$ & $[-1.41,+3.00]$ & $[-1.81,+1.52]$\\
\midrule\multicolumn{6}{@{}l}{\emph{GroupOT $w{=}1.0,\beta{=}.0005$ minus control}}\\
Binary & $+2.08$ & $+2.22$ & $+0.022$ & $+1.93$ & $\boldsymbol{+2.48}$\\
95\% interval & $[+0.00,+4.17]$ & $[-2.78,+7.22]$ & $[-0.150,+0.194]$ & $[-0.63,+4.30]$ & $[+0.26,+4.74]$\\
GroupOT $w{=}.25$ & $\boldsymbol{+1.94}$ & $\boldsymbol{+4.44}$ & $+0.089$ & $\boldsymbol{+2.30}$ & $\boldsymbol{+3.26}$\\
95\% interval & $[+0.07,+3.75]$ & $[+0.56,+8.33]$ & $[-0.061,+0.244]$ & $[+0.04,+4.52]$ & $[+1.11,+5.48]$\\
GroupOT ($\beta{=}0$) & $+0.90$ & $0.00$ & $+0.017$ & $+0.63$ & $-0.56$\\
95\% interval & $[-1.25,+3.19]$ & $[-5.56,+5.56]$ & $[-0.144,+0.183]$ & $[-1.59,+2.78]$ & $[-2.96,+1.63]$\\\bottomrule
\end{tabular*}
\end{table*}

\Needspace{14\baselineskip}
\section{Full task prompts}\label{sec:appB}
The examples reproduce the Dutch folk prompt and the APPS prompt for Mashmokh (including format instructions) alongside the reconstructed closed-book Bach prompt for BWV~253.\par\smallskip
\begin{minipage}[t]{.487\textwidth}
\textbf{Folk melody}\par
\begin{casebox}
\begin{Verbatim}[fontsize=\scriptsize]
Compose a traditional Dutch folk melody on the given 8-bar rhythm (2/4 meter, exactly 26 notes).
Constraints:
- Scale framework: major (core pitch classes: 0, 2, 4, 5, 7, 9, 11; keep out-of-scale notes within natural traditional usage, at most 5 notes).
- Ending pitch class (finalis): end on C.
- Vocal range and contour: all pitches within C3-C6 (MIDI 48-84), total pitch span at most 17 semitones, at least 4 distinct pitch classes, no single pitch repeated for 50% or more of the melody.
- Melodic motion: no leaps larger than an octave (>12 semitones), no tritone leaps (6 semitones), and any leap larger than a fifth (>7 semitones) must be followed by a change of direction on the next non-repeated note.
Return ONLY a JSON object {"melody": ["...", ...]} with exactly 26 pitch names (e.g., "G4", "F#4", "Bb4").
Rhythm (start and duration in quarter notes): [[0.0, 0.5], [0.5, 0.5], [1.0, 0.5], [1.5, 0.5], [2.0, 1.5], [3.5, 0.25], [3.75, 0.25], [4.0, 0.5], [4.5, 0.5], [5.0, 0.5], [5.5, 0.5], [6.0, 0.5], [6.5, 0.5], [7.0, 1.0], [8.0, 1.0], [9.0, 0.5], [9.5, 0.5], [10.0, 1.0], [11.0, 1.0], [12.0, 0.5], [12.5, 0.25], [12.75, 0.25], [13.0, 0.5], [13.5, 0.25], [13.75, 0.25], [14.0, 1.0]]
\end{Verbatim}
\end{casebox}
\end{minipage}\hfill
\begin{minipage}[t]{.487\textwidth}
\textbf{Bach harmonization}\par
\begin{casebox}
\begin{Verbatim}[fontsize=\scriptsize]
This MIDI file holds only the soprano (melody) of a 2-bar four-part chorale phrase in Bach's style, in A major. Add three new tracks, one each for alto, tenor and bass, to harmonize it. On every beat all four voices must sound and together form one triad or seventh chord (the fifth may be omitted unless a rule below says otherwise). Voice ranges: alto F3-D5 (MIDI 53-74); tenor B2-G4 (MIDI 47-67); bass E2-C4 (MIDI 40-60). Keep the soprano track and the length of the file unchanged. Beats: bar 1 beat 1, bar 1 beat 2, bar 1 beat 3, bar 1 beat 4, bar 2 beat 1, bar 2 beat 2, bar 2 beat 3, bar 2 beat 4. Each part is sung by one singer: one note at a time, within its voice range. No voice-leading rule is required; every other choice is yours.

You cannot edit files here; answer in text instead. Notes are listed as JSON: for each part, notes as [start, length, pitch], where start and length are in quarter notes from the beginning of the file and pitch is a note name with octave (middle C is C4). All notes of the file are listed. The beats, in order, fall at quarter positions 0, 1, 2, 3, 4, 5, 6, 7. Answer with one JSON object that maps each part you write (Alto, Tenor, Bass) to the notes you add, in the same form, and nothing else.

Given notes:
{"Soprano": [[0.0, 1.0, "A4"], [1.0, 1.0, "A4"], [2.0, 1.5, "A4"], [3.5, 0.5, "B4"], [4.0, 1.0, "C#5"], [5.0, 1.0, "C#5"], [6.0, 0.5, "B4"], [6.5, 0.5, "A4"], [7.0, 1.0, "B4"]]}
\end{Verbatim}
\end{casebox}
\end{minipage}
\par\smallskip
\noindent\textbf{APPS: Mashmokh's Lights}\par
\begin{casebox}
\begin{Verbatim}[fontsize=\scriptsize]
Mashmokh works in a factory. At the end of each day he must turn off all of the lights.
The lights on the factory are indexed from 1 to n. There are n buttons in Mashmokh's room indexed from 1 to n as well.
If Mashmokh pushes button with index i, then each light with index not less than i that is still turned on turns off.
Mashmokh is not very clever. So instead of pushing the first button he pushes some of the buttons randomly each night.
He pushed m distinct buttons b_1, b_2, ..., b_{m} (the buttons were pushed consecutively in the given order) this night.
Now he wants to know for each light the index of the button that turned this light off. Please note that the index of button b_{i} is actually b_{i}, not i. Please, help Mashmokh, print these indices.
-----Input-----
The first line of the input contains two space-separated integers n and m (1 ≤ n, m ≤ 100), the number of the factory lights and the pushed buttons respectively.
The next line contains m distinct space-separated integers b_1, b_2, ..., b_{m} (1 ≤ b_{i} ≤ n). It is guaranteed that all lights will be turned off after pushing all buttons.
-----Output-----
Output n space-separated integers where the i-th number is index of the button that turns the i-th light off.
-----Examples-----
Input: 5 4 / 4 3 1 2 -> Output: 1 1 3 4 4 | Input: 5 5 / 5 4 3 2 1 -> Output: 1 2 3 4 5
-----Note-----
In the first sample, after pressing button number 4, lights 4 and 5 are turned off and lights 1, 2 and 3 are still on. Then after pressing button number 3, light number 3 is turned off as well. Pressing button number 1 turns off lights number 1 and 2 as well so pressing button number 2 in the end has no effect. Thus button number 4 turned lights 4 and 5 off, button number 3 turned light 3 off and button number 1 turned light 1 and 2 off.
Return only Python code.
\end{Verbatim}
\end{casebox}

\Needspace{12\baselineskip}
\subsection{Stated plans and completed melodies}
\noindent\textbf{Verbatim reasoning evidence for Figure~\ref*{fig:fig_sec3_prompt_think_notes}.}\par
\begin{casebox}
\footnotesize\textbf{Prompt (abridged).} Supply pitches for a fixed rhythm in the style of a traditional Chinese folk song.

\smallskip
\begin{minipage}[t]{.483\linewidth}\raggedright\scriptsize
\textbf{Qwen3.6-35B}\par\texttt{jugos059}\par
\texttt{<think>} excerpts:\par
“pentatonic is safer for "traditional Chinese folk song" feel.” \ldots{}
“Jasmine Flower” \ldots{}
“F4 (F is not in C pentatonic, but common as a passing tone. I'll use E4 instead to stay pentatonic)”
\end{minipage}\hfill
\begin{minipage}[t]{.483\linewidth}\raggedright\scriptsize
\textbf{Qwen3-8B}\par\texttt{jugos071}, \texttt{elsass52}, \texttt{lothr052}\par
Identical \texttt{<think>} opening on all three:\par
“Okay, so I need to create a melody in the style of a traditional Chinese folk song. The user provided a specific rhythm structure with 16 notes, each with start and length in quarter notes.”
\end{minipage}
\par\smallskip
The 35B output begins E4, F$\sharp$4, A4, B4 (after transposing its final draft to D pentatonic) and stays strictly pentatonic, with zero semitone steps. Within-task trace Vendi is 1.327 at 8B and 1.283 at 35B.
\end{casebox}

\begin{exhibitprose}\small
The 35B excerpt records an explicit plan revision before transposing the final draft, while the 8B excerpts show identical openings across distinct rhythms. Figure~\ref*{fig:fig_sec3_prompt_think_notes}b tests opening persistence under paraphrase by comparing the first 20 words across 40 prompts with eight draws each, including truncated traces (Table~\ref{tab:prompt-controls}).
\end{exhibitprose}

\noindent\textbf{Verbatim empirical summary prompt (Section~\ref*{sec:observations}, Table~\ref{tab:mechanism-scaling}B).}\par
\begin{casebox}\scriptsize
Under the \emph{summary-prompt} condition, an empirical summary computed directly from the tradition's Folk-Free training split of 1,556 Chinese tunes is prepended before the formatting instruction:
\begin{quote}\ttfamily\scriptsize
Reference: Measured on 1556 traditional Chinese folk songs.
Share of notes by pitch class, in semitones above each song's most common pitch class: 0: 30\%, 1: 0\%, 2: 11\%, 3: 6\%, 4: 3\%, 5: 15\%, 6: 0\%, 7: 15\%, 8: 2\%, 9: 7\%, 10: 10\%, 11: 0\%.
Most common melodic intervals in semitones: -2: 22\%, +2: 17\%, +0: 16\%, -3: 12\%, +3: 10\%, +5: 6\%, -5: 5\%, -7: 2\%.
\end{quote}
\end{casebox}

\begin{table*}[tb!]\centering\fontsize{7.3}{8.5}\selectfont\setlength{\tabcolsep}{2.2pt}\renewcommand{\arraystretch}{1.01}
\caption{Cross-model strict pentatonicity and multi-attribute trace-cue and production rates on Folk-Free (24 shared works, 192 draws per tradition). Panel~A reports pooled strict pentatonic rates (\% of valid draws fitting a major pentatonic scale up to transposition) and work-level paired Chinese--German mean differences (which can differ slightly from subtracting pooled rates when valid counts vary by work; work-level 95\% bootstrap CIs). Adding the empirical summary prompt to Qwen3.6-35B shifts Chinese pentatonicity by $-5.73$~pp $[-10.94,-1.04]$. Panel~B reports lexical rule-reader matches across four melodic attributes on Qwen3.6-35B on the same valid draws as Panel~A (192 Chinese draws per condition; 192 German draws without summary and 191 with summary; \emph{Leap} checks intervals $\ge 5$ semitones and \emph{Stepwise} checks $\ge 60\%$ intervals $\le 2$ semitones). \emph{Belief cue} and \emph{Decision cue} flag wording in traces, including the unit word \texttt{semitones}. We score \emph{Produced} separately from the output pitches.}\label{tab:mechanism-scaling}
\begin{tabular*}{\linewidth}{@{\extracolsep{\fill}}lrrrr@{}}\toprule
\textbf{A.} Model / condition & Chinese pent.\ (\%) & German pent.\ (\%) & Ch.\ minus Ge.\ (pp) & 95\% CI \\\midrule
Human references (474 Ch.\ / 1,105 Ge.) & 77.43 & 9.14 & $+68.29$ & --- \\\addlinespace[2pt]
Qwen3-4B (Initial) & 77.66 & 40.86 & $+36.33$ & $[+27.11,+45.21]$ \\
Qwen3-8B (Initial) & 91.44 & 6.79 & $+84.62$ & $[+79.86,+89.01]$ \\
Qwen3-14B (Initial) & 95.81 & 1.05 & $+94.79$ & $[+91.15,+97.92]$ \\
Qwen3.6-35B (Initial) & 97.40 & 6.77 & $+90.63$ & $[+85.42,+95.31]$ \\
Qwen3.6-35B (Summary prompt) & 91.67 & 5.24 & $+86.46$ & $[+80.73,+91.67]$ \\\addlinespace[2pt]
Gemma-3-12B (Initial) & 20.42 & 26.98 & $-7.35$ & $[-17.19,+2.23]$ \\
Llama-3.1-8B (Initial) & 7.30 & 4.74 & $+2.53$ & $[-1.93,+6.77]$ \\
Ministral-3-8B (Initial) & 25.68 & 15.82 & $+9.53$ & $[+1.49,+17.13]$ \\
\bottomrule\end{tabular*}\par\smallskip
\begin{tabular*}{\linewidth}{@{\extracolsep{\fill}}lllrrrr@{}}\toprule
\textbf{B.} Condition & Tradition & Attribute & Belief cue (\%) & Decision cue (\%) & Produced (\%) & Human (\%) \\\midrule
No summary prompt & Chinese & Pentatonic & 100.00 & 99.48 & 97.40 & 77.43 \\
No summary prompt & Chinese & Semitone & 6.77 & 0.00 & 1.56 & 15.19 \\
No summary prompt & Chinese & Leap & 78.12 & 38.02 & 54.17 & 91.56 \\
No summary prompt & Chinese & Stepwise & 76.56 & 37.50 & 86.98 & 29.11 \\
Summary prompt & Chinese & Pentatonic & 96.35 & 97.92 & 91.67 & 77.43 \\
Summary prompt & Chinese & Semitone & 59.38 & 36.46 & 2.60 & 15.19 \\
Summary prompt & Chinese & Leap & 57.29 & 45.31 & 67.71 & 91.56 \\
Summary prompt & Chinese & Stepwise & 77.60 & 48.96 & 75.00 & 29.11 \\\addlinespace[2pt]
No summary prompt & German & Leap & 78.12 & 33.33 & 77.60 & 82.08 \\
No summary prompt & German & Stepwise & 84.90 & 36.46 & 91.67 & 54.48 \\
Summary prompt & German & Leap & 60.21 & 63.35 & 60.73 & 82.08 \\
Summary prompt & German & Stepwise & 79.06 & 71.20 & 95.29 & 54.48 \\
\bottomrule\end{tabular*}
\end{table*}

\begin{exhibitprose}\small
\paragraph{Scale and likelihood.}
In Table~\ref{tab:mechanism-scaling}A, Chinese strict pentatonicity rises monotonically with Qwen scale (77.66\% at 4B to 97.40\% at 35B vs.\ 77.43\% human), while non-Qwen models stay lower; adding the empirical summary prompt trims 35B pentatonicity by only 5.73~pp ($[-10.94,-1.04]$). Table~\ref{tab:mechanism-scaling}B shows the Chinese semitone cue--production gap (36.46\% decision cues against 2.60\% produced and 15.19\% human), alongside persistent gaps from human rates in leaps (67.71\% against 91.56\%) and stepwise motion (75.00\% against 29.11\%). Consistent with probability sharpening over intact syntactic knowledge, Bach log-likelihood audits show Qwen prefers its own narrow completions over original chorales on 84.62\% of paired excerpts (52 pairs, $+0.1050$ nats/token) and over uniform valid baselines on 96.23--100.00\% of pairs.
\end{exhibitprose}

\Needspace{12\baselineskip}
\section{Seed results and verifier failures}\label{sec:appC}
\begin{table*}[tb!]\centering\fontsize{7.8}{9.4}\selectfont\setlength{\tabcolsep}{2.5pt}\renewcommand{\arraystretch}{1.04}
\caption{Results for 20 evaluated Folk-Scale policies. Policy suffixes give $\beta$. Unique matches 179 passes per checkpoint across the same 41 prompts as Table~\ref*{tab:tab3_folk_v3_v2}. Pitch and melody coverage use six eligible traditions. Pass@1, Unique and coverage are percentages. Vendi uses CLaMP~3. DIVER seed 42 reached the length cap repeatedly during final evaluation.}\label{tab:per_seed_folk}
\begin{tabular*}{\linewidth}{@{\extracolsep{\fill}}lrrrrrrrr@{}}\toprule
 & & \multicolumn{1}{c}{Uncond. (137)} & \multicolumn{5}{c}{Matched (equal valid draws)} & \multicolumn{1}{c@{}}{All valid}\\
\cmidrule(lr){3-3}\cmidrule(lr){4-8}\cmidrule(l){9-9}
Policy & Seed & Pass@1 & Unique & Pitch Cov. & Melody Cov. & CLaMP~3 Cov. & Vendi & FD $\downarrow$ \\\midrule
Binary & 17 & 55.38 & 49.41 & 73.21 & 73.97 & 58.83 & 3.86 & 0.394 \\
Binary & 42 & 49.36 & 51.65 & 78.42 & 96.72 & 68.46 & 4.54 & 0.344 \\
Binary & 103 & 55.47 & 45.84 & 75.54 & 74.12 & 64.41 & 4.37 & 0.350 \\
DIVER & 17 & 42.97 & 76.25 & 68.74 & 98.23 & 76.49 & 6.12 & 0.296 \\
DIVER & 103 & 50.00 & 66.53 & 69.78 & 90.50 & 82.77 & 5.21 & 0.287 \\
KL-Binary .002 & 17 & 56.57 & 96.79 & 76.37 & 83.61 & 74.31 & 4.28 & 0.329 \\
KL-Binary .002 & 42 & 46.99 & 99.48 & 76.74 & 91.02 & 92.50 & 5.88 & 0.233 \\
KL-Binary .002 & 103 & 50.55 & 98.35 & 75.46 & 78.82 & 94.31 & 5.60 & 0.205 \\
KL-Binary .005 & 17 & 39.51 & 99.44 & 80.24 & 81.73 & 90.32 & 5.74 & 0.226 \\
KL-Binary .005 & 42 & 38.96 & 91.45 & 73.09 & 83.07 & 83.83 & 5.58 & 0.264 \\
KL-Binary .005 & 103 & 44.16 & 98.60 & 77.87 & 82.61 & 81.22 & 5.97 & 0.264 \\
GroupOT .002 & 17 & 54.65 & 90.58 & 74.82 & 77.03 & 69.89 & 4.17 & 0.351 \\
GroupOT .002 & 42 & 44.07 & 99.52 & 83.90 & 87.40 & 89.57 & 5.77 & 0.231 \\
GroupOT .002 & 103 & 50.27 & 99.17 & 82.25 & 91.99 & 91.91 & 5.44 & 0.240 \\
GroupOT .005 & 17 & 41.33 & 99.48 & 84.13 & 81.71 & 92.87 & 6.01 & 0.216 \\
GroupOT .005 & 42 & 43.43 & 100.00 & 83.11 & 85.44 & 90.96 & 6.15 & 0.226 \\
GroupOT .005 & 103 & 42.52 & 100.00 & 82.86 & 81.77 & 78.14 & 6.01 & 0.267 \\
Human SFT & 17 & 53.83 & 98.08 & 94.81 & 96.79 & 97.77 & 5.93 & 0.153 \\
Human SFT & 42 & 54.56 & 98.67 & 95.24 & 97.43 & 98.09 & 5.69 & 0.154 \\
Human SFT & 103 & 54.20 & 98.74 & 95.39 & 95.44 & 98.09 & 5.82 & 0.156 \\
\bottomrule\end{tabular*}\end{table*}
\begin{table*}[tb!]\centering\fontsize{7.8}{9.4}\selectfont\setlength{\tabcolsep}{2.5pt}\renewcommand{\arraystretch}{1.04}
\caption{Per-seed results for Qwen3-8B APPS policies on all 180 problems (1,440 draws per policy). Matched columns share the exact same 61 common problems (397 matched draws per policy) across all 18 policies. KL-Binary $.0005$ is a matched-config control using fixed hyperparameters. Policy suffixes give $\beta$. Pass rates and coverage are percentages. Trunc.\ counts draws reaching the 1,024-token limit.}\label{tab:per_seed_apps}
\begin{tabular*}{\linewidth}{@{\extracolsep{\fill}}lrrrrrrrr@{}}\toprule
 & & \multicolumn{3}{c}{Uncond. (180 problems)} & \multicolumn{3}{c}{Matched (61 common problems)} & \multicolumn{1}{c@{}}{Uncond.}\\
\cmidrule(lr){3-5}\cmidrule(lr){6-8}\cmidrule(l){9-9}
Policy & Seed & Pass@1 & Pass@8 & L0 Cov@8 & AST Cov. & L0 Cov. & L2 Cov. & Trunc. \\\midrule
Binary & 17 & 46.94 & 67.22 & 21.48 & 73.29 & 75.90 & 73.47 & 40 \\
Binary & 42 & 46.46 & 65.56 & 17.44 & 71.93 & 72.43 & 71.79 & 66 \\
Binary & 103 & 46.39 & 66.67 & 20.00 & 73.33 & 75.50 & 72.62 & 29 \\
KL-Binary .0005 & 17 & 47.57 & 66.67 & 20.96 & 75.26 & 78.01 & 75.06 & 32 \\
KL-Binary .0005 & 42 & 44.51 & 61.67 & 17.70 & 73.03 & 71.59 & 73.50 & 57 \\
KL-Binary .0005 & 103 & 49.03 & 71.11 & 19.44 & 72.68 & 69.50 & 67.97 & 60 \\
DAPO-Div & 17 & 47.50 & 66.67 & 20.37 & 73.83 & 74.17 & 72.42 & 50 \\
DAPO-Div & 42 & 46.74 & 66.11 & 19.48 & 74.12 & 73.25 & 72.97 & 42 \\
DAPO-Div & 103 & 46.67 & 63.89 & 16.33 & 70.50 & 68.40 & 65.94 & 52 \\
DIVER & 17 & 47.01 & 64.44 & 15.78 & 70.98 & 67.57 & 64.43 & 48 \\
DIVER & 42 & 48.12 & 69.44 & 18.93 & 73.77 & 72.11 & 71.38 & 61 \\
DIVER & 103 & 47.64 & 66.11 & 16.67 & 68.98 & 67.87 & 66.13 & 51 \\
GroupOT ($\beta{=}0$) & 17 & 48.12 & 69.44 & 24.52 & 75.78 & 77.47 & 76.73 & 41 \\
GroupOT ($\beta{=}0$) & 42 & 48.89 & 66.67 & 23.96 & 77.11 & 78.46 & 77.44 & 37 \\
GroupOT ($\beta{=}0$) & 103 & 49.24 & 71.11 & 27.89 & 78.59 & 83.48 & 82.93 & 36 \\
\midrule
GroupOT .0005 & 17 & 49.03 & 69.44 & 23.96 & 76.19 & 78.68 & 79.12 & 35 \\
GroupOT .0005 & 42 & 52.50 & 70.00 & 28.41 & 79.50 & 81.24 & 80.75 & 42 \\
GroupOT .0005 & 103 & 53.82 & 75.00 & 31.44 & 81.41 & 83.20 & 81.83 & 55 \\
\bottomrule\end{tabular*}\end{table*}
\begin{table*}[tb!]
\centering\fontsize{7.8}{9.4}\selectfont
\setlength{\tabcolsep}{4pt}\renewcommand{\arraystretch}{1.04}
\caption{Folk-Free across eight traditions (Qwen3-8B, one training run per tuned policy). Self-SFT fine-tunes on the base model's own valid draws. Pitch Vendi uses all valid draws. \textbf{Bold} marks best equal-valid pitch coverage (\%). Ref.\ marks human-reference use.}
\label{tab:folk_free}
\begin{tabular*}{\linewidth}{@{\extracolsep{\fill}}lcrr@{}}\toprule
Policy & Ref. & Vendi (All valid) & Matched Cov.\ (\%)\\\midrule
Initial & --- & 5.33 & 43.4 \\
Self-SFT & --- & 5.19 & 43.5 \\\addlinespace[2pt]
Binary & --- & 6.07 & 46.8 \\
GAPO & --- & 8.19 & 59.0 \\
Distance & --- & 12.18 & 39.7 \\
DAPO-Div & --- & 9.17 & 75.8 \\
DIVER & --- & 9.80 & 73.8 \\\addlinespace[2pt]
GAIL & $\checkmark$ & 8.54 & 75.7 \\
Human SFT & $\checkmark$ & 6.64 & 82.4 \\
GroupOT ($\beta{=}0$) & $\checkmark$ & 4.49 & 84.1 \\
Guided GroupOT & $\checkmark$ & 5.10 & \textbf{87.4} \\
\bottomrule\end{tabular*}
\end{table*}

\begin{exhibitprose}\small
Tables~\ref{tab:per_seed_folk} and~\ref{tab:per_seed_apps} report the main Qwen policies (feature ablation in Table~\ref{tab:neural-metrics}); Folk-Scale pitch and melody coverage average six eligible traditions, while CLaMP~3 evaluates standardized symbolic inputs against its human pool.

\paragraph{DIVER seed 42.}
DIVER seed 42 reached step 1,000 as acceptance dropped from 32.53\% (steps 201--400) to 0.125\% (steps 801--1,000); the first 16 of 1,096 test draws took 11.66 hours averaging 14,497 tokens (seven hitting the 32,768-token cap). Evaluation paused under length-cap saturation, so the DIVER mean averages the two completed seeds (17: 42.97\%, 103: 50.00\%).

\paragraph{Uncertainty and counts.}
We order APPS candidates by hashing the problem ID with seed 20261120 within the official train and test splits, excluding overlaps in canonical URL or normalized question text. Row indices are local to each split. Of 5,000 source rows per split, 4,805 and 3,765 include a question, tests and solutions. We scan until each quota is met. Of 825 training candidates, 57 have invalid tests, 546 lack 15 distinct ASTs and 122 fail verification, leaving 100 problems. The first 207 test candidates yield 60 problems for model selection. Continuing the same order for 413 more yields 120 new problems evaluated with frozen policies (Table~\ref{tab:apps_prospective_split}). Of 620 test candidates, 212 lack 15 distinct ASTs and 228 fail verification.

Three-seed SDs use the sample estimator. We pair differences by seed and resample problems for single-seed intervals. Tables~\ref*{tab:tab2_apps_bach_qwen8b} and~\ref{tab:per_seed_apps} match 18 checkpoints on 61 common problems (397 draws/policy).

\paragraph{Folk-Scale control effects.}
Token entropy at $\xi{=}.005$ passes 53.38\% at 69.04\% matched neural coverage; $\xi{=}.020$ truncates 515/1,096 draws at 4K. Removing the 64-melody buffer cuts neural coverage by 10.90~pp and pitch Cov@8 from 26.81\% to 24.51\%, while single-seed additional-pass pitch gains over KL-Binary stay positive both with $H{=}64$ ($+2.05$~pp) and at $H{=}0$ ($+1.87$~pp). Clipping centered credit to $[-.2,1]$ costs 8 solved prompts and 4.58 pitch Cov@8 points ($[-7.44,-1.77]$); 25\% reference pools cost 4.51 pitch Cov@8 points, while 50\% pools reach 25.08\% pitch Cov@8 (46.35\% Pass@1, 87.45\% neural, 0.250 FD; Table~\ref*{tab:tab5_controls}).

\paragraph{Multi-reference Human SFT on APPS.}
Fine-tuning Qwen3-8B on multiple human solutions per training task (2 epochs, 376 steps, seed 17) reaches 23.96\% Pass@1 (345/1,440, $-19.17$~pp vs.\ Initial 43.12\%) and 48.89\% Pass@8 (88/180; vs.\ Initial 118, Binary 121, GroupOT$_0$ and GroupOT 125 solved). On 33 problems shared across ten seed-17 policies, Human SFT reaches 93.65\% matched AST and 95.29\% L0 coverage versus GroupOT's 73.79\%/86.60\% and Binary's 73.81\%/86.09\%.
\end{exhibitprose}
\begin{table*}[tb!]\centering\fontsize{7.4}{8.8}\selectfont\setlength{\tabcolsep}{2.0pt}\renewcommand{\arraystretch}{1.04}
\caption{APPS replication on the original 60 problems, held-out 120-problem extension (frozen policies), and combined 180 problems. Metrics are computed at problem granularity. Qwen3-8B and Ministral-3-8B means use seeds 17, 42 and 103. $^\dagger$KL-Binary $.0005$ is a matched-config control using fixed hyperparameters. L2 is normalized independent Cov@8. $\Delta$L2 gives the change from Binary (pp, 5,000 paired resamples, crossed over seeds and problems for three-seed rows; for KL-Binary, crossed 95\% CI $[-2.00,+1.10]$). \textbf{Bold} marks within-model split leaders and $\Delta$L2 estimates with CIs above zero.}\label{tab:apps_prospective_split}
\begin{tabular*}{\linewidth}{@{\extracolsep{\fill}}l rrr @{\;\;} rrr @{\;\;} rrrr@{}}\toprule
 & \multicolumn{3}{c}{Original (60 problems)} & \multicolumn{3}{c}{Held-out (120 problems)} & \multicolumn{4}{c@{}}{Combined (180 problems)}\\
\cmidrule(lr){2-4}\cmidrule(lr){5-7}\cmidrule(l){8-11}
Model / Policy & Pass@1 & Pass@8 & L2 & Pass@1 & Pass@8 & L2 & Pass@1 & Pass@8 & L2 & $\Delta$L2 over Binary \\\midrule
Qwen3-8B Binary (3-seed) & 44.0 & 64.4 & 15.7 & 47.9 & 67.5 & 20.4 & 46.6 & 66.5 & 18.9 & --- \\
Qwen3-8B KL-Binary .0005$^\dagger$ (3-seed) & 44.9 & 63.9 & 17.1 & 48.1 & 67.8 & 19.1 & 47.0 & 66.5 & 18.4 & $-0.46$ \\
Qwen3-8B DAPO-Div (3-seed) & 46.4 & 66.7 & 15.8 & 47.3 & 65.0 & 18.8 & 47.0 & 65.6 & 17.8 & $-1.04$ \\
Qwen3-8B DIVER (3-seed) & 46.4 & 66.1 & 14.6 & 48.2 & 66.9 & 16.9 & 47.6 & 66.7 & 16.1 & $-2.72$ \\
Qwen3-8B GroupOT ($\beta{=}0$, 3-seed) & 47.6 & \textbf{70.6} & \textbf{25.3} & 49.3 & 68.3 & 22.6 & 48.8 & 69.1 & 23.5 & $\boldsymbol{+4.69}\,[+1.40,+7.85]$ \\
Qwen3-8B GroupOT .0005 (3-seed) & \textbf{49.4} & 70.0 & 22.8 & \textbf{53.0} & \textbf{72.2} & \textbf{27.1} & \textbf{51.8} & \textbf{71.5} & \textbf{25.7} & $\boldsymbol{+6.83}\,[+0.85,+12.46]$ \\
\midrule
Ministral-3-8B Binary (3-seed) & 47.1 & 72.8 & 24.2 & 42.5 & 66.9 & 21.5 & 44.0 & 68.9 & 22.4 & --- \\
Ministral-3-8B GroupOT ($\beta{=}0$, 3-seed) & 47.8 & 74.4 & \textbf{34.0} & 42.9 & 69.7 & 29.4 & 44.6 & 71.3 & 31.0 & $\boldsymbol{+8.54}\,[+4.81,+12.78]$ \\
Ministral-3-8B GroupOT .0005 (3-seed) & \textbf{50.1} & \textbf{75.6} & 33.6 & \textbf{45.9} & \textbf{72.2} & \textbf{33.7} & \textbf{47.3} & \textbf{73.3} & \textbf{33.6} & $\boldsymbol{+11.21}\,[+7.51,+15.04]$ \\
\midrule
Gemma-3-12B Binary (seed 17) & \textbf{44.2} & \textbf{53.3} & 16.2 & 48.1 & \textbf{55.8} & 17.0 & \textbf{46.8} & \textbf{55.0} & 16.7 & --- \\
Gemma-3-12B GroupOT ($\beta{=}0$, seed 17) & 41.9 & 48.3 & \textbf{17.6} & \textbf{48.8} & 55.0 & \textbf{18.0} & 46.5 & 52.8 & \textbf{17.9} & $+1.11\,[-1.15,+3.59]$ \\
\bottomrule\end{tabular*}
\end{table*}

\Needspace{10\baselineskip}
\subsection{Verifier attribution and temperature controls}
\begin{table*}[tb!]\centering\fontsize{7.6}{9.0}\selectfont\renewcommand{\arraystretch}{1.03}
\caption{Qwen rule failures at seed 17. We vary $T$ for KL-Binary at $\beta=.002$ and $\beta$ for GroupOT at $T=.6$. Each cell gives total triggers followed by failures attributable solely to that rule among outputs assessed on every rule.}\label{tab:qwenrules}
\begin{tabular*}{\linewidth}{@{\extracolsep{\fill}}lrrrrrr@{}}\toprule
 & \multicolumn{6}{c@{}}{Uncond. (1,096 attempts per policy)}\\
\cmidrule(l){2-7}
 & \multicolumn{4}{c}{KL-Binary ($\beta=.002$)} & \multicolumn{2}{c@{}}{GroupOT ($T=.6$)}\\
\cmidrule(lr){2-5}\cmidrule(l){6-7}
Rule & $T=.6$ & $T=.8$ & $T=1.0$ & $T=1.2$ & $\beta=.002$ & $\beta=.005$ \\\midrule
format & 0/0 & 0/0 & 1/0 & 1/0 & 0/0 & 0/0 \\
note\_count & 30/15 & 35/15 & 42/11 & 68/18 & 55/27 & 96/38 \\
vocal\_register & 0/0 & 0/0 & 0/0 & 0/0 & 0/0 & 0/0 \\
vocal\_span & 1/0 & 5/0 & 25/3 & 113/3 & 2/0 & 27/5 \\
pitch\_classes\_ge4 & 0/0 & 0/0 & 0/0 & 0/0 & 1/0 & 11/1 \\
pitch\_dominance\_lt\_half & 3/1 & 6/5 & 1/0 & 0/0 & 0/0 & 6/2 \\
leap\_within\_octave & 15/2 & 36/10 & 83/15 & 220/27 & 7/2 & 15/3 \\
tritone\_leap & 29/1 & 48/8 & 75/10 & 126/18 & 40/7 & 34/5 \\
leap\_recovery & 38/9 & 92/26 & 162/48 & 276/51 & 24/4 & 53/13 \\
finalis & 18/6 & 22/6 & 26/10 & 65/12 & 6/3 & 29/12 \\
outside\_cap & 441/355 & 463/329 & 496/306 & 556/253 & 454/372 & 556/411 \\\bottomrule\end{tabular*}\end{table*}
\begin{table*}[tb!]\centering\fontsize{7.4}{8.8}\selectfont\setlength{\tabcolsep}{1.2pt}\renewcommand{\arraystretch}{1.03}
\caption{Rule failures under Gemma and Llama policies (total triggers / sole failures, 1,096 attempts per policy; KL-Bin.: KL-Binary at $\beta{=}.002$ and $.005$). Llama Binary stopped before final evaluation.}\label{tab:familyrules}
\begin{tabular*}{\linewidth}{@{\extracolsep{\fill}}lrrrrrrrrr@{}}\toprule
 & \multicolumn{5}{c}{Gemma, Uncond. (1,096)} & \multicolumn{4}{c@{}}{Llama, Uncond. (1,096)}\\
\cmidrule(lr){2-6}\cmidrule(l){7-10}
Rule & Initial & Binary & KL-Bin. .002 & KL-Bin. .005 & GroupOT .005 & Initial & KL-Bin. .002 & KL-Bin. .005 & GroupOT .005 \\\midrule
format & 0/0 & 0/0 & 0/0 & 0/0 & 0/0 & 715/0 & 0/0 & 1/0 & 0/0 \\
note\_count & 202/73 & 22/6 & 14/6 & 21/14 & 37/27 & 69/6 & 7/6 & 12/7 & 6/1 \\
vocal\_register & 0/0 & 0/0 & 0/0 & 1/0 & 0/0 & 1/0 & 2/0 & 0/0 & 0/0 \\
vocal\_span & 120/42 & 0/0 & 9/3 & 6/2 & 2/0 & 97/4 & 6/0 & 1/0 & 0/0 \\
pitch\_classes\_ge4 & 7/2 & 0/0 & 6/3 & 0/0 & 0/0 & 0/0 & 1/1 & 0/0 & 0/0 \\
pitch\_dominance\_lt\_half & 0/0 & 1/0 & 5/3 & 0/0 & 9/3 & 0/0 & 2/0 & 3/1 & 6/1 \\
leap\_within\_octave & 9/0 & 0/0 & 2/0 & 0/0 & 2/0 & 80/6 & 8/1 & 6/2 & 3/1 \\
tritone\_leap & 30/3 & 0/0 & 3/1 & 6/0 & 2/0 & 23/4 & 48/6 & 36/6 & 19/4 \\
leap\_recovery & 25/2 & 14/3 & 7/3 & 3/1 & 13/4 & 100/9 & 13/6 & 12/7 & 13/4 \\
finalis & 10/5 & 0/0 & 3/0 & 0/0 & 1/0 & 17/1 & 0/0 & 2/1 & 1/1 \\
outside\_cap & 562/365 & 370/342 & 369/348 & 386/367 & 424/395 & 252/120 & 290/239 & 369/330 & 376/343 \\\bottomrule\end{tabular*}\end{table*}

\begin{table*}[tb!]
\centering\fontsize{7.6}{9.0}\selectfont\setlength{\tabcolsep}{2pt}\renewcommand{\arraystretch}{1.03}
\caption{Qwen3-8B, Folk-Scale at fixed $\beta=.005$ (seeds 17, 42 and 103). Counts use all 3,288 draws per policy. Triggers can overlap. A sole failure requires a parsed output assessed on every rule with only that rule violated. Differences use all attempts (GroupOT minus KL-Binary, pp, 5,000 paired resamples crossing seeds and prompts, 95\% intervals).}\label{tab:fixed-rules}
\begin{tabular*}{\linewidth}{@{\extracolsep{\fill}}lrrrrrr@{}}\toprule
& \multicolumn{3}{c}{Uncond. triggers} & \multicolumn{3}{c@{}}{Uncond. sole failures}\\
\cmidrule(lr){2-4}\cmidrule(l){5-7}
Rule & KL-Binary & GroupOT & $\Delta$ rate & KL-Binary & GroupOT & $\Delta$ rate\\\midrule
format & 0 & 0 & $+0.00\,[0.00,0.00]$ & 0 & 0 & $+0.00\,[0.00,0.00]$ \\
note\_count & 248 & 241 & $-0.21\,[-1.64,1.34]$ & 103 & 101 & $-0.06\,[-1.00,1.07]$ \\
vocal\_register & 1 & 0 & $-0.03\,[-0.12,0.00]$ & 0 & 0 & $+0.00\,[0.00,0.00]$ \\
vocal\_span & 56 & 66 & $+0.30\,[-1.28,1.70]$ & 8 & 10 & $+0.06\,[-0.40,0.49]$ \\
pitch\_classes\_ge4 & 43 & 30 & $-0.40\,[-1.34,0.43]$ & 6 & 7 & $+0.03\,[-0.27,0.40]$ \\
pitch\_dominance\_lt\_half & 29 & 16 & $-0.40\,[-1.28,0.43]$ & 6 & 5 & $-0.03\,[-0.36,0.30]$ \\
leap\_within\_octave & 52 & 87 & $+1.06\,[-0.58,2.83]$ & 7 & 8 & $+0.03\,[-0.30,0.36]$ \\
tritone\_leap & 104 & 96 & $-0.24\,[-1.34,0.97]$ & 11 & 14 & $+0.09\,[-0.24,0.46]$ \\
leap\_recovery & 195 & 232 & $+1.13\,[-2.74,4.47]$ & 48 & 56 & $+0.24\,[-0.94,1.52]$ \\
finalis & 125 & 92 & $-1.00\,[-3.10,0.82]$ & 42 & 32 & $-0.30\,[-1.28,0.55]$ \\
outside\_cap & 1685 & 1626 & $-1.79\,[-5.81,1.34]$ & 1232 & 1195 & $-1.13\,[-4.93,2.16]$ \\
\bottomrule\end{tabular*}
\end{table*}

\begin{table*}[tb!]\centering\fontsize{7.2}{8.5}\selectfont
\caption{Temperature $T$ at seed 17. Policy suffixes give $\beta$. Valid counts draws and Solved counts prompts with a pass. UniqueValid@8 counts distinct passes per problem. AST, independent (L0), pitch and melody scores are Cov@8 (\%). CLaMP~3 matches 47 passes.}\label{tab:temperatures}
\setlength{\tabcolsep}{1.6pt}\renewcommand{\arraystretch}{1.02}
\begin{tabular*}{\linewidth}{@{\extracolsep{\fill}}lr rrrrrr@{\hspace{8pt}}rrrrrr@{}}\toprule
& & \multicolumn{6}{c}{Gemma APPS, Uncond. (180 problems, 1,440 draws)} & \multicolumn{6}{c@{}}{Ministral APPS, Uncond. (180 problems, 1,440 draws)}\\
\cmidrule(lr){3-8}\cmidrule(l){9-14}
Policy & $T$ & Valid & Solved & UniqueValid@8 & AST & L0 & Trunc. & Valid & Solved & UniqueValid@8 & AST & L0 & Trunc.\\\midrule
Binary & 0.6 & 674 & 99 & 1.406 & 10.33 & 8.63 & 31 & 670 & 126 & 3.050 & 23.85 & 22.78 & 685\\
Binary & 0.8 & 668 & 99 & 1.528 & 10.85 & 8.41 & 13 & 627 & 126 & 3.017 & 26.26 & 27.00 & 728\\
Binary & 1.0 & 675 & 103 & 1.683 & 11.00 & 8.93 & 8 & 563 & 120 & 2.806 & 22.89 & 22.96 & 829\\
Binary & 1.2 & 672 & 101 & 1.861 & 12.04 & 9.22 & 5 & 505 & 108 & 2.578 & 23.00 & 22.70 & 905\\
GroupOT ($\beta{=}0$) & 0.6 & 669 & 95 & 1.178 & 12.56 & 14.59 & 55 & 623 & 130 & 2.544 & 28.78 & 35.33 & 659\\
GroupOT .0005 & 0.6 & \multicolumn{6}{c}{---} & 680 & 128 & 2.889 & 28.41 & 36.11 & 579\\\bottomrule
\end{tabular*}
\par\medskip
\begin{tabular*}{\linewidth}{@{\extracolsep{\fill}}lrrrrrrr@{}}\toprule
APPS Binary (180 problems) & $T$ & Valid & Solved & UniqueValid@8 & AST Cov@8 & L0 Cov@8 & Trunc.\\\midrule
Qwen3-8B & 0.6 & 676 & 121 & 1.867 & 19.07 & 21.48 & 40\\
 & 0.8 & 698 & 122 & 2.083 & 20.63 & 21.56 & 30\\
 & 1.0 & 699 & 124 & 2.267 & 19.74 & 21.70 & 32\\
 & 1.2 & 676 & 120 & 2.289 & 20.33 & 22.22 & 29\\
Qwen3-4B & 0.6 & 595 & 108 & 1.672 & 17.19 & 17.48 & 61\\
 & 0.8 & 607 & 112 & 1.878 & 18.56 & 19.33 & 63\\
 & 1.0 & 616 & 115 & 2.072 & 20.22 & 20.52 & 57\\
 & 1.2 & 607 & 117 & 2.194 & 20.89 & 21.89 & 50\\
Llama-3.1-8B & 0.6 & 263 & 67 & 1.156 & 12.00 & 14.48 & 1\\
 & 0.8 & 261 & 71 & 1.261 & 13.04 & 14.74 & 2\\
 & 1.0 & 246 & 72 & 1.267 & 13.96 & 12.93 & 4\\
 & 1.2 & 228 & 64 & 1.217 & 12.74 & 12.93 & 2\\
\bottomrule\end{tabular*}
\par\medskip
\begin{tabular*}{\linewidth}{@{\extracolsep{\fill}}lrrrrrrrrr@{}}\toprule
 & & \multicolumn{4}{c}{Uncond. (1,096 draws / 137 / 124 prompts)} & \multicolumn{3}{c}{Matched (47 draws)} & \multicolumn{1}{c@{}}{All valid}\\
\cmidrule(lr){3-6}\cmidrule(lr){7-9}\cmidrule(l){10-10}
Qwen folk & $T$ & Valid & Solved & Pitch (\%) & Melody (\%) & CLaMP~3 Cov.\ (\%) & Density & Vendi & FD $\downarrow$\\\midrule
KL-Binary .002 & 0.6 & 620 & 92 & 22.55 & 32.03 & 74.31 & 0.8472 & 4.2796 & 0.3288\\
KL-Binary .002 & 0.8 & 556 & 93 & 26.60 & 37.70 & 78.78 & 0.8641 & 4.6266 & 0.3102\\
KL-Binary .002 & 1.0 & 477 & 94 & 27.50 & 41.48 & 79.52 & 0.8259 & 5.1035 & 0.2962\\
KL-Binary .002 & 1.2 & 327 & 89 & 23.77 & 36.54 & 81.76 & 0.8734 & 5.3155 & 0.2750\\
GroupOT .002 & 0.6 & 599 & 92 & 22.36 & 24.44 & 69.89 & 0.7667 & 4.1719 & 0.3513\\
GroupOT .005 & 0.6 & 453 & 93 & 26.81 & 30.15 & 92.87 & 0.9810 & 6.0069 & 0.2164\\
GroupOT .005 & 0.8 & 403 & 95 & 29.78 & 33.73 & 94.10 & 1.0238 & 6.0027 & 0.2012 \\
GroupOT .005 & 1.0 & 335 & 93 & 29.25 & 32.89 & 92.66 & 0.9461 & 6.3117 & 0.2056 \\
\bottomrule
\end{tabular*}\end{table*}

\begin{table*}[tb!]\centering\fontsize{7.4}{8.8}\selectfont\setlength{\tabcolsep}{2.2pt}\renewcommand{\arraystretch}{1.04}
\caption{Folk-Scale tonal-mode analysis (Qwen3-8B, three-seed mean $\pm$ SD where indicated; KL-Binary $.04$ and Verbalized use seed 17). Panel~A gives strict pentatonicity (\% of valid draws fitting any transposed major pentatonic scale) by tradition. Panel~B reports scale-degree 4 (Fa) and 7 (Ti) recovery on European major-mode melodies (three-seed mean $\pm$ SD, pooled valid $n$) and pooled out-of-scale note distributions on Chinese melodies relative to task core pitch classes (0, 1--2 bianyin, 3+ drift; Chinese valid $n$: human 16, Binary 72, KL-Binary $.002$ 94, KL-Binary $.005$ 40, GroupOT $.005$ 64, Verbalized 31).}\label{tab:folk-pentatonic-audit}
\begin{tabular*}{\linewidth}{@{\extracolsep{\fill}}lrrrrrrr@{}}\toprule
\textbf{A.} Policy & Alsatian & Austrian & German & Swiss & Yugoslav & Euro-5 & Chinese \\\midrule
Human test refs & 0.0 & 0.0 & 0.0 & 8.3 & 0.0 & 1.4 & 56.2 \\
Binary ($\beta{=}0$, 3-seed) & 52.8$\pm$43.7 & 53.8$\pm$33.4 & 49.8$\pm$42.3 & 67.6$\pm$29.1 & 63.8$\pm$55.4 & 56.8$\pm$39.0 & 95.7$\pm$1.1 \\
KL-Binary $.002$ (3-seed) & 25.8$\pm$26.3 & 27.9$\pm$29.0 & 38.2$\pm$22.4 & 42.1$\pm$30.4 & 35.2$\pm$34.8 & 33.4$\pm$28.0 & 81.8$\pm$1.7 \\
KL-Binary $.005$ (3-seed) & 7.0$\pm$9.8 & 5.1$\pm$4.9 & 13.8$\pm$12.5 & 17.6$\pm$19.6 & 6.1$\pm$5.3 & 9.3$\pm$9.2 & 40.1$\pm$29.6 \\
GroupOT $.005$ (3-seed) & 9.4$\pm$7.6 & 10.4$\pm$7.5 & 13.9$\pm$6.3 & 16.7$\pm$12.6 & 11.6$\pm$10.2 & 12.2$\pm$8.2 & 58.6$\pm$20.2 \\
KL-Binary $.04$ (seed 17) & 8.0 & 1.1 & 2.2 & 8.2 & 2.2 & 3.5 & 50.0 \\
Verbalized (seed 17) & 63.8 & 63.3 & 65.5 & 79.5 & 74.7 & 68.5 & 83.9 \\
\bottomrule\end{tabular*}\par\medskip
\begin{tabular*}{\linewidth}{@{\extracolsep{\fill}}lrrrrrr@{\quad}rrr@{}}\toprule
 & \multicolumn{6}{c@{\quad}}{European major-mode melodies (\%)} & \multicolumn{3}{c@{}}{Chinese outside notes (\%)}\\
\cmidrule(r{1em}){2-7}\cmidrule(l){8-10}
\textbf{B.} Policy & Valid $n$ & Pent. & Fa share & Ti share & w/ Fa & w/ Ti & 0 out & 1--2 out & 3+ out \\\midrule
Human test refs & 64 & 1.6 & 10.96 & 4.33 & 89.1 & 46.9 & 56.2 & 43.8 & 0.0 \\
Binary ($\beta{=}0$, 3-seed) & 1,505 & 56.6$\pm$38.8 & 9.73$\pm$.99 & 9.11$\pm$3.14 & 68.7$\pm$4.5 & 42.6$\pm$23.9 & 88.9 & 11.1 & 0.0 \\
KL-Binary $.002$ (3-seed) & 1,411 & 36.1$\pm$27.7 & 11.18$\pm$1.87 & 6.24$\pm$.70 & 70.2$\pm$3.7 & 38.1$\pm$2.7 & 63.8 & 31.9 & 4.3 \\
KL-Binary $.005$ (3-seed) & 1,161 & 9.7$\pm$9.7 & 11.73$\pm$1.20 & 9.24$\pm$2.54 & 78.6$\pm$4.3 & 57.4$\pm$14.4 & 37.5 & 47.5 & 15.0 \\
GroupOT $.005$ (3-seed) & 1,186 & 12.9$\pm$8.6 & 13.20$\pm$.50 & 7.25$\pm$1.14 & 79.5$\pm$2.2 & 46.8$\pm$6.6 & 54.7 & 43.8 & 1.6 \\
Verbalized (seed 17) & 534 & 70.0 & 8.73 & 6.72 & 66.1 & 32.0 & 64.5 & 22.6 & 12.9 \\
\bottomrule\end{tabular*}
\end{table*}

\subsection{Sampling budgets and general capabilities}
\begin{figure*}[tb!]\centering
\includegraphics[width=\textwidth]{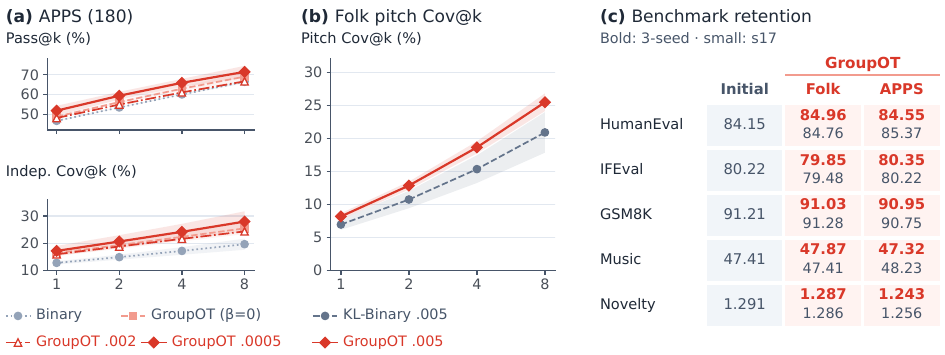}
\caption{Sampling-budget curves across three seeds (a,b, $\pm1$ SD; GroupOT $.002$ in panel a uses one seed) and Qwen3-8B retention relative to Initial (c; Music: MusicTheoryBench acc.\%, Novelty: NoveltyBench Vendi). Bold values average three seeds; smaller type shows seed 17.}\label{fig:figA6_budget_retention}
\end{figure*}

\Needspace{18\baselineskip}
\begin{table*}[tb!]\centering\fontsize{7.2}{8.3}\selectfont\setlength{\tabcolsep}{2.2pt}\renewcommand{\arraystretch}{1.01}
\caption{General capability retention across single-seed Qwen3-8B retention checks (identical frozen inputs and scoring; MusicTheory: MusicTheoryBench; main Folk-Scale/APPS policies and SFT controls use seed 17, while early Folk-Free and Bach RLVR runs marked $^\ddagger$ use seed 1). Parentheses give changes from Initial (pp for accuracies; Vendi units for NoveltyBench embedding Vendi over all 100 prompts, counting incomplete grids as zero). Multitask SFT exhibits severe format and accuracy degradation on GSM8K (271 compared with 9 format errors) and HumanEval (46 test failures, 4 truncations).}\label{tab:retention-controls}
\begin{tabular*}{\linewidth}{@{\extracolsep{\fill}}lrrrrr@{}}\toprule
Policy & MusicTheory (367) & HumanEval (164) & IFEval strict (541) & GSM8K (1,319) & NoveltyBench (100) \\\midrule
Initial (Qwen3-8B) & 47.41 & 84.15 & 80.22 & 91.21 & 1.291 \\
\midrule
\multicolumn{6}{@{}l}{\itshape Main RLVR policies (Folk-Scale and APPS, seed 17)}\\
Folk KL-Binary $.005$ & 47.14 ($-0.27$) & 85.37 ($+1.22$) & 80.22 ($0.00$) & 91.43 ($+0.23$) & 1.294 ($+0.003$) \\
Folk GroupOT $.005$ & 47.41 ($0.00$) & 84.76 ($+0.61$) & 79.48 ($-0.74$) & 91.28 ($+0.08$) & 1.286 ($-0.005$) \\
APPS GroupOT ($\beta{=}0$) & 46.32 ($-1.09$) & 85.37 ($+1.22$) & 79.67 ($-0.55$) & 91.21 ($0.00$) & 1.265 ($-0.026$) \\
APPS GroupOT ($w{=}1,\beta{=}.002$) & 47.96 ($+0.54$) & 82.93 ($-1.22$) & 80.96 ($+0.74$) & 90.52 ($-0.68$) & 1.255 ($-0.036$) \\
APPS GroupOT $.0005$ & 48.23 ($+0.82$) & 85.37 ($+1.22$) & 80.22 ($0.00$) & 90.75 ($-0.45$) & 1.256 ($-0.035$) \\
\midrule
\multicolumn{6}{@{}l}{\itshape Supplementary RLVR (seed 1$^\ddagger$) and SFT (seed 17) controls}\\
Folk-Free Binary$^\ddagger$ & 49.05 ($+1.63$) & 85.37 ($+1.22$) & 80.59 ($+0.37$) & 91.13 ($-0.08$) & 1.280 ($-0.011$) \\
Folk-Free Guided GroupOT$^\ddagger$ & 46.32 ($-1.09$) & 84.76 ($+0.61$) & 80.22 ($0.00$) & 91.43 ($+0.23$) & 1.268 ($-0.023$) \\
Bach GroupOT ($\beta{=}0$)$^\ddagger$ & 47.68 ($+0.27$) & 84.76 ($+0.61$) & 81.15 ($+0.92$) & 91.21 ($0.00$) & 1.294 ($+0.003$) \\
Folk-Free Human SFT & 46.05 ($-1.36$) & 83.54 ($-0.61$) & 79.48 ($-0.74$) & 91.13 ($-0.08$) & 1.264 ($-0.027$) \\
Multitask SFT & 52.59 ($+5.18$) & \textbf{62.80} ($-21.34$) & 79.11 ($-1.11$) & \textbf{67.63} ($-23.58$) & 1.507 ($+0.216$) \\
\bottomrule\end{tabular*}
\end{table*}

\begin{exhibitprose}\small
Figure~\ref{fig:figA6_budget_retention} spans all 180 APPS problems (raw features) and 124 folk prompts; on 120 held-out problems after L2 normalization against matched KL-Binary (Figure~\ref*{fig:fig3_scaling_and_retention}c), the crossed 95\% CI is $[1.33,14.96]$~pp ($[0.06,13.46]$ vs.\ Binary, Table~\ref{tab:pass-budget}). Table~\ref{tab:folk-pentatonic-audit} breaks down per-tradition pentatonicity and European major-mode Fa/Ti recovery at $\beta{=}.005$; NoveltyBench uses 10 draws/prompt. In Table~\ref{tab:retention-controls}, every RLVR policy stays within 1.63~pp of Initial on all four accuracy benchmarks (main GroupOT policies within 1.22~pp), whereas Multitask SFT drops HumanEval by 21.34~pp and GSM8K by 23.58~pp.
\end{exhibitprose}
\par\vspace{2pt}\noindent\begin{minipage}{\linewidth}
\centering\fontsize{7.4}{8.6}\selectfont\setlength{\tabcolsep}{2.5pt}\renewcommand{\arraystretch}{1.01}
\begin{tabular*}{\linewidth}{@{\extracolsep{\fill}}lrrrrrrr@{}}
\toprule
\multicolumn{8}{@{}l}{\textbf{Single-run APPS controls.} Seed 17, 180 problems, unconditioned rates (\%).}\\
 & Initial & Binary & Distance & Guided & Human SFT & Verbalized & GroupOT $.0005$\\
\midrule
Pass@1 & 43.12 & 46.94 & 48.26 & 48.61 & 23.96 & 52.71 & 49.03 \\
Pass@8 & 65.56 & 67.22 & 65.56 & 69.44 & 48.89 & 75.00 & 69.44 \\
L2 Cov@8 & 18.93 & 20.70 & 16.19 & 21.56 & 23.70 & 24.59 & 21.30 \\
\bottomrule
\end{tabular*}
\end{minipage}\par\vspace{4pt}
\begin{exhibitprose}\small
Reference-free Distance lowers APPS L2 coverage vs.\ Binary ($-4.52$~pp $[-6.89,-2.30]$, Table~\ref{tab:wrapper-control}), mirroring Folk-Free, while Guided GroupOT moves $+0.85$~pp $[-1.26,+3.19]$ over Binary ($+0.26$~pp $[-2.15,+2.67]$ vs.\ GroupOT $.0005$). At seed 17, GroupOT reaches 21.30\% unconditional L2 on 180 problems, trailing Verbalized Binary by 3.30~pp ($+3.33\,[-0.28,6.89]$ for Verbalized held-out). At matched budgets GroupOT reaches 81.90\% against 80.61\% (Table~\ref{tab:prompt-controls}A). Panel~C crosses training and prompting over three seeds. Moving GroupOT $\beta$ from $.002$ to $.0005$ lifts solves from 120 to 125 (raw coverage 24.33\%$\to$23.96\%).

\paragraph{Boundary effects.}
For Gemma and Llama, out-of-scale cap violations shift by $+38$ $[3,75]$ and $+7$ $[-14,28]$ (Table~\ref{tab:familyrules}), while Qwen KL-Binary vs.\ GroupOT rule intervals span zero (Tables~\ref{tab:qwenrules},~\ref{tab:fixed-rules}). In Table~\ref{tab:temperatures}, warming KL-Binary $.002$ to $T{=}1.0$ reaches 27.50\% pitch and 79.52\% CLaMP~3 (FD 0.296), whereas GroupOT $.005$ hits 92.87\% CLaMP~3 at $T{=}.6$. On Chinese Folk-Free (192 draws/$T$), warming Qwen3.6-35B from $T{=}.3$ to $1.3$ keeps strict pentatonicity at 97.92\%--99.48\% as $\hat\gamma$ softens from $1.667$ to $1.232$ ($1.608$ at $.8$, $1.459$ at $1.0$; $T{=}2.0$ yields 1/192 valid).
\end{exhibitprose}
\Needspace{14\baselineskip}
\subsection{Which passes account for the coverage gap?}
\begingroup\setlength{\multicolsep}{4pt}
\begin{table*}[tb!]
\centering\fontsize{7.8}{9.3}\selectfont\setlength{\tabcolsep}{2.5pt}\renewcommand{\arraystretch}{1.04}
\caption{Folk-Scale at $\beta=.005$. Near matches give counts and percentages among all passes on 137 prompts. We filter each full pool first, then re-match valid draws across all six checkpoints. Pitch coverage (\%) averages six traditions equally. Differences (GroupOT minus KL-Binary, pp) use unrounded values.}\label{tab:novel-pitch}
\begin{tabular*}{\linewidth}{@{\extracolsep{\fill}}lrrrrrrrr@{}}\toprule
& \multicolumn{3}{c}{Matched, original} & \multicolumn{2}{c}{Training near matches / passes} & \multicolumn{3}{c@{}}{Matched after filtering}\\
\cmidrule(lr){2-4}\cmidrule(lr){5-6}\cmidrule(l){7-9}
Seed & KL-Binary & GroupOT & $\Delta$ & KL-Binary & GroupOT & KL-Binary & GroupOT & $\Delta$\\\midrule
17 & $80.24$ & $84.13$ & $+3.88$ & 110/433 (25.40\%) & 90/453 (19.87\%) & $82.73$ & $85.51$ & $+2.79$ \\
42 & $73.09$ & $83.11$ & $+10.02$ & 177/427 (41.45\%) & 62/476 (13.03\%) & $73.16$ & $81.99$ & $+8.83$ \\
103 & $77.87$ & $82.86$ & $+4.98$ & 109/484 (22.52\%) & 70/466 (15.02\%) & $78.89$ & $81.72$ & $+2.83$ \\
\midrule
Mean & $77.07$ & $83.37$ & $+6.30$ & --- & --- & $78.26$ & $83.07$ & $+4.82$ \\
\bottomrule\end{tabular*}
\par\smallskip\footnotesize\raggedright The crossed seed--prompt 95\% interval is $[+0.68,+10.68]$ pp, conditional on sufficient valid draws. We excluded 1,386 of 5,000 resamples because at least one tradition had fewer than four available passes in a checkpoint.
\end{table*}

\Needspace{28\baselineskip}
\begin{table*}[tb!]
\centering\fontsize{7.8}{9.3}\selectfont\setlength{\tabcolsep}{1.3pt}\renewcommand{\arraystretch}{1.04}
\caption{Within-prompt coverage differences (pp, crossed 95\% intervals). Folk compares GroupOT with KL-Binary. APPS uses L2 against Binary, except $^\dagger$ against KL-Binary $.0005$. All columns keep every prompt. The 180 problems include the 120 held-out problems. The additional gap subtracts the one-pass gap from the equal-budget gap. The lower panel excludes $^\dagger$.}\label{tab:pass-budget}
\begin{tabular*}{\linewidth}{@{\extracolsep{\fill}}lrrrr@{}}\toprule
& Uncond. & \multicolumn{3}{c@{}}{Matched within prompt}\\
\cmidrule(lr){2-2}\cmidrule(l){3-5}
View / policy & Cov@8 & Equal passes & One random pass & Additional passes\\\midrule
Folk Pitch & $+4.57\,[0.69,8.68]$ & $+3.98\,[1.43,6.75]$ & $+1.41\,[0.24,2.58]$ & $+2.57\,[0.91,4.40]$ \\
Folk Melody & $+4.42\,[-0.99,9.94]$ & $+2.85\,[-0.86,6.80]$ & $+1.53\,[-0.01,3.48]$ & $+1.32\,[-1.38,3.70]$ \\
\addlinespace[3pt]
APPS 120 GroupOT & $+6.67\,[0.06,13.46]$ & $+4.33\,[0.11,9.16]$ & $+4.22\,[0.98,8.34]$ & $+0.11\,[-1.66,2.20]$ \\
APPS 120 GroupOT$^\dagger$ & $+8.06\,[1.33,14.96]$ & $+5.44\,[0.88,10.75]$ & $+4.41\,[0.77,9.25]$ & $+1.04\,[-0.62,2.99]$ \\
APPS 120 GroupOT ($\beta{=}0$) & $+2.20\,[-1.17,5.61]$ & $+1.53\,[-1.15,4.56]$ & $+2.25\,[0.42,4.50]$ & $-0.72\,[-2.19,0.68]$ \\
\addlinespace[3pt]
APPS 180 GroupOT & $+6.83\,[0.85,12.46]$ & $+4.79\,[0.60,9.18]$ & $+4.96\,[2.01,8.47]$ & $-0.17\,[-1.85,1.67]$ \\
APPS 180 GroupOT ($\beta{=}0$) & $+4.69\,[1.40,7.85]$ & $+3.66\,[0.91,6.57]$ & $+3.87\,[1.98,6.13]$ & $-0.21\,[-1.70,1.21]$ \\
\bottomrule\end{tabular*}
\par\medskip
\begin{tabular*}{\linewidth}{@{\extracolsep{\fill}}lrrrrrrrrr@{}}\toprule
 & \multicolumn{3}{c}{Both pass ($m\ge1$)} & \multicolumn{3}{c}{Both pass twice ($m\ge2$)} & \multicolumn{3}{c@{}}{Additional gap (pp)}\\
\cmidrule(lr){2-4}\cmidrule(lr){5-7}\cmidrule(l){8-10}
View / policy & 17 & 42 & 103 & 17 & 42 & 103 & 17 & 42 & 103\\\midrule
Folk Pitch & 72 & 68 & 73 & 61 & 56 & 65 & $+2.05$ & $+3.92$ & $+1.74$ \\
Folk Melody & 72 & 68 & 73 & 61 & 56 & 65 & $+2.02$ & $+3.14$ & $-1.20$ \\
APPS 120 GroupOT & 75 & 72 & 78 & 64 & 65 & 67 & $-1.07$ & $+1.36$ & $+0.03$ \\
APPS 120 GroupOT ($\beta{=}0$) & 75 & 73 & 75 & 61 & 66 & 66 & $-1.24$ & $-0.98$ & $+0.07$ \\
APPS 180 GroupOT & 113 & 107 & 112 & 96 & 98 & 94 & $-1.54$ & $+1.06$ & $-0.02$ \\
APPS 180 GroupOT ($\beta{=}0$) & 113 & 109 & 110 & 93 & 100 & 95 & $-0.94$ & $+0.19$ & $+0.12$ \\
\bottomrule\end{tabular*}
\end{table*}
\small
\begin{exhibitprose}
\paragraph{Two matching schemes.}
Table~\ref{tab:novel-pitch} matches within traditions over 40 rounds (budgets 4, 8, 8, 11, 6, 6 for Alsatian, Austrian, Chinese, German, Swiss, Yugoslav), filtering transposed training matches and sequences with $\ge 80\%$ eight-note interval overlap before re-matching across all six checkpoints (capped at $\lfloor n_{\rm ref}/2\rfloor$, resampling prompts and paired seeds jointly conditional on retaining all six traditions). Before filtering, the exact expectation over matched reference and output subsets gives pooled pitch gains of $+1.45$~pp for KL-Binary $.002$ over Binary and $+5.71$~pp for GroupOT $.005$ over KL-Binary $.005$ (40-round estimates $+0.47$ and $+6.30$~pp). Table~\ref{tab:pass-budget} matches within each prompt and seed at $m=\min(n_A,n_B)$: for $h$ hits among $n$ passes, drawing $k\in\{1,m\}$ passes without replacement covers a neighborhood with probability $1-\binom{n-h}{k}/\binom{n}{k}$ (zero when $m=0$).

We extend the within-prompt analysis in Table~\ref{tab:pass-budget} with two checks for exact repeats. We pair GroupOT and KL-Binary at $\beta{=}.005$ on each of 124 rhythms and three training seeds (17, 42, 103). Each policy draws eight melodies. We first keep one copy of each passing MIDI pitch sequence per policy, then match the remaining counts at their minimum $m$. Coverage is zero for both when $m=0$. Averaging over all 372 pairs gives 18.89\% for KL-Binary and 22.57\% for GroupOT, a gain of $3.67\,[1.38,6.24]$~pp ($3.13$, $5.43$, $2.46$ by seed). Under the same deduplication rule, the gain is $2.50\,[-1.06,6.04]$~pp on Melody and $0.42\,[-1.80,2.53]$~pp on CLaMP~3.

A separate post-hoc comparison uses the original draws. Of the 372 pairs, 159 have no pass on at least one side and 31 have a minimum count of one. Of the remaining 182, 39 contain a repeat within at least one set. This leaves 143 pairs (53, 32, 58 by seed) on 68 rhythms. We weight pairs equally. We cross 5,000 resamples of seeds and rhythms on the full $3\times124$ grid, retaining the eligibility mask in each resample (random seed 17, percentile 95\% intervals).

On these pairs, pitch coverage rises from 35.88\% to 40.64\%. Extra passes contribute $+3.34\,[0.61,6.41]$~pp. Dropping the opening rhythm leaves $+4.52\,[0.45,9.57]$~pp. Weighting rhythms equally gives $+5.61\,[0.64,10.64]$~pp. The 41 pairs with naturally equal counts give $+6.95\,[-2.45,15.90]$~pp. Among the 182 pairs before excluding repeats, the 15 with $m=2$ give $-3.17\,[-12.36,10.23]$~pp (29 empty resamples omitted).

For the same 143 pairs and 87 references, we recompute strict fifth-neighbor radii by tradition and view. Gains in pp are $+4.75\,[0.60,9.84]$ on Pitch, $+4.46\,[-2.27,12.38]$ on Melody and $+0.81\,[-3.04,5.17]$ on CLaMP~3 (95\% crossed intervals). CLaMP~3 coverage rises from 50.97\% to 51.78\% ($+2.96$, $+2.16$, $-1.90$~pp by seed). The paired Pitch minus CLaMP~3 gain is $+3.95\,[-1.04,9.44]$~pp. On CLaMP~3 in the 41 equal-count pairs, GroupOT reaches more references in 19, KL-Binary in 14, and eight tie. With eight distinct passes per side, hits differ in 9/13 pairs.

\paragraph{Which prompts contribute?}
Prompts with $m\ge2$ drive the additional-pass term; pitch gains persist on every seed, while on 120 held-out APPS tasks later draws narrow the gap at seed 17 and widen it at seeds 42 and 103. Unlike GroupOT ($\beta{=}0$), centered GroupOT also updates KL, learning rate, and scaling relative to Binary. For Table~\ref{tab:pass-budget}, we resample seeds and prompts independently 5,000 times, preserving policy pairs and eight-draw groups. Three-seed intervals are descriptive and unadjusted for multiplicity.

\paragraph{Model-blind strata.}\label{par:model-blind-strata}
Ranking the 120 held-out problems by cosine-kernel Vendi of their 15 human L2 vectors before inspecting outputs, one random pass supplies 81\% of the equal-pass gain against KL-Binary (Table~\ref{tab:pass-budget}, independently rounded). Later-pass effects are $+1.10\,[-1.04,3.65]$~pp (upper half) and $+0.21\,[-1.63,2.99]$~pp (top quartile), with top-minus-bottom interaction $-1.66\,[-5.44,2.07]$~pp. Three-seed Ministral-3-8B mirrors this pattern on the 120 held-out tasks: GroupOT $.0005$ gains $+12.15$~pp $[7.50,16.98]$ unconditional L2 over Binary ($+11.21$~pp $[7.51,15.04]$ across 180) and $+7.27$~pp $[3.62,10.96]$ equal-pass ($+6.47$~pp $[4.17,8.88]$ one-pass, $+0.80$~pp $[-1.45,2.98]$ additional).
\end{exhibitprose}
\endgroup
\par\vspace{3pt}\noindent\begin{minipage}{\linewidth}
\centering\fontsize{7.5}{8.9}\selectfont\setlength{\tabcolsep}{2.2pt}\renewcommand{\arraystretch}{1.03}
\begin{tabular*}{\linewidth}{@{\extracolsep{\fill}}lrrrrr@{}}
\toprule
\multicolumn{6}{@{}l}{\textbf{Ministral-3-8B three-seed APPS evaluation.} GroupOT $.0005$ minus Binary (pp, crossed 95\% CIs).}\\
\multicolumn{6}{@{}l}{\itshape A. Equal-pass matched cohorts (339 draws on 57 problems; 252 draws on 41 cross-model problems)}\\
Cohort & Ckpts & Probs & AST $\Delta$ [95\% CI] & L0 $\Delta$ [95\% CI] & L2 $\Delta$ [95\% CI]\\
\midrule
Ministral-3-8B & 9 & 57 & $+3.08\,[-0.16,6.60]$ & $+7.54\,[2.38,13.92]$ & $+7.47\,[2.45,13.59]$\\
Ministral-3-8B (shared) & 27 & 41 & $+3.89\,[0.64,7.61]$ & $+6.79\,[0.37,15.35]$ & $+6.80\,[0.50,15.07]$\\
Qwen3-8B (shared) & 27 & 41 & $+5.38\,[-0.31,12.49]$ & $+4.23\,[-2.11,11.93]$ & $+3.75\,[-2.05,10.59]$\\
\midrule
\multicolumn{6}{@{}l}{\itshape B. Held-out 120-problem sampling budgets (unconditional) and reference-Vendi equal-pass strata}\\
Slice / stratum & Probs & Budget & Pass@k or Total & L0 or One-pass & L2 or Additional\\
\midrule
Held-out budget $k{=}1$ & 120 & $k{=}1$ & $+3.44\,[-0.90,7.99]$ & $+5.40\,[3.44,7.47]$ & $+4.64\,[2.87,6.55]$\\
Held-out budget $k{=}2$ & 120 & $k{=}2$ & $+4.64\,[0.48,8.71]$ & $+7.74\,[5.01,10.62]$ & $+7.01\,[4.41,9.82]$\\
Held-out budget $k{=}4$ & 120 & $k{=}4$ & $+5.17\,[1.33,9.39]$ & $+10.19\,[6.68,13.96]$ & $+9.72\,[6.23,13.38]$\\
Held-out budget $k{=}8$ & 120 & $k{=}8$ & $+5.28\,[0.00,11.11]$ & $+12.48\,[7.80,17.26]$ & $+12.15\,[7.50,16.98]$\\
Equal-pass: upper half & 60 & matched & $+10.11\,[4.40,15.79]$ & $+9.23\,[5.43,13.34]$ & $+0.87\,[-2.10,3.61]$\\
Equal-pass: top quartile & 30 & matched & $+12.03\,[2.14,22.14]$ & $+10.20\,[3.91,17.12]$ & $+1.84\,[-3.25,6.91]$\\
Top minus bottom quartile & 30 each & matched & $+4.43\,[-7.66,17.18]$ & $+6.30\,[-1.29,14.29]$ & $-1.87\,[-8.79,4.95]$\\
\bottomrule
\end{tabular*}
\end{minipage}\par\smallskip
\begin{exhibitprose}\small
\paragraph{Ministral budgets and distance.}
Across nine Ministral-3-8B checkpoints (Binary, GroupOT$_0$, GroupOT $.0005$ over three seeds), 57 common problems (339 matched draws) give $+7.47$~pp $[2.45,13.59]$ L2 gain over Binary; intersecting all 27 Qwen and Ministral checkpoints leaves 41 problems (252 draws) with consistent positive L2 gains. Across 540 problem--seed pairs, 349 pass under both policies ($+8.46$~pp of the $+11.21$~pp gain), 47 turn from zero to positive, and 23 reverse ($+2.75$~pp net). Held-out equal-budget gain ($+7.27$~pp) is 89\% one-pass ($+6.47$~pp) with zero-spanning additional and quartile terms, mirroring Qwen3-8B. Between Qwen3-8B and Ministral-3-8B, three-seed GroupOT $.0005$ vs.\ Binary lowers fixed 63-problem L0 $\Delta\mathrm{MMD}^2$ ($-0.0876\,[-0.1479,-0.0317]$; fixed L2 $-0.0678\,[-0.1397,0.0052]$; per-seed available 80/78/74 problems $-0.0836\,[-0.1474,-0.0193]$).
\end{exhibitprose}
\Needspace{20\baselineskip}
\subsection{Changing the training representation}
\begingroup\small\setlength{\multicolsep}{4pt}
\begin{table*}[tb!]
\centering\fontsize{7.8}{9.4}\selectfont\setlength{\tabcolsep}{1.6pt}\renewcommand{\arraystretch}{1.04}
\caption{Folk-Scale (seed 17, $\beta{=}.005$). K is KL-Binary. P and C use pitch and CLaMP~3 credit ($\varepsilon{=}.05$). Pass@1 and Cov@8 use all draws, distances all passes. Unique uses 61 prompts. Neural coverage and Vendi use 47 passes per round (40 rounds, seed 17). Rates in \%, changes in pp or native units. Paired 95\% intervals in brackets.}\label{tab:neural-metrics}
\begin{tabular*}{\linewidth}{@{\extracolsep{\fill}}lrrrrr@{}}\toprule
Metric & KL-Bin. (K) & Pitch (P) & CLaMP~3 (C) & C $-$ K & C $-$ P\\\midrule
\multicolumn{6}{@{}l}{\itshape Out-of-view for neural training}\\
Pass@1 (137) & $39.51$ & $41.33$ & $45.80$ & $+6.30\,[3.19,9.40]$ & $+4.47\,[1.28,7.57]$ \\
Unique (61) & $99.22$ & $99.59$ & $98.89$ & $-0.32\,[-1.53,0.79]$ & $-0.69\,[-1.80,0.21]$ \\
Pitch Cov@8 (124) & $22.52$ & $26.81$ & $22.94$ & $+0.42\,[-2.67,3.61]$ & $-3.87\,[-7.05,-0.63]$ \\
Melody Cov@8 (124) & $25.70$ & $30.15$ & $30.12$ & $+4.42\,[1.05,7.97]$ & $-0.03\,[-3.36,3.14]$ \\
Pitch, matched & $80.24$ & $84.13$ & $79.32$ & $-0.93\,[-4.97,2.46]$ & $-4.81\,[-9.10,-0.77]$ \\
Melody, matched & $81.73$ & $81.71$ & $78.30$ & $-3.43\,[-3.62,8.72]$ & $-3.41\,[-4.82,5.68]$ \\
Filter after matching & $76.52$ & $79.73$ & $78.02$ & $+1.50\,[-3.07,6.20]$ & $-1.71\,[-6.84,3.62]$ \\
\midrule
\multicolumn{6}{@{}l}{\itshape In-view for neural training, frozen 768-D CLaMP~3}\\
CLaMP~3 coverage (47) & $90.32$ & $92.87$ & $90.00$ & $-0.32\,[-2.50,5.00]$ & $-2.87\,[-4.73,1.97]$ \\
CLaMP~3 Vendi (47) & $5.739$ & $6.007$ & $5.376$ & $-0.363\,[-0.674,-0.155]$ & $-0.630\,[-0.912,-0.287]$ \\
$\mathrm{MMD}^2$ $\downarrow$ & $0.03618$ & $0.03168$ & $0.05337$ & $+0.01719\,[0.00911,0.02470]$ & $+0.02169\,[0.01390,0.03010]$ \\
FD $\downarrow$ & $0.22623$ & $0.21642$ & $0.25076$ & $+0.02453\,[0.00944,0.03414]$ & $+0.03434\,[0.02181,0.04578]$ \\
\bottomrule\end{tabular*}
\end{table*}

\begin{exhibitprose}
\paragraph{Feature substitution.}
With seed 17, K/P/C yield 433/453/502 passes. C uses unit-normalized embeddings with squared distances scaled by the training median per tradition ($\varepsilon{=}.05,\tau{=}1,H{=}64,w{=}1,T{=}.6$).

\paragraph{Matching.}
Unique uses exact pitch sequences on 61 fixed prompts (291 draws per policy, budgets capped by C). Pitch and Melody average 40 subsamples across six traditions. Here we filter training near-matches after matching. Table~\ref{tab:novel-pitch} rematches after filtering.

\paragraph{Uncertainty.}
Of 5,000 prompt resamples with rematching, 3,665 (K) and 4,439 (P) are valid for matched handcrafted metrics, all 5,000 elsewhere.

\paragraph{What changed?}
C yields 62 fewer cap violations and 23 more recovery triggers than P (Table~\ref{tab:neural-rules}). The neural coverage interval spans zero. In 1,000 replayed steps, residuals stay below $1.1{\times}10^{-13}$ with 0.00\% clipping. Mean within-group credit SD falls 46.97\% (0.1107 to 0.0587).
\end{exhibitprose}
\begin{table*}[tb!]
\centering\fontsize{7.8}{9.4}\selectfont\setlength{\tabcolsep}{2.2pt}\renewcommand{\arraystretch}{1.04}
\caption{Rule attribution for Table~\ref{tab:neural-metrics} (KL-Bin.: KL-Binary). Each policy generates 1,096 draws. Differences and paired 95\% intervals are in trigger counts. Sole failures use the definition in Table~\ref{tab:fixed-rules}. Only point counts are available for sole failures.}\label{tab:neural-rules}
\begin{tabular*}{\linewidth}{@{\extracolsep{\fill}}lrrrrrrrr@{}}\toprule
& \multicolumn{5}{c}{Uncond. triggers} & \multicolumn{3}{c@{}}{Sole failures}\\
\cmidrule(lr){2-6}\cmidrule(l){7-9}
Rule & KL-Bin. (K) & Pitch (P) & CLaMP~3 (C) & C $-$ K & C $-$ P & K & P & C\\\midrule
format & 0 & 0 & 0 & $+0\,[0,0]$ & $+0\,[0,0]$ & 0 & 0 & 0 \\
note\_count & 101 & 96 & 96 & $-5\,[-24,14]$ & $+0\,[-23,24]$ & 44 & 38 & 47 \\
vocal\_register & 1 & 0 & 0 & $-1\,[-3,0]$ & $+0\,[0,0]$ & 0 & 0 & 0 \\
vocal\_span & 13 & 27 & 15 & $+2\,[-8,12]$ & $-12\,[-23,-2]$ & 4 & 5 & 1 \\
pitch\_classes\_ge4 & 15 & 11 & 11 & $-4\,[-13,5]$ & $+0\,[-9,8]$ & 2 & 1 & 4 \\
pitch\_dominance\_lt\_half & 10 & 6 & 9 & $-1\,[-8,5]$ & $+3\,[-4,10]$ & 3 & 2 & 5 \\
leap\_within\_octave & 20 & 15 & 21 & $+1\,[-12,14]$ & $+6\,[-6,17]$ & 3 & 3 & 3 \\
tritone\_leap & 36 & 34 & 27 & $-9\,[-23,4]$ & $-7\,[-17,3]$ & 4 & 5 & 6 \\
leap\_recovery & 85 & 53 & 76 & $-9\,[-33,14]$ & $+23\,[2,43]$ & 23 & 13 & 21 \\
finalis & 29 & 29 & 15 & $-14\,[-27,-1]$ & $-14\,[-28,0]$ & 10 & 12 & 4 \\
outside\_cap & 559 & 556 & 494 & $-65\,[-96,-35]$ & $-62\,[-93,-33]$ & 398 & 411 & 370 \\
\bottomrule\end{tabular*}
\end{table*}
\endgroup

\Needspace{14\baselineskip}
\section{Qualitative outputs}\label{sec:appD}
\noindent\textbf{The opening rhythm.} On Essen \texttt{suisse80} (Qwen3-8B, $\beta{=}.005, T{=}.6$, seed 17), KL-Binary and GroupOT each yield seven distinct passes in eight draws: KL-Binary spans MIDI 67--79 (41.67\% pitch Cov@8), while GroupOT spans 55--76 (83.33\%) and reaches the original's repeated D4 across three passes (notes 2, 4, 6), illustrating Figure~\ref*{fig:fig_teaser_two_layer} ($+41.67$~pp at seed 42; 0 at seed 103). Removing the three GroupOT melodies containing D4 at seed 17 leaves four melodies that still hit ten of twelve pitch neighborhoods. We keep the radii fixed and do not rematch counts after deletion.\par\medskip
\begin{table*}[tb!]
\centering\fontsize{7.8}{9.4}\selectfont
\setlength{\tabcolsep}{4pt}\renewcommand{\arraystretch}{1.04}
\caption{Qwen3-8B on Bach chorales (224 draws, one training run per tuned policy). Initial uses direct decoding (33/224 valid), matching the RL decoding protocol (off-the-shelf thinking decoding yields 65/224 in Table~\ref{tab:inventory}). Human SFT (10/224) falls below the 25\% validity threshold for primary matching. $\dagger$ marks supplementary estimates. All scores are in \%. Best in \textbf{bold}.}
\label{tab:bach_summary}
\begin{tabular*}{\linewidth}{@{\extracolsep{\fill}}lcrrr@{}}
\toprule
 & & \multicolumn{1}{c}{Uncond.\ (224)} & \multicolumn{1}{c}{All valid} & \multicolumn{1}{c@{}}{Matched}\\
\cmidrule(lr){3-3}\cmidrule(lr){4-4}\cmidrule(l){5-5}
Bach & Ref. & Pass@1 & Struct.\ Cov. & Struct.\ Cov. \\
\midrule
Initial & --- & 14.73 & 26.00 & 23.33$^\dagger$ \\\addlinespace[2pt]
Human SFT & $\checkmark$ & 4.46 & --- & --- \\
Binary & --- & 33.48 & 27.70 & 28.10 \\
GAPO & --- & 27.68 & \textbf{28.30} & 25.80 \\
DIVER & --- & 20.98 & 27.50 & 28.12$^\dagger$ \\
DAPO-Div & --- & 29.46 & 27.92 & 27.29 \\\addlinespace[2pt]
GroupOT ($\beta{=}0$) & $\checkmark$ & \textbf{37.95} & 27.90 & \textbf{29.60} \\
Guided GroupOT & $\checkmark$ & 28.57 & 26.90 & 28.10 \\\midrule
\multicolumn{5}{@{}l}{\scriptsize $\dagger$ Extended $N{=}32$, matched at 12. Original Cov@8 values are 2.00\% (GroupOT $\beta{=}0$), 1.57\% (Binary), 1.14\% (DIVER).}\\
\bottomrule
\end{tabular*}
\end{table*}
\begin{table*}[tb!]\centering\fontsize{7.6}{9.0}\selectfont\setlength{\tabcolsep}{4.0pt}\renewcommand{\arraystretch}{1.04}
\caption{Two passing draws per policy (GroupOT$_0$ denotes GroupOT at $\beta{=}0$) harmonize each fixed soprano alongside Bach's setting. MIDI pitches follow attack order, including rearticulations. Accidentals use sharps and draw indices start at zero. The structural distances use all passing draws.}\label{tab:voices}
\begin{minipage}[t]{.49\linewidth}\centering
\textbf{BWV 253}\par
\begin{tabular}{@{}ll>{\raggedright\arraybackslash}p{.58\linewidth}@{}}\toprule
Source & Voice & Notes in attack order \\\midrule
Given & S & A4 A4 A4 B4 C\#5 C\#5 B4 A4 B4 \\
Human & S & A4 A4 A4 B4 C\#5 C\#5 B4 A4 B4 \\
 & A & C\#4 F\#4 E4 F\#4 G\#4 A4 E4 E4 D4 \\
 & T & A3 D4 C\#4 D4 C\#4 B3 A3 A3 A3 G\#3 \\
 & B & F\#3 E3 F\#3 G\#3 A3 B3 A3 G\#3 F\#3 C\#3 D3 E3 E3 \\
\addlinespace[1.8pt]
Binary d2 & A & E4 E4 E4 F4 G4 G4 F4 E4 F4 \\
 & T & C4 C4 C4 D4 E4 E4 D4 C4 D4 \\
 & B & E3 E3 E3 F3 G3 G3 F3 E3 F3 \\
\addlinespace[1.8pt]
Binary d3 & A & E4 E4 E4 F4 G4 G4 F4 E4 F4 \\
 & T & C4 C4 C4 D4 E4 E4 D4 C4 D4 \\
 & B & E3 E3 E3 F3 G3 G3 F3 E3 F3 \\
\addlinespace[1.8pt]
GroupOT$_0$ d0 & A & E4 E4 E4 F4 G4 G4 F4 E4 F4 \\
 & T & C4 C4 C4 D4 E4 E4 D4 C4 D4 \\
 & B & E3 E3 E3 F3 G3 G3 F3 E3 F3 \\
\addlinespace[1.8pt]
GroupOT$_0$ d2 & A & E4 E4 E4 F4 G4 G4 F4 E4 F4 \\
 & T & C4 C4 C4 D4 E4 E4 D4 C4 D4 \\
 & B & G3 G3 G3 A3 B3 B3 A3 G3 A3 \\
\bottomrule\end{tabular}\end{minipage}
\hfill
\begin{minipage}[t]{.49\linewidth}\centering
\textbf{BWV 390}\par
\begin{tabular}{@{}ll>{\raggedright\arraybackslash}p{.58\linewidth}@{}}\toprule
Source & Voice & Notes in attack order \\\midrule
Given & S & A4 D5 D5 C5 B4 C5 A4 \\
Human & S & A4 D5 D5 C5 B4 C5 A4 \\
 & A & A4 F4 E4 D4 D4 E4 D4 C4 \\
 & T & C4 C4 A3 G3 G3 F\#3 \\
 & B & F3 F3 F\#3 G3 C3 D3 \\
\addlinespace[1.8pt]
Binary d0 & A & E4 G4 G4 F4 E4 F4 E4 \\
 & T & C4 E4 E4 D4 C4 D4 C4 \\
 & B & E3 G3 G3 F3 E3 F3 E3 \\
\addlinespace[1.8pt]
Binary d1 & A & E4 G4 G4 F4 E4 F4 E4 \\
 & T & C4 E4 E4 D4 C4 D4 C4 \\
 & B & E3 G3 G3 F3 E3 F3 E3 \\
\addlinespace[1.8pt]
GroupOT$_0$ d0 & A & E4 G4 G4 F4 E4 F4 E4 \\
 & T & C4 E4 E4 D4 C4 D4 C4 \\
 & B & G3 B3 B3 A3 G3 A3 G3 \\
\addlinespace[1.8pt]
GroupOT$_0$ d1 & A & E4 G4 G4 F4 E4 F4 E4 \\
 & T & C4 E4 E4 D4 C4 D4 C4 \\
 & B & E3 G3 G3 F3 E3 F3 E3 \\
\bottomrule\end{tabular}\end{minipage}
\end{table*}

\begin{exhibitprose}\small
\paragraph{Bach harmonization.}
On BWV~253, all four passing Binary draws share identical lower voices; GroupOT$_0$ d0 matches that setting while d2 opens on G3 instead of E3, raising mean within-policy structural distance from 0.000 to 0.379 (0.034 to 0.303 on BWV~390). Table~\ref{tab:voices} contrasts two passing draws per policy with Bach's passing-tone settings.
\end{exhibitprose}

\Needspace{16\baselineskip}
\newcommand{\codeexcerptfont}{\fontsize{7.2}{8.6}\selectfont}
\subsection{Different programs, shared choices}
\noindent\begin{minipage}{.422\linewidth}
\includegraphics[width=64mm]{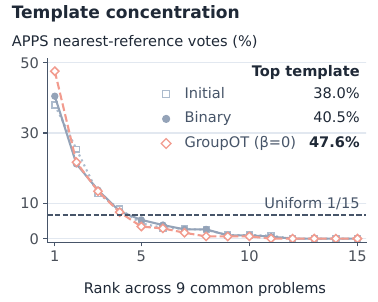}
\end{minipage}\hfill\begin{minipage}{.554\linewidth}
\captionsetup{type=figure,position=top,skip=5pt,justification=raggedright}
\caption{Template concentration across nine~shared~APPS~problems.}\label{fig:figD_template_concentration}
\fontsize{10}{11.8}\selectfont\noindent\textbf{Do the same templates dominate across models?}
We count votes for the nearest human program in the independent feature space. Each of the nine common APPS problems has passing samples from all five models in all three conditions. We rank the 15 references separately for each problem, split ties and average shares by rank. The top human reference attracts 40.5\% of votes under Binary and 47.6\% under uncentered GroupOT ($\beta{=}0$), showing how broader human-support coverage aligns multiple model families toward shared human modes in Table~\ref{tab:pairmmd}.
\end{minipage}\par

\paragraph{Kattapa.}
In Figure~\ref{fig:figD_template_concentration}, pooling Binary and GroupOT ($\beta{=}0$) across five models assigns 86.25\% of nearest-neighbor votes on Kattapa to one human reference; four vendors' first passing Binary draws count parity via a loop (top) or generator sum (bottom).

\smallskip
\noindent\begin{minipage}[t]{.482\linewidth}
\textbf{Gemma}\par
\begin{casebox}[top=3pt,bottom=3pt]
\begin{Verbatim}[fontfamily=lmtt,fontsize=\codeexcerptfont]
    even_count = 0
    odd_count = 0
    for x in a:
        if x % 2 == 0:
            even_count += 1
        else:
            odd_count += 1
\end{Verbatim}
\end{casebox}
\end{minipage}\hfill
\begin{minipage}[t]{.482\linewidth}
\textbf{Ministral}\par
\begin{casebox}[top=3pt,bottom=3pt]
\begin{Verbatim}[fontfamily=lmtt,fontsize=\codeexcerptfont]
even_count = 0
odd_count = 0
for num in A:
    if num % 2 == 0:
        even_count += 1
    else:
        odd_count += 1
\end{Verbatim}
\end{casebox}
\end{minipage}\par\smallskip
\noindent\begin{minipage}[t]{.482\linewidth}
\textbf{Llama}\par
\begin{casebox}[top=3pt,bottom=3pt]
\begin{Verbatim}[fontfamily=lmtt,fontsize=\codeexcerptfont]
even_count = sum(1 for i in array if i % 2 == 0)
odd_count = n - even_count
if even_count > odd_count:
    print("READY FOR BATTLE")
else:
    print("NOT READY")
\end{Verbatim}
\end{casebox}
\end{minipage}\hfill
\begin{minipage}[t]{.482\linewidth}
\textbf{Qwen}\par
\begin{casebox}[top=3pt,bottom=3pt]
\begin{Verbatim}[fontfamily=lmtt,fontsize=\codeexcerptfont]
even_count = sum(1 for x in weapons if x % 2 == 0)
odd_count = n - even_count
# Check condition for "READY FOR BATTLE"
if even_count > odd_count:
    print("READY FOR BATTLE")
else:
    print("NOT READY")
\end{Verbatim}
\end{casebox}
\end{minipage}\par\smallskip

\paragraph{A different solution to CF~509/A.}
All eight passing Binary draws in Figure~\ref*{fig:fig3_scaling_and_retention}b fill one table (2/15 L2 hits), whereas GroupOT produces six DP draws, one alternative DP variant printing \texttt{table[n-1][n-1]} (5/15), and one closed-form \texttt{math.comb} draw (6/15 L2; AST 0$\to$8; held-out split).

\smallskip
\noindent\begin{minipage}[t]{.482\linewidth}
\textbf{Binary, table recurrence}\par
\begin{casebox}[top=3pt,bottom=3pt]
\begin{Verbatim}[fontfamily=lmtt,fontsize=\codeexcerptfont]
for i in range(1, n):
    for j in range(1, n):
        table[i][j] = table[i-1][j] + table[i][j-1]
\end{Verbatim}
\end{casebox}
\end{minipage}\hfill
\begin{minipage}[t]{.482\linewidth}
\textbf{GroupOT, closed form}\par
\begin{casebox}[top=3pt,bottom=3pt]
\begin{Verbatim}[fontfamily=lmtt,fontsize=\codeexcerptfont]
from math import comb
print(comb(2 * n - 2, n - 1))
\end{Verbatim}
\end{casebox}
\end{minipage}\par\smallskip

\begin{exhibitprose}\small
\paragraph{After normalization.}
On CF~780/A (original 60), Binary uses one list/counter template while GroupOT ($\beta{=}0$) and GroupOT ($.0005$) add sets and frequency dictionaries (L2 hits 2$\to$13 and 15).

\columnbreak
\noindent On held-out CF~858/A, Ministral Binary computes LCM via \texttt{math.gcd} while GroupOT ($.0005$) adds prime factorization (L2 hits 4$\to$12, AST 8$\to$13). Both CF~858/A and CF~509/A maintain balanced wrappers across policies.
\end{exhibitprose}

\Needspace{14\baselineskip}
\section{Human support in neural feature space}\label{sec:appE}
\begin{figure*}[tb!]\centering
\includegraphics[width=\textwidth]{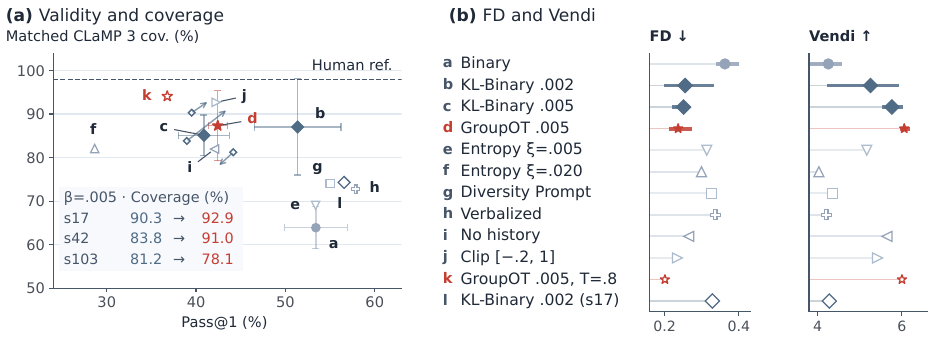}
\caption{Folk-Scale means over three seeds (filled) and single-run controls (open). In (a), bars show $\pm1$ SD and arrows pair KL-Binary and GroupOT by seed at $\beta{=}.005$. Thick lines in (b) show seed ranges for all-valid FD and Vendi.}\label{fig:fig2_two_layer_folk_v3}
\end{figure*}

\begin{figure*}[tb!]\centering
\includegraphics[width=\textwidth]{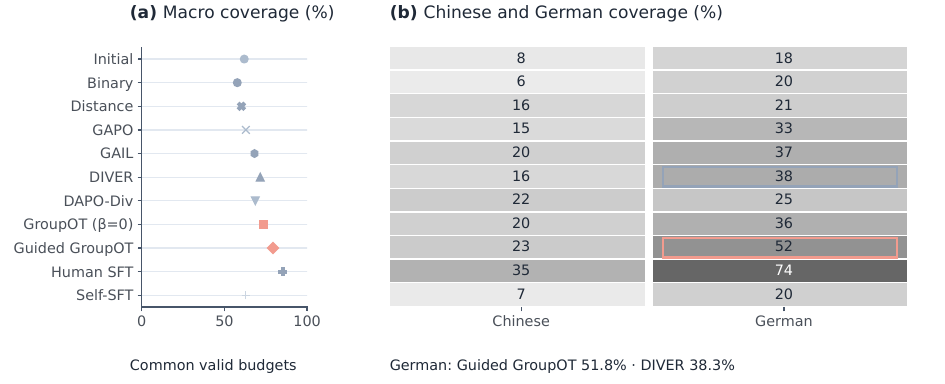}
\caption{Folk-Free neural coverage across eight traditions (left) and matched Chinese/German budgets (right), contrasting DIVER and Guided GroupOT.}\label{fig:figA3_clamp3_folk_v2}
\end{figure*}

\subsection{Interpreting the credit diagnostic}
\begin{figure*}[tb!]\centering
\includegraphics[width=\textwidth]{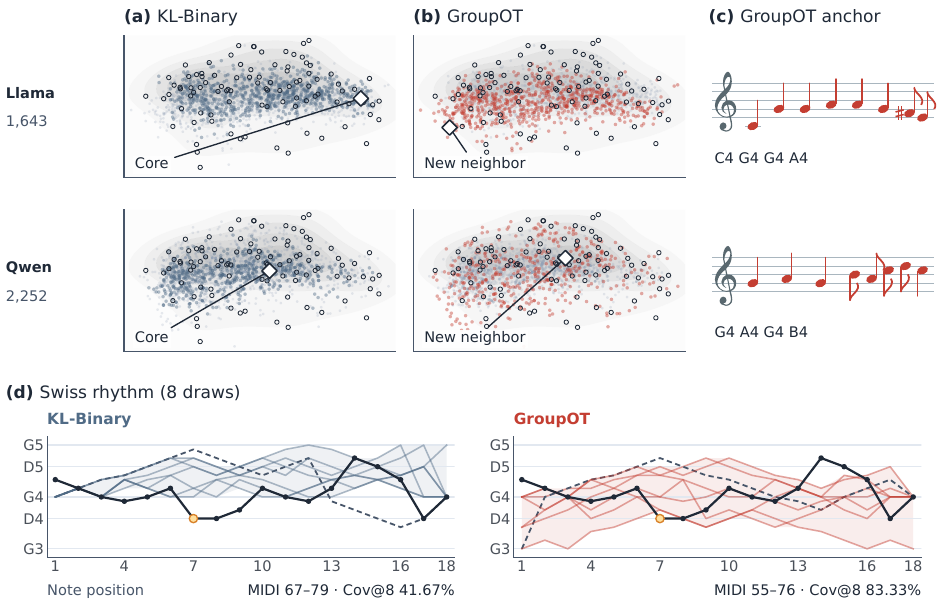}
\caption{CLaMP~3 PCA projections of human (rings) and model draws (a,b; grey dots: other arms), anchor openings (c), and all eight \texttt{suisse80} draws (d; 7/8 pass, 7 distinct; black original, dashed failure, gold first D4; $\beta{=}.005, T{=}.6$, seed 17).}\label{fig:figA4_clamp3_manifold_2d}
\end{figure*}

\begin{exhibitprose}\small
Figures~\ref{fig:fig2_two_layer_folk_v3} and~\ref{fig:figA3_clamp3_folk_v2} summarize Folk-Scale and Folk-Free coverage--fidelity profiles in frozen CLaMP~3 space. Figure~\ref*{fig:fig_method_vtransport}b scores Llama KL-Binary ($\beta{=}.002$, 785 passes vs.\ 95 human tunes) in Figure~\ref{fig:figA4_clamp3_manifold_2d}'s 2D projection via Gaussian KDE log density ratio $\log[(\hat p_{\rm human}+10^{-6})/(\hat p_{\rm model}+10^{-6})]$, rescoring the same pooled snapshot ($H{=}0$) with nearest-neighbor cosine distance, a balanced logistic discriminator, and UOT mass-ratio credit (each rescaled to $[0,1]$ for Spearman comparison; full 768-D neural training appears in Table~\ref{tab:neural-metrics}).
\end{exhibitprose}

\begin{figure*}[tb!]\centering
\includegraphics[width=\textwidth]{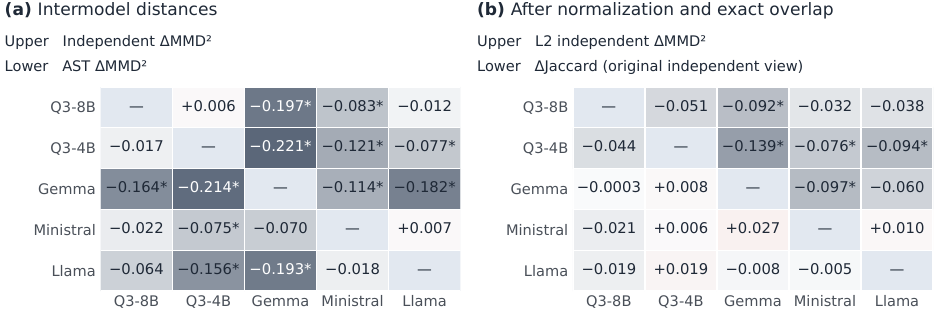}
\caption{APPS intermodel shifts for GroupOT ($\beta{=}0$) minus Binary at seed 17. Panel (a) shows independent L0 and AST $\Delta\mathrm{MMD}^2$ above and below the diagonal. Panel (b) shows normalized L2 $\Delta\mathrm{MMD}^2$ above and exact-overlap $\Delta$Jaccard below. Stars mark only $\Delta\mathrm{MMD}^2$ estimates with 95\% CIs below zero.}\label{fig:figA7_pairwise_shift}
\end{figure*}

\Needspace{24\baselineskip}
\subsection{Cross-family coverage and output overlap}
\begin{table*}[tb!]\centering\fontsize{7.6}{9.0}\selectfont\renewcommand{\arraystretch}{1.04}
\caption{Cross-family Folk-Scale results at seed 17, with $\beta$ in parentheses and a fixed-$\beta$ comparison at $.005$ in each family. Valid counts passes in 1,096 draws; pitch and melody Cov@8 (\%) average over 124 eligible prompts. Rows marked $^\ddagger$ match 22 neural draws (including Qwen3-8B Initial); all other Qwen, Gemma and Llama neural rows match 47 draws, so the 22- and 47-draw cohorts are compared within each cohort. Llama Binary stopped at step 600; at step 400 the 8K test had 94 truncations and 997 pitch-dominance violations across 1,096 draws.}\label{tab:familyall}
\setlength{\tabcolsep}{2.5pt}\begin{tabular*}{\linewidth}{@{\extracolsep{\fill}}llrrrrrrr@{}}\toprule
 & & \multicolumn{3}{c}{Uncond. (1,096 / 124)} & \multicolumn{3}{c}{Matched (22 or 47 draws)} & \multicolumn{1}{c@{}}{All valid}\\
\cmidrule(lr){3-5}\cmidrule(lr){6-8}\cmidrule(l){9-9}
Model & Policy & Valid & Pitch Cov@8 & Melody Cov@8 & CLaMP~3 Cov. & Density & Vendi & FD $\downarrow$\\\midrule
Qwen3-8B & Initial$^\ddagger$ & 22 & 1.01 & 1.76 & 85.23 & 0.912 & 4.017 & 0.439 \\
Qwen3-8B & Binary$^\ddagger$ & 607 & 12.21 & 19.50 & 75.23 & 0.716 & 3.422 & 0.394 \\
Qwen3-8B & KL-Binary ($.002$)$^\ddagger$ & 620 & 22.55 & 32.03 & 86.93 & 0.902 & 3.598 & 0.329 \\
Qwen3-8B & KL-Binary ($.005$) & 433 & 22.52 & 25.70 & 90.32 & 0.967 & 5.739 & 0.226 \\
Qwen3-8B & GroupOT ($.005$) & 453 & 26.81 & 30.15 & 92.87 & 0.981 & 6.007 & 0.216 \\
\midrule
Gemma & Initial & 386 & 21.33 & 22.25 & 80.48 & 0.828 & 5.742 & 0.283 \\
Gemma & Binary & 717 & 19.29 & 28.14 & 85.85 & 0.894 & 5.395 & 0.263 \\
Gemma & KL-Binary ($.002$) & 705 & 26.88 & 35.71 & 83.72 & 0.777 & 5.636 & 0.278 \\
Gemma & KL-Binary ($.005$) & 693 & 32.24 & 30.43 & 93.03 & 1.042 & 5.628 & 0.237 \\
Gemma & GroupOT ($.005$) & 637 & 34.89 & 31.89 & 84.41 & 0.888 & 5.646 & 0.249 \\
\midrule
Llama & Initial & 56 & 7.50 & 7.44 & 90.85 & 0.976 & 5.361 & 0.312 \\
Llama & Binary (step 400) & 0 & 0.00 & 0.00 & \multicolumn{4}{c@{}}{undefined (0 valid draws)} \\
Llama & KL-Binary ($.002$) & 785 & 16.12 & 52.88 & 62.66 & 0.563 & 4.423 & 0.350 \\
Llama & KL-Binary ($.005$) & 698 & 34.41 & 42.46 & 85.59 & 0.883 & 5.233 & 0.270 \\
Llama & GroupOT ($.005$) & 707 & 52.29 & 38.86 & 83.35 & 0.945 & 5.127 & 0.256 \\
\bottomrule\end{tabular*}\end{table*}
\begin{table*}[tb!]\centering\fontsize{7.3}{8.7}\selectfont\setlength{\tabcolsep}{1.5pt}\renewcommand{\arraystretch}{1.04}
\caption{Intermodel distances after switching from Binary to GroupOT ($\beta{=}0$) on 180 APPS problems and folk music. Both regimes use the same prompts per pair ($\ge 2$ valid draws per system). \textbf{Bold} marks unbiased $\Delta\mathrm{MMD}^2$ estimates with paired 95\% CIs below zero (5,000 source-work resamples). $\Delta$Jaccard measures change in exact overlap. On APPS, $\Delta\mathrm{MMD}^2$ is negative for 8/10 L0 pairs and 9/10 L2 pairs, with 95\% intervals below zero for 7 and 5 pairs, respectively.}\label{tab:pairmmd}
\begin{tabular*}{\linewidth}{@{\extracolsep{\fill}}llrrrrr@{}}\toprule
 & & & \multicolumn{4}{c@{}}{Matched (equal valid draws per common prompt)}\\
\cmidrule(l){4-7}
Domain & Model pair & Prompts & Optimized view & Independent view & L2 Indep. & $\Delta$Jaccard\\\midrule
APPS & Qwen3-8B / Gemma & 62 & $\boldsymbol{-0.164}\,[-0.272,-0.067]$ & $\boldsymbol{-0.197}\,[-0.295,-0.098]$ & $\boldsymbol{-0.092}\,[-0.173,-0.008]$ & $-0.0003$ \\
APPS & Qwen3-8B / Llama & 35 & $-0.064\,[-0.162,+0.026]$ & $-0.012\,[-0.097,+0.066]$ & $-0.038\,[-0.138,+0.055]$ & $-0.019$ \\
APPS & Qwen3-8B / Ministral & 75 & $-0.022\,[-0.106,+0.064]$ & $\boldsymbol{-0.083}\,[-0.151,-0.019]$ & $-0.032\,[-0.103,+0.040]$ & $-0.021$ \\
APPS & Qwen3-8B / Qwen3-4B & 66 & $-0.017\,[-0.088,+0.052]$ & $+0.006\,[-0.054,+0.067]$ & $-0.051\,[-0.110,+0.004]$ & $-0.044$ \\
APPS & Gemma / Llama & 36 & $\boldsymbol{-0.193}\,[-0.359,-0.037]$ & $\boldsymbol{-0.182}\,[-0.308,-0.055]$ & $-0.060\,[-0.157,+0.035]$ & $-0.008$ \\
APPS & Gemma / Ministral & 68 & $-0.070\,[-0.182,+0.036]$ & $\boldsymbol{-0.114}\,[-0.207,-0.020]$ & $\boldsymbol{-0.097}\,[-0.172,-0.022]$ & $+0.027$ \\
APPS & Gemma / Qwen3-4B & 59 & $\boldsymbol{-0.214}\,[-0.321,-0.119]$ & $\boldsymbol{-0.221}\,[-0.321,-0.124]$ & $\boldsymbol{-0.139}\,[-0.207,-0.079]$ & $+0.008$ \\
APPS & Llama / Ministral & 37 & $-0.018\,[-0.130,+0.091]$ & $+0.007\,[-0.102,+0.107]$ & $+0.010\,[-0.094,+0.110]$ & $-0.005$ \\
APPS & Llama / Qwen3-4B & 38 & $\boldsymbol{-0.156}\,[-0.267,-0.056]$ & $\boldsymbol{-0.077}\,[-0.150,-0.013]$ & $\boldsymbol{-0.094}\,[-0.173,-0.026]$ & $+0.019$ \\
APPS & Ministral / Qwen3-4B & 71 & $\boldsymbol{-0.075}\,[-0.146,-0.009]$ & $\boldsymbol{-0.121}\,[-0.195,-0.053]$ & $\boldsymbol{-0.076}\,[-0.151,-0.005]$ & $+0.006$ \\
\midrule
Folk & Qwen3-8B / Gemma & 6 & $\boldsymbol{-0.290}\,[-0.447,-0.140]$ & $\boldsymbol{-0.748}\,[-1.215,-0.287]$ & \multicolumn{1}{c}{n/a} & $+0.000$ \\
\bottomrule\end{tabular*}\end{table*}

\begin{exhibitprose}\small
Figure~\ref{fig:figA4_clamp3_manifold_2d} projects valid draws (metrics use all 768 dimensions). We screened 71 European rhythms with passing human references at $\beta{=}.005$. Seven met all post-hoc criteria. Both policies had equal pass counts ($\ge5$) and $\ge87.5\%$ uniqueness, and GroupOT had higher pitch coverage and a pitch span at least five semitones wider. Panel~(d) shows the Swiss example (Table~\ref{tab:pass-budget} covers 124 rhythms). Pitch coverage uses intervals and relative pitch classes, staying transposition-invariant. At $.005$, Pass@1 in Table~\ref{tab:familyall} moves from 39.51 to 41.33\% (Qwen), 63.23 to 58.12\% (Gemma), and 63.69 to 64.51\% (Llama). Table~\ref{tab:pairmmd} reports shared-problem unbiased RBF $\mathrm{MMD}^2$ (median positive human bandwidth; negative values mark smaller intermodel distance) and exact canonical Jaccard overlap (L0 as in Figure~\ref{fig:figA7_pairwise_shift}b; human coverage in Table~\ref{tab:wrapper-control}).
\end{exhibitprose}
\Needspace{14\baselineskip}
\begingroup\setlength{\multicolsep}{4pt}
\subsection{Does credit predict a melody's unique contribution?}
\begin{exhibitprose}\small
\paragraph{Separate reference sets.}
We group Qwen3-8B passes by prompt and seed (17, 42, 103; groups $\ge 2$ among 124 prompts at $\beta{=}.005$), scoring against 3,787 disjoint training melodies using the pitch-trained policy's final 64 passes per seed/tradition (counterfactual for KL-Binary).

\paragraph{Held-out loss.}
Each draw's loss is the fraction of held-out tradition targets reached uniquely by that draw (strict fifth-neighbor radius, uniform tie-averaging; Top-2 averages two losses).

\paragraph{Training replay.}
Replaying 1,000 seed-17 groups in order (654 pitch and 653 neural groups with $\ge 2$ passes) confirms log-scaling residuals below $1.1\times10^{-13}$ (300 steps), log agreement within $3\times10^{-15}$, and every raw credit strictly inside $[-1,1]$ across all 6,124 and 6,438 passes.

\paragraph{Training-only calibration.}
On 96 training-history groups, we maximize median within-group credit SD times the unclipped fraction. Moving from $\varepsilon{=}.05$ to $.10$ shifts mean raw neural credit from $-0.173$ to $-0.007$ and median SD from $0.0863$ to $0.0943$ at zero clipping. Held-out rank correlation rises from $.298$ to $.316$ on fixed candidates (Table~\ref{tab:loo-credit}).

We also trained with CLaMP~3 credit at $.10$ (Qwen3-8B, seed 17, $\beta{=}.005$). The two neural runs saw the same 1,000 prompts in the same order. In the $.10$ run, 7 of 121 all-pass groups had identical rewards at steps 501--700, rising to 79 of 145 at steps 701--900. To separate scoring from candidate composition, we rescored 26 matched groups from steps 755--800 with the same step-600 history from the $.10$ run. We averaged over 16 uniform subsamples per group at matched pass counts. Raising the scoring $\varepsilon$ from $.05$ to $.10$ increased mean credit SD from $.07261$ to $.07424$ on candidates from the $.05$ run and from $.00590$ to $.00716$ on those from the $.10$ run. In 15 of the latter groups, all passing feature vectors were identical.

We compare KL-Binary, pitch-trained GroupOT and both neural runs at seed 17. Under the protocol of Table~\ref{tab:neural-metrics} (40 rounds, 47 passes and 47 of 95 references per round), CLaMP~3 coverage falls from 90.00\% at $\varepsilon{=}.05$ to 83.83\% at $.10$. A second set of matched subsamples gives 91.91\% and 82.71\% ($-9.20\,[-15.69,-5.11]$~pp, paired prompt bootstrap). The $.05$ comparison with pitch training varies across sampling schedules ($-2.87$ and $+0.32$~pp, both 95\% intervals include zero).

For Unique, we rematch counts on the 71 prompts where all four policies have at least two passes. From $.05$ to $.10$, Pass@1 rises from 45.80\% to 70.80\% on 137 prompts, Unique falls from 98.78\% to 42.82\%, and pitch Cov@8 falls from 22.94\% to 2.52\% on 124 prompts. At $.10$, 25 of 92 prompts with eight passes yield eight copies of one melody. After deduplication and pairwise count matching on 124 prompts, pitch coverage falls from 14.77\% to 2.08\%. These single-seed comparisons use archived $.05$ draws and vLLM draws at $.10$.
\end{exhibitprose}
\begin{table*}[tb!]
\centering\fontsize{7.8}{9.3}\selectfont\setlength{\tabcolsep}{1.5pt}\renewcommand{\arraystretch}{1.03}
\caption{Predicting coverage lost on removing one pass (95\% intervals). Pitch uses the training credit of Proposition~\ref*{prop:credit}, and CLaMP~3 uses offline neural credit at the indicated $\varepsilon$. Pooled Spearman correlations weight individual draws. Group means weight the $n$ groups with variation in both scores and losses equally. Top-$k$ is the mean loss in pp per selected draw, averaged over all groups.}\label{tab:loo-credit}
\begin{tabular*}{\linewidth}{@{\extracolsep{\fill}}llrrrrr@{}}\toprule
Held-out & Score & Pooled $\rho$ & Group $\rho$ & $n$ & Top-1 & Top-2\\\midrule
\multicolumn{7}{@{}l}{\itshape GroupOT draws (209 prompt--seed groups, 1,170 passes)}\\
Pitch & Pitch & $0.430\,[0.362,0.494]$ & $0.476\,[0.393,0.555]$ & 190 & $8.63\,[6.91,10.53]$ & $6.54\,[5.55,7.50]$ \\
 & CLaMP~3 (.05) & $0.050\,[-0.036,0.132]$ & $0.037\,[-0.077,0.141]$ & 190 & $4.22\,[2.71,5.89]$ & $4.31\,[3.42,5.23]$ \\
 & CLaMP~3 (.10) & $0.059\,[-0.031,0.146]$ & $0.040\,[-0.069,0.143]$ & 190 & $4.23\,[2.87,5.74]$ & $4.16\,[3.31,5.07]$ \\
\addlinespace[1.5pt]
CLaMP~3 & Pitch & $0.064\,[-0.017,0.158]$ & $0.087\,[-0.036,0.224]$ & 169 & $4.00\,[2.70,5.46]$ & $3.70\,[2.70,4.78]$ \\
 & CLaMP~3 (.05) & $0.298\,[0.186,0.395]$ & $0.379\,[0.263,0.487]$ & 169 & $7.57\,[5.39,10.12]$ & $5.49\,[4.15,6.86]$ \\
 & CLaMP~3 (.10) & $0.316\,[0.203,0.416]$ & $0.390\,[0.272,0.498]$ & 169 & $7.96\,[5.53,10.72]$ & $5.71\,[4.33,7.15]$ \\
\addlinespace[1.5pt]
Melody & Pitch & $0.007\,[-0.078,0.097]$ & $0.050\,[-0.074,0.178]$ & 158 & $3.52\,[2.13,5.18]$ & $3.25\,[2.26,4.38]$ \\
 & CLaMP~3 (.05) & $-0.013\,[-0.108,0.082]$ & $-0.012\,[-0.131,0.119]$ & 158 & $4.46\,[2.49,7.08]$ & $3.73\,[2.46,5.35]$ \\
 & CLaMP~3 (.10) & $-0.025\,[-0.119,0.069]$ & $-0.006\,[-0.123,0.123]$ & 158 & $4.34\,[2.26,7.05]$ & $3.78\,[2.51,5.34]$ \\
\midrule
\multicolumn{7}{@{}l}{\itshape KL-Binary draws (190 prompt--seed groups, 1,108 passes)}\\
Pitch & Pitch & $0.402\,[0.296,0.493]$ & $0.489\,[0.367,0.584]$ & 143 & $6.50\,[3.73,9.13]$ & $4.85\,[3.38,6.33]$ \\
 & CLaMP~3 (.05) & $0.038\,[-0.047,0.127]$ & $0.061\,[-0.068,0.192]$ & 143 & $3.57\,[1.78,5.58]$ & $3.37\,[2.27,4.55]$ \\
 & CLaMP~3 (.10) & $0.047\,[-0.042,0.138]$ & $0.050\,[-0.078,0.176]$ & 143 & $3.68\,[1.96,5.62]$ & $3.32\,[2.22,4.51]$ \\
\addlinespace[1.5pt]
CLaMP~3 & Pitch & $0.017\,[-0.074,0.106]$ & $0.008\,[-0.112,0.135]$ & 153 & $3.63\,[2.37,5.12]$ & $3.00\,[1.92,4.20]$ \\
 & CLaMP~3 (.05) & $0.308\,[0.228,0.387]$ & $0.391\,[0.288,0.489]$ & 153 & $6.51\,[3.94,9.26]$ & $4.36\,[3.14,5.66]$ \\
 & CLaMP~3 (.10) & $0.317\,[0.236,0.397]$ & $0.386\,[0.284,0.482]$ & 153 & $6.60\,[4.07,9.27]$ & $4.41\,[3.22,5.67]$ \\
\addlinespace[1.5pt]
Melody & Pitch & $0.060\,[-0.029,0.141]$ & $0.073\,[-0.057,0.189]$ & 130 & $4.47\,[2.59,6.44]$ & $3.89\,[2.55,5.32]$ \\
 & CLaMP~3 (.05) & $-0.053\,[-0.162,0.068]$ & $-0.065\,[-0.226,0.135]$ & 130 & $2.64\,[1.34,4.40]$ & $2.46\,[1.63,3.51]$ \\
 & CLaMP~3 (.10) & $-0.067\,[-0.176,0.056]$ & $-0.084\,[-0.233,0.095]$ & 130 & $2.64\,[1.34,4.37]$ & $2.41\,[1.58,3.46]$ \\
\bottomrule\end{tabular*}
\end{table*}

\begin{table*}[tb!]
\centering\fontsize{7.8}{9.3}\selectfont\setlength{\tabcolsep}{2pt}\renewcommand{\arraystretch}{1.04}
\caption{Agreement between centered pitch and CLaMP~3 credit on the same melodies (95\% intervals). Top-1 is the probability of choosing the same draw, breaking ties independently. GroupOT and KL-Binary denote the two pools in Table~\ref{tab:loo-credit}.}\label{tab:credit-agreement}
\begin{tabular*}{\linewidth}{@{\extracolsep{\fill}}llrrrr@{}}\toprule
Pool & Neural credit & Pooled $\rho$ & Group $\rho$ & $n$ & Top-1 (\%)\\\midrule
GroupOT & CLaMP~3 (.05) & $0.073\,[-0.021,0.164]$ & $0.040\,[-0.071,0.148]$ & 209 & $26.3\,[18.3,34.9]$ \\
GroupOT & CLaMP~3 (.10) & $0.080\,[-0.012,0.167]$ & $0.052\,[-0.063,0.165]$ & 209 & $26.8\,[17.5,36.3]$ \\
\addlinespace[1.5pt]
KL-Binary & CLaMP~3 (.05) & $0.038\,[-0.079,0.155]$ & $0.033\,[-0.087,0.156]$ & 190 & $27.1\,[18.0,37.4]$ \\
KL-Binary & CLaMP~3 (.10) & $0.044\,[-0.074,0.167]$ & $0.026\,[-0.084,0.138]$ & 190 & $27.1\,[18.2,36.7]$ \\
\bottomrule\end{tabular*}
\end{table*}

\begin{exhibitprose}\small
Credit best predicts loss within its own representation; pitch and neural scores select the same draw in roughly a quarter of groups, with zero-spanning correlation CIs (Table~\ref{tab:credit-agreement}).
\end{exhibitprose}
\endgroup
\Needspace{14\baselineskip}
\subsection{What does the human reference pool add?}
\begin{table*}[tb!]
\centering\fontsize{7.8}{9.3}\selectfont\setlength{\tabcolsep}{1.5pt}\renewcommand{\arraystretch}{1.03}
\caption{Reference-free ranking on the same candidates as Table~\ref{tab:loo-credit} (95\% intervals). Pitch Distance and CLaMP~3 Distance use nearest-neighbor cosine distance in pitch and CLaMP~3 space. Uniform gives expected random-selection loss (constant across draws). Top-$k$ contributions are in pp.}\label{tab:loo-baselines}
\begin{tabular*}{\linewidth}{@{\extracolsep{\fill}}llrrrrr@{}}\toprule
Held-out & Score & Pooled $\rho$ & Group $\rho$ & $n$ & Top-1 & Top-2\\\midrule
\multicolumn{7}{@{}l}{\itshape GroupOT draws (209 prompt--seed groups, 1,170 passes)}\\
Pitch & CLaMP~3 Distance & $0.081\,[-0.011,0.182]$ & $0.072\,[-0.024,0.163]$ & 170 & $4.12\,[2.86,5.46]$ & $3.89\,[3.06,4.76]$ \\
 & Pitch Distance & $0.265\,[0.173,0.355]$ & $0.184\,[0.089,0.284]$ & 170 & $4.66\,[3.32,6.16]$ & $4.49\,[3.46,5.61]$ \\
 & Uniform & --- & --- & --- & $3.70\,[3.13,4.30]$ & $3.70\,[3.13,4.30]$ \\
\addlinespace[1.5pt]
CLaMP~3 & CLaMP~3 Distance & $0.241\,[0.159,0.328]$ & $0.175\,[0.045,0.307]$ & 152 & $5.21\,[3.58,7.07]$ & $4.50\,[3.36,5.73]$ \\
 & Pitch Distance & $0.140\,[0.056,0.229]$ & $0.062\,[-0.084,0.186]$ & 152 & $4.27\,[2.84,6.30]$ & $4.05\,[2.92,5.36]$ \\
 & Uniform & --- & --- & --- & $3.53\,[2.63,4.44]$ & $3.53\,[2.63,4.44]$ \\
\addlinespace[1.5pt]
Melody & CLaMP~3 Distance & $0.295\,[0.220,0.373]$ & $0.333\,[0.214,0.446]$ & 144 & $6.84\,[3.88,10.49]$ & $5.46\,[3.68,7.29]$ \\
 & Uniform & --- & --- & --- & $3.51\,[2.44,4.73]$ & $3.51\,[2.44,4.73]$ \\
\midrule
\multicolumn{7}{@{}l}{\itshape KL-Binary draws (190 prompt--seed groups, 1,108 passes)}\\
Pitch & CLaMP~3 Distance & $0.146\,[0.061,0.218]$ & $0.157\,[0.049,0.282]$ & 136 & $3.97\,[2.45,5.60]$ & $3.50\,[2.29,4.68]$ \\
 & Pitch Distance & $0.304\,[0.224,0.371]$ & $0.258\,[0.146,0.379]$ & 136 & $4.80\,[2.54,7.05]$ & $4.04\,[2.81,5.29]$ \\
 & Uniform & --- & --- & --- & $2.82\,[1.85,3.75]$ & $2.82\,[1.85,3.75]$ \\
\addlinespace[1.5pt]
CLaMP~3 & CLaMP~3 Distance & $0.302\,[0.220,0.380]$ & $0.324\,[0.221,0.429]$ & 145 & $5.24\,[3.05,7.71]$ & $4.03\,[2.74,5.36]$ \\
 & Pitch Distance & $0.220\,[0.116,0.316]$ & $0.215\,[0.057,0.394]$ & 145 & $4.01\,[2.73,5.72]$ & $3.40\,[2.53,4.45]$ \\
 & Uniform & --- & --- & --- & $2.68\,[1.83,3.57]$ & $2.68\,[1.83,3.57]$ \\
\addlinespace[1.5pt]
Melody & CLaMP~3 Distance & $0.259\,[0.177,0.341]$ & $0.259\,[0.137,0.372]$ & 125 & $4.72\,[2.56,7.16]$ & $4.32\,[2.84,5.95]$ \\
 & Uniform & --- & --- & --- & $2.79\,[1.97,3.63]$ & $2.79\,[1.97,3.63]$ \\
\bottomrule\end{tabular*}
\end{table*}

\begin{table*}[tb!]
\centering\fontsize{7.8}{9.3}\selectfont\setlength{\tabcolsep}{1.6pt}\renewcommand{\arraystretch}{1.03}
\caption{Paired selection gains (pp; 5,000 crossed seed--work resamples with fixed references, scores, and losses) over nearest-neighbor distance and uniform sampling. Negative values favor the baseline; on Melody, distance ranking uses CLaMP~3 space (pitch-distance cells left dashed).}\label{tab:loo-contrasts}
\begin{tabular*}{\linewidth}{@{\extracolsep{\fill}}llrrrr@{}}\toprule
& & \multicolumn{2}{c}{UOT minus Distance} & \multicolumn{2}{c@{}}{UOT minus Uniform}\\
\cmidrule(lr){3-4}\cmidrule(l){5-6}
Held-out & Credit & Top-1 & Top-2 & Top-1 & Top-2\\\midrule
\multicolumn{6}{@{}l}{\itshape GroupOT draws (209 prompt--seed groups, 1,170 passes)}\\
Pitch & Pitch & $+3.97\,[2.38,5.92]$ & $+2.06\,[1.06,3.12]$ & $+4.93\,[3.46,6.52]$ & $+2.85\,[2.13,3.59]$ \\
 & CLaMP~3 (.05) & $+0.10\,[-1.61,2.00]$ & $+0.42\,[-0.35,1.25]$ & $+0.52\,[-0.97,2.10]$ & $+0.61\,[-0.04,1.32]$ \\
 & CLaMP~3 (.10) & $+0.11\,[-1.54,1.93]$ & $+0.27\,[-0.61,1.16]$ & $+0.53\,[-0.76,1.98]$ & $+0.46\,[-0.25,1.20]$ \\
\addlinespace[1.5pt]
CLaMP~3 & Pitch & $-0.27\,[-2.40,1.43]$ & $-0.35\,[-1.28,0.61]$ & $+0.47\,[-0.76,1.64]$ & $+0.17\,[-0.44,0.79]$ \\
 & CLaMP~3 (.05) & $+2.36\,[0.46,4.69]$ & $+0.99\,[-0.03,1.97]$ & $+4.05\,[2.31,6.15]$ & $+1.97\,[1.15,2.87]$ \\
 & CLaMP~3 (.10) & $+2.75\,[0.76,5.15]$ & $+1.21\,[0.37,2.13]$ & $+4.43\,[2.39,6.80]$ & $+2.18\,[1.34,3.11]$ \\
\addlinespace[1.5pt]
Melody & Pitch & --- & --- & $+0.02$ & $-0.26$ \\
 & CLaMP~3 (.05) & $-2.37\,[-5.08,-0.10]$ & $-1.73\,[-3.10,-0.39]$ & $+0.95\,[-0.71,3.11]$ & $+0.22\,[-0.79,1.31]$ \\
 & CLaMP~3 (.10) & $-2.50\,[-5.05,-0.28]$ & $-1.68\,[-3.07,-0.36]$ & $+0.83\,[-0.91,3.12]$ & $+0.27\,[-0.64,1.30]$ \\
\midrule
\multicolumn{6}{@{}l}{\itshape KL-Binary draws (190 prompt--seed groups, 1,108 passes)}\\
Pitch & Pitch & $+1.70\,[-0.03,3.29]$ & $+0.81\,[-0.08,1.64]$ & $+3.68\,[1.67,5.64]$ & $+2.03\,[1.19,2.94]$ \\
 & CLaMP~3 (.05) & $-0.40\,[-2.12,1.17]$ & $-0.13\,[-0.97,0.79]$ & $+0.75\,[-0.49,2.15]$ & $+0.54\,[-0.12,1.30]$ \\
 & CLaMP~3 (.10) & $-0.29\,[-1.91,1.27]$ & $-0.18\,[-1.05,0.77]$ & $+0.86\,[-0.36,2.26]$ & $+0.50\,[-0.18,1.27]$ \\
\addlinespace[1.5pt]
CLaMP~3 & Pitch & $-0.38\,[-1.78,0.98]$ & $-0.40\,[-1.12,0.29]$ & $+0.95\,[-0.22,2.20]$ & $+0.32\,[-0.38,1.08]$ \\
 & CLaMP~3 (.05) & $+1.28\,[-0.37,2.91]$ & $+0.33\,[-0.43,1.09]$ & $+3.83\,[1.92,5.84]$ & $+1.68\,[1.04,2.37]$ \\
 & CLaMP~3 (.10) & $+1.36\,[-0.26,2.93]$ & $+0.38\,[-0.36,1.12]$ & $+3.92\,[2.08,5.91]$ & $+1.73\,[1.11,2.39]$ \\
\addlinespace[1.5pt]
Melody & Pitch & --- & --- & $+1.69$ & $+1.11$ \\
 & CLaMP~3 (.05) & $-2.08\,[-5.16,0.85]$ & $-1.86\,[-3.62,-0.25]$ & $-0.14\,[-1.52,1.53]$ & $-0.33\,[-1.27,0.62]$ \\
 & CLaMP~3 (.10) & $-2.08\,[-5.17,0.87]$ & $-1.91\,[-3.67,-0.37]$ & $-0.14\,[-1.56,1.53]$ & $-0.38\,[-1.27,0.50]$ \\
\bottomrule\end{tabular*}
\end{table*}

\begin{exhibitprose}\small
In Tables~\ref{tab:loo-baselines} and~\ref{tab:loo-contrasts}, pitch credit on GroupOT draws adds $+3.97$~pp $[2.38,5.92]$ held-out pitch coverage over nearest-neighbor distance at Top-1 ($+2.06$~pp Top-2), and neural credit adds $+2.36$~pp $[0.46,4.69]$ at $\varepsilon{=}.05$ and $+2.75$~pp $[0.76,5.15]$ at $\varepsilon{=}.10$ in CLaMP~3 space. Gains align with the evaluation view: distance leads at Top-2 on Melody and cross-pool neural Top-1 differences span zero ($-1.38$~pp $[-4.01,0.91]$ at $\varepsilon{=}.10$), complementing the online training gains in Tables~\ref*{tab:tab3_folk_v3_v2} and~\ref*{tab:tab2_apps_bach_qwen8b}.
\end{exhibitprose}

\Needspace{24\baselineskip}
\subsection{Does the coupling transfer to programs?}
\begin{table*}[tb!]
\centering\fontsize{7.8}{9.3}\selectfont\setlength{\tabcolsep}{2pt}\renewcommand{\arraystretch}{1.04}
\caption{Leave-one-out coverage loss on GroupOT draws. Folk has 209 groups and 1,170 passes. APPS has 345 groups and 2,196 passes. Defined counts groups with variation in both variables, separately by fold. Zero is the percentage of all groups in which every deletion has zero effect. Intervals are paired 95\% bootstrap intervals.}\label{tab:apps-loo-coupling}
\begin{tabular*}{\linewidth}{@{\extracolsep{\fill}}llrrrr@{}}
\toprule
Credit $\to$ loss & References & Defined & Zero (\%) & Pooled $\rho$ & Mean group $\rho$\\
\midrule
Pitch $\to$ Pitch & Held out & 190 & 8.1 & $.430\,[.362,.494]$ & $.476\,[.393,.555]$ \\
Pitch $\to$ CLaMP~3 & Held out & 169 & 17.2 & $.064\,[-.017,.158]$ & $.087\,[-.036,.224]$ \\
AST $\to$ AST & Full-Ref & 95 & 72.2 & $.220\,[.143,.298]$ & $.607\,[.432,.761]$ \\
AST $\to$ AST & Split-Ref & 65/52 & 82.5 & $.170\,[.116,.223]$ & $.536\,[.343,.715]$ \\
AST $\to$ L0 & Full-Ref & 88 & 71.6 & $.135\,[.057,.213]$ & $.316\,[.099,.545]$ \\
AST $\to$ L0 & Split-Ref & 56/51 & 83.3 & $.125\,[.057,.186]$ & $.451\,[.254,.642]$ \\
AST $\to$ L2 & Full-Ref & 87 & 70.7 & $.117\,[.027,.199]$ & $.323\,[.038,.619]$ \\
AST $\to$ L2 & Split-Ref & 54/59 & 81.7 & $.123\,[.055,.187]$ & $.402\,[.188,.629]$ \\
\bottomrule
\end{tabular*}
\par\medskip
\begin{tabular*}{\linewidth}{@{\extracolsep{\fill}}llrr@{}}
\toprule
\multicolumn{4}{@{}l}{\itshape APPS Top-1 difference in mean loss per selected pass (pp)}\\
Loss view & References & GroupOT minus Distance & GroupOT minus Random\\
\midrule
AST & Full-Ref & $+0.96\,[0.11,1.94]$ & $+3.55\,[2.18,5.18]$ \\
AST & Split-Ref & $+0.79\,[0.06,1.64]$ & $+3.04\,[1.69,4.65]$ \\
L0 & Full-Ref & $+0.34\,[-0.35,1.19]$ & $+1.89\,[0.83,3.18]$ \\
L0 & Split-Ref & $+0.03\,[-0.70,0.68]$ & $+2.06\,[0.87,3.50]$ \\
L2 & Full-Ref & $+0.20\,[-0.56,0.99]$ & $+1.42\,[0.45,2.68]$ \\
L2 & Split-Ref & $-0.10\,[-0.85,0.62]$ & $+1.91\,[0.66,3.60]$ \\
\bottomrule
\end{tabular*}
\end{table*}
\begin{exhibitprose}\small
\paragraph{Holding the candidate pool fixed.}
In Table~\ref{tab:apps-loo-coupling}, for each problem and seed with at least two passes, deleting one pass measures the drop in human reference coverage (fifth-neighbor radius), where higher scores predict larger loss upon removal. Pooled $\rho$ ranks all passes jointly; mean group $\rho$ weights defined groups equally, and Top-1 averages include constant groups with uniform tie-breaking.

\paragraph{Separating the references.}
Full-Ref uses all 15 human programs for scoring and coverage; Split-Ref shuffles references per problem (seed 20261216), fits the 26-feature AST vocabulary on seven, evaluates coverage on eight, swaps roles, and averages across 5,000 crossed seed--problem draws (L0/L2 use independent features with symmetric L2 normalization). Filtering eight problems with cross-fold normalized text overlap leaves 172 and pooled L2 $\rho=.112\,[.042,.175]$.

\paragraph{Redundancy and ranking.}
In full-reference L2, 244/345 groups (70.7\%) show zero single-deletion loss. In 32 groups all references lie outside the fifth-neighbor radius. In 212, every hit has another witness, matching the small additional-pass effects in Table~\ref{tab:pass-budget}. Which pass matters most in a fixed group? On split L2, deleting the top-ranked pass costs 1.91~pp more than random deletion. The interval for the difference from nearest-neighbor selection spans zero. Training changes which programs enter the group. On APPS, GroupOT achieves higher L2@8 than DIVER and DAPO-Div (Table~\ref*{tab:tab2_apps_bach_qwen8b}A). Cross-domain comparisons are descriptive given different pool sizes and histories.

\paragraph{Before training.}
On the original 60 problems under the initial policy, three of 29 eligible groups per fold have defined split-reference L2 correlations (pooled $\rho=.018\,[-.173,.183]$, problem resampling), leaving pre-training signal sparse.
\end{exhibitprose}

\Needspace{14\baselineskip}
\subsection{Sensitivity to neighborhood size and tradition}
\begin{table*}[tb!]
\centering\fontsize{7.8}{9.3}\selectfont\setlength{\tabcolsep}{2.6pt}\renewcommand{\arraystretch}{1.04}
\caption{Coverage differences (pp) as neighbor rank $\ell$ varies with eight draws per prompt. Folk compares GroupOT with KL-Binary at $\beta=.005$. APPS uses Binary as the control. Rows average three seeds unless specified. CLaMP~3 uses the same 40 subsamples at every rank, recomputing the radius in each subsample.}\label{tab:neighbor-rank}
\begin{tabular*}{\linewidth}{@{\extracolsep{\fill}}lrrrrrrr@{}}\toprule
View / policy & $\ell=1$ & 2 & 3 & 4 & 5 & 6 & 7\\\midrule
\multicolumn{8}{@{}l}{\itshape Uncond. Cov@8, 124 folk prompts or the indicated APPS split (L2)}\\
Folk Pitch & $+1.40$ & $+2.50$ & $+3.40$ & $+4.05$ & $+4.57$ & $+4.92$ & $+4.13$ \\
Folk Melody & $+1.61$ & $+2.83$ & $+3.31$ & $+3.99$ & $+4.42$ & $+3.86$ & $+3.27$ \\
APPS 120 GroupOT & $+1.48$ & $+3.11$ & $+5.02$ & $+5.46$ & $+6.67$ & $+8.69$ & $+9.96$ \\
APPS 120 GroupOT ($\beta{=}0$) & $+0.69$ & $+1.41$ & $+2.30$ & $+2.06$ & $+2.20$ & $+2.87$ & $+3.69$ \\
APPS 180 GroupOT & $+1.17$ & $+2.96$ & $+4.49$ & $+4.84$ & $+6.83$ & $+8.81$ & $+10.09$ \\
APPS 180 GroupOT ($\beta{=}0$) & $+0.85$ & $+2.33$ & $+3.56$ & $+3.54$ & $+4.69$ & $+5.86$ & $+6.86$ \\
\midrule
\multicolumn{8}{@{}l}{\itshape Matched CLaMP~3 coverage, 47 passes and 47 human targets per round}\\
Seed 17 & $+4.73$ & $+4.63$ & $+3.94$ & $+3.30$ & $+2.55$ & $+1.33$ & $+1.17$ \\
Seed 42 & $+7.71$ & $+8.46$ & $+8.14$ & $+8.30$ & $+7.13$ & $+5.90$ & $+4.26$ \\
Seed 103 & $-0.16$ & $-1.17$ & $-3.51$ & $-3.30$ & $-3.09$ & $-2.23$ & $-1.91$ \\
Mean & $+4.10$ & $+3.97$ & $+2.85$ & $+2.77$ & $+2.20$ & $+1.67$ & $+1.17$ \\
\bottomrule\end{tabular*}
\end{table*}

\begin{table*}[tb!]
\centering\fontsize{7.8}{9.3}\selectfont\setlength{\tabcolsep}{2pt}\renewcommand{\arraystretch}{1.04}
\caption{Folk-Scale, GroupOT minus KL-Binary at $\beta=.005$ ($\ell=5$, pp). Left and center omit one tradition from evaluation. Pitch and Melody retain the other eligible prompts. CLaMP~3 rematches at budget $n$. Right decomposes the original seed 103 neural gap by human target over all traditions. Net hits are divided by all 1,880 target slots to give contributions.}\label{tab:tradition-sensitivity}
\begin{tabular*}{\linewidth}{@{\extracolsep{\fill}}lrrrrrrrr@{}}\toprule
& \multicolumn{2}{c}{Uncond. mean} & \multicolumn{3}{c}{Matched after omission} & \multicolumn{3}{c@{}}{Seed 103, fixed targets}\\
\cmidrule(lr){2-3}\cmidrule(lr){4-6}\cmidrule(l){7-9}
Tradition & Pitch & Melody & $n$ & Mean & Seed 103 & Slots & Net hits & Contribution\\\midrule
Alsatian & $+4.31$ & $+4.08$ & 43 & $+2.23$ & $-1.10$ & 154 & $-3$ & $-0.160$ \\
Austrian & $+3.52$ & $+4.38$ & 39 & $+1.11$ & $-3.46$ & 320 & $-1$ & $-0.053$ \\
Chinese & $+5.60$ & $+4.92$ & 39 & $+0.77$ & $-3.59$ & 344 & $-27$ & $-1.436$ \\
Dutch & --- & --- & 44 & $+3.09$ & $-2.56$ & 116 & $-14$ & $-0.745$ \\
German & $+4.93$ & $+4.07$ & 36 & $+1.06$ & $-2.78$ & 424 & 0 & $+0.000$ \\
Lorraine & --- & --- & 46 & $+3.22$ & $-0.54$ & 30 & 1 & $+0.053$ \\
Swiss & $+4.79$ & $+4.88$ & 41 & $+4.27$ & $+1.22$ & 225 & $-12$ & $-0.638$ \\
Yugoslav & $+4.37$ & $+4.23$ & 41 & $+1.46$ & $-5.18$ & 267 & $-2$ & $-0.106$ \\
\bottomrule\end{tabular*}
\end{table*}

\begin{table*}[tb!]
\centering\fontsize{7.8}{9.3}\selectfont\setlength{\tabcolsep}{3pt}\renewcommand{\arraystretch}{1.04}
\caption{All valid draws against the same 95 human melodies in 768-D CLaMP~3. Negative changes favor pitch-trained GroupOT. Individual 95\% intervals resample works. Mean intervals cross works with training seeds (5,000 paired draws).}\label{tab:neural-distances}
\begin{tabular*}{\linewidth}{@{\extracolsep{\fill}}llrrr@{}}\toprule
Distance $\downarrow$ & Seed & KL-Binary & GroupOT & Difference [95\% CI]\\\midrule
$\mathrm{MMD}^2$ & 17 & $0.03618$ & $0.03168$ & $-0.00450\,[-0.01027,-0.00031]$ \\
$\mathrm{MMD}^2$ & 42 & $0.05795$ & $0.03411$ & $-0.02384\,[-0.03324,-0.01595]$ \\
$\mathrm{MMD}^2$ & 103 & $0.05151$ & $0.05243$ & $+0.00093\,[-0.00546,0.00742]$ \\
$\mathrm{MMD}^2$ & Mean & $0.04855$ & $0.03941$ & $-0.00914\,[-0.02353,0.00250]$ \\
\midrule
FD & 17 & $0.22623$ & $0.21642$ & $-0.00981\,[-0.02296,-0.00141]$ \\
FD & 42 & $0.26425$ & $0.22624$ & $-0.03800\,[-0.05794,-0.02509]$ \\
FD & 103 & $0.26350$ & $0.26747$ & $+0.00397\,[-0.00704,0.01665]$ \\
FD & Mean & $0.25133$ & $0.23671$ & $-0.01461\,[-0.04108,0.00605]$ \\
\bottomrule\end{tabular*}
\end{table*}

\begin{exhibitprose}\small
\paragraph{Rank and seed sensitivity.}
At all seven neighbor ranks, mean gains are positive for folk Pitch and Melody over KL-Binary ($\beta{=}.005$) and for APPS L2 over Binary (Table~\ref{tab:neighbor-rank}). Omitting one tradition at a time leaves folk pitch gains of $+3.52$--$+5.60$~pp (Table~\ref{tab:tradition-sensitivity}). Mean matched CLaMP~3 gains stay positive at every rank. At $\ell{=}5$, gains by seed are $+2.55$, $+7.13$, and $-3.09$~pp. Across 1,880 target slots, seed 103 yields 58 fewer hits overall, including net losses of 27 on Chinese, 14 on Dutch and 12 on Swiss melodies. Rematching without Swiss melodies gives $+1.22$~pp for that seed. Six traditions meet the $\ge 8$ reference threshold for handcrafted views; Dutch and Lorraine hold fewer test references.

\paragraph{Global distances.}
Unbiased $\mathrm{MMD}^2$ uses median positive human RBF bandwidth and FD adds $10^{-6}I$ to covariances; mean FD and $\mathrm{MMD}^2$ shifts favor GroupOT (Table~\ref{tab:neural-distances}), with crossed CIs spanning zero via seed 103 across varying valid counts.
\end{exhibitprose}

\Needspace{14\baselineskip}
\section{Training dynamics and failure records}\label{sec:appF}
\begin{figure*}[tb!]\centering
\includegraphics[width=\textwidth]{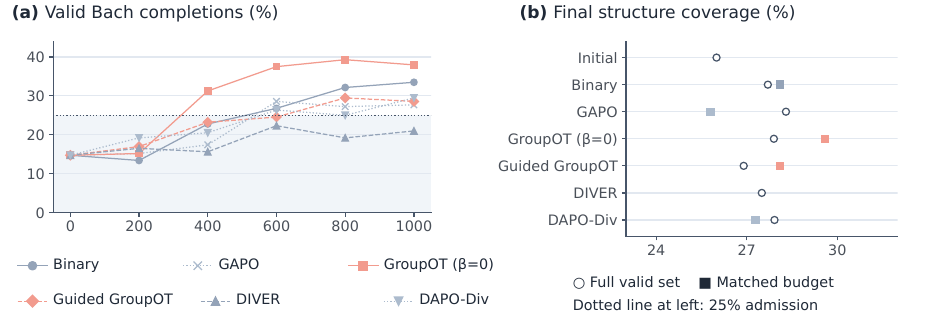}
\caption{Bach chorale validity trajectories across six policies (a) and all-valid and matched structure coverage at step 1,000 (b).}\label{fig:figA2_bach_harmonization}
\end{figure*}

\begin{figure*}[tb!]\centering
\includegraphics[width=\textwidth]{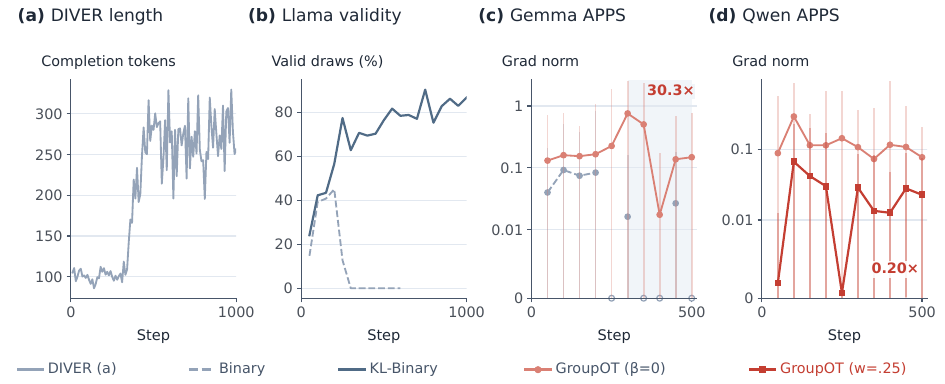}
\caption{DIVER completed 1,000 training steps (a, seed 42). Repeated length-cap hits halted evaluation. Llama Binary ended at step 600 (b). Gradient norms (c,d) show 50-step means and ranges. Open circles mark all-zero windows. Gemma GroupOT$_0$ averages $30.3\times$ Binary in steps 301--500. Qwen GroupOT ($w{=}.25$, $\beta{=}.002$) averages $0.20\times$ GroupOT$_0$.}\label{fig:figA5_training_dynamics}
\end{figure*}

\begin{exhibitprose}\small
Pass rate and coverage follow distinct trajectories in Bach (Figure~\ref{fig:figA2_bach_harmonization}), while Figure~\ref{fig:figA5_training_dynamics} shows how step-level trajectories capture training stability beyond final scores: DIVER seed 42 shifted budget toward long completions, Llama Binary ended at step 600, Gemma APPS GroupOT ($\beta{=}0$) reached $30.3\times$ Binary's step 301--500 gradient norm, and separate Gemma APPS $\beta{=}.002$ KL-Binary and centered GroupOT runs ended at steps 393 and 11 of 500, so final Gemma APPS evaluations report the completed Binary and GroupOT ($\beta{=}0$) runs (Tables~\ref*{tab:tab4_x1_apps_forensics},~\ref{tab:apps_prospective_split}), while Folk-Scale reports $\beta{=}.005$ (Table~\ref{tab:familyall}).

On Qwen APPS, raising $w$ from $.25$ to $1.0$ (vs.\ $5.01\times$ smaller gradient norm at $w{=}.25$ than uncentered GroupOT$_0$) lifts mean gradient norm from $.0247$ to $.0372$, mean KL from $.0115$ to $.0184$, and all-pass mean $|A_i|$ by $4.69\times$ ($.00687\to.03220$ over 223 and 217 all-pass groups), while the $\pm.95$ safety clip stayed inactive across all 2,413 passes, matching the $+3.63$~pp L0 gain in Table~\ref{tab:code_ablation} (on the original 60 problems, GroupOT$_0$ solved seven tasks missed at $\beta{=}.002, w{=}1$).
\end{exhibitprose}

\Needspace{14\baselineskip}
\section{Verifier calibration and diagnostic inventory}\label{sec:controls}
\begin{table*}[tb!]\centering\fontsize{7.6}{9.0}\selectfont\setlength{\tabcolsep}{2.5pt}\renewcommand{\arraystretch}{1.04}
\caption{Supplementary collections and initial diagnostics. Left counts prompt IDs (training comparisons use 192 Folk-Free prompts and 28 free Bach prompts). Right gives eight draws per test prompt under off-the-shelf closed-book thinking decoding for Lead-sheet and Bach (direct decoding for the Qwen3-8B Bach RL baseline is 33/224 in Table~\ref{tab:bach_summary}), and direct decoding (\texttt{enable\_thinking=False}) on Folk-Scale's 137 prompts.}\label{tab:inventory}
\begin{minipage}[t]{.485\linewidth}\vspace{0pt}\centering
\begin{tabular*}{\linewidth}[t]{@{\extracolsep{\fill}}lrrrr@{}}\toprule
Collection & All & Train & Dev & Test\\\midrule
Folk-Free & 720 & 432 & 72 & 216 \\
Lead-sheet accomp. & 643 & 445 & 67 & 131 \\
Bach harmonization & 483 & 357 & 42 & 84 \\
Total & 1,846 & 1,234 & 181 & 431 \\
\bottomrule\end{tabular*}\end{minipage}\hfill
\begin{minipage}[t]{.485\linewidth}\vspace{0pt}\centering
\begin{tabular*}{\linewidth}[t]{@{\extracolsep{\fill}}lrrr@{}}\toprule
Initial policy & Lead / 1,048 & Bach / 224 & Folk macro (\%)\\\midrule
Qwen3-4B & 30 & 17 & 8.29 \\
Qwen3-8B & 199 & 65 & 2.89 \\
Qwen3-14B & 410 & 102 & 33.03 \\
Qwen3.6-35B & 784 & 87 & 44.93 \\
Gemma-3-12B & 38 & 16 & 42.12 \\
Llama-3.1-8B & 2 & 6 & 7.60 \\
Ministral-3-8B & 0 & 13 & 6.68 \\
\bottomrule\end{tabular*}\end{minipage}\end{table*}

\begin{exhibitprose}\small
On 1,048 lead-sheet draws (Table~\ref{tab:inventory}), Qwen3.6-35B passes 784 (74.81\%, 9.04\% pitch coverage) vs.\ 199 (18.99\%, 1.92\%) for Qwen3-8B; folk checks accept 80.3\% overall (69.3\% test) while rejecting all 1,106 perturbations (Table~\ref{tab:verifier-calibration}).

\textbf{Folk-Scale construction.} Of 8,473 Essen files, 8,165 belong to the eight target traditions. We retain 7,268 monophonic scores with one meter and one declared key. From the opening or first full measure, we consider four or eight bars containing 16--32 notes, ending at a measure boundary without splitting notes. We favor phrase endings, then earlier starts, breaking ties by hash (seed 17). This yields one passage per eligible work (6,902 passages). We transpose by whole octaves toward MIDI 66. Hashing work identifiers (seed 20261104) gives 4,819/677/1,406 eligible train/dev/test passages. Within each tradition we cycle through strata defined by meter, bar count, mode and tonic, taking passages in hash order (seed 17). Caps of 16 dev and 30 test passages per tradition yield 75 dev and 137 test prompts.
\end{exhibitprose}
\begin{table*}[tb!]
\centering\fontsize{7.6}{9.0}\selectfont\setlength{\tabcolsep}{2.5pt}\renewcommand{\arraystretch}{1.04}
\caption{Calibration on frozen Essen witnesses and paired negative controls. Held-out perturbations use the 158 passing development and test witnesses.}
\label{tab:verifier-calibration}
\begin{minipage}[t]{.485\linewidth}\vspace{0pt}\centering
\begin{tabular*}{\linewidth}[t]{@{\extracolsep{\fill}}lrr@{}}\toprule
Human witnesses & Passed & Total \\\midrule
All & 3,945 & 4,912 \\
Train & 3,787 & 4,700 \\
Development & 63 & 75 \\
Test & 95 & 137 \\
\midrule Perturbation & Rejected & Total \\\midrule
Uniform in register & 158 & 158 \\
Tonic repetition & 158 & 158 \\
Two or three pitch classes & 158 & 158 \\
Large-leap permutation & 158 & 158 \\
Changed final pitch & 158 & 158 \\
Out-of-scale replacement & 158 & 158 \\
Octave shift outside register & 158 & 158 \\
\bottomrule\end{tabular*}\end{minipage}\hfill
\begin{minipage}[t]{.485\linewidth}\vspace{0pt}\centering
\begin{tabular*}{\linewidth}[t]{@{\extracolsep{\fill}}lrr@{}}\toprule
Human rule & Passed (\%) & Sole fail \\\midrule
format & 100.00 & 0 \\
note\_count & 100.00 & 0 \\
vocal\_register & 100.00 & 0 \\
vocal\_span & 98.45 & 28 \\
pitch\_classes\_ge4 & 98.55 & 21 \\
pitch\_dominance\_lt\_half & 96.15 & 134 \\
leap\_within\_octave & 98.78 & 29 \\
tritone\_leap & 97.07 & 113 \\
leap\_recovery & 92.32 & 293 \\
finalis & 100.00 & 0 \\
outside\_cap & 95.44 & 191 \\
\bottomrule\end{tabular*}\end{minipage}
\end{table*}

\begin{exhibitprose}\small
\paragraph{Bach calibration and checks.}
Rescoring 400 Bach chorales yields 153 \texttt{free}, 82 \texttt{basic}, and 42 \texttt{strict} passes (of 247 \texttt{free} rejections, 225 trigger beat chords and 75 voice range with 53 overlapping; 156 pass chords after dropping one non-chord tone, 90 matching passing-tone rules). Transposition-invariant checks confirm zero soprano overlap between 357 training prompts and 28 test groups, and all 65 thinking-decoded Qwen3-8B passes in Table~\ref{tab:inventory} show 0.00\% near-matches against 331 chorales at threshold 0.8 (52.71\% non-memorized coverage beside Table~\ref{tab:bach_summary}'s direct baseline).
\end{exhibitprose}

\Needspace{14\baselineskip}
\subsection{Testbed selection rationale}\label{sec:testbed-rationale}
\begin{table*}[tb!]\centering\fontsize{7.8}{9.1}\selectfont\setlength{\tabcolsep}{3.5pt}
\caption{Comparison of candidate testbeds for diagnosing homogenization without repetition and evaluating reference-anchored RLVR. Folk-Scale and APPS satisfy all four diagnostic criteria while spanning both cross-prompt ($H{=}64$) and per-problem ($H{=}0$) reference geometries.}\label{tab:testbed-comparison}
\begin{tabularx}{\linewidth}{@{}lccccX@{}}\toprule
Benchmark family & Hard verifier & Human support & Objective features & Mode-label free & Role and scope \\\midrule
Open-ended text / audio & No & Yes & Partial & Yes & Dispersion couples breadth with quality shift; tracked via NoveltyBench retention \citep{NoveltyBench} \\\addlinespace[1.5pt]
Math reasoning \citep{Lee2026} & Final answer & Partial & Free-form text & Judge / taxonomy & Verifies scalar answers while intermediate strategies use taxonomies or LLM judges \\\addlinespace[1.5pt]
ModeBench \citep{ModeBench} & Yes & Synthetic & Discrete ID & Mode-labeled & Verifier supplies discrete mode IDs from synthetic generators alongside labeled modes \\\addlinespace[1.5pt]
\textbf{Folk-Scale (ours)} & Yes (11 rules) & Yes (Essen) & Pitch / interval & Yes & Shared tradition pools enable cross-prompt history ($H{=}64$) and cultural collapse checks \\\addlinespace[1.5pt]
\textbf{Python APPS (ours)} & Yes (unit tests) & Yes (15/prob.) & AST / L0, L2 & Yes & Disjoint per-problem pools isolate history-free ($H{=}0$) structural transfer \\
\bottomrule\end{tabularx}
\end{table*}
\begin{exhibitprose}\small
Table~\ref{tab:testbed-comparison} contrasts human reference pools shared within traditions ($H{=}64$) with disjoint problem-specific pools ($H{=}0$).

\textbf{Folk constraints.} Before calibration we exclude train and dev passages that occur in reserved test music with the same timing, even under transposition. Removing 118 train and 18 dev passages leaves 5,360. We use the pooled 95th percentile of pitch span (17 semitones) and the within-tradition 95th percentile of out-of-scale share, capped at 25\% and rounded down to a note count. For Chinese passages we fit a transposed pentatonic core minimizing outside notes. Elsewhere we use the declared key, choosing natural or harmonic minor by the same criterion for minor keys. All 30 Chinese test prompts permit one to three outside notes. Strict pentatonicity is a separate outcome (Table~\ref{tab:folk-pentatonic-audit}). Prompts retain onset--duration pairs and the final pitch class, omitting titles, lyrics and notation. We drop one training passage whose required final pitch class violates its scale constraint, leaving 4,700 training prompts.
\end{exhibitprose}

\Needspace{14\baselineskip}
\section{Code representation and prompt controls}\label{sec:appH}
\begingroup\setlength{\abovecaptionskip}{2pt}\setlength{\belowcaptionskip}{2pt}
\begin{table*}[tb!]\centering\fontsize{7.1}{8.6}\selectfont\setlength{\tabcolsep}{1.0pt}\renewcommand{\arraystretch}{1.08}
\caption{Independent Cov@8 differences (pp, 180 APPS problems). $^\dagger$ identifies KL-Binary $.0005$. All rows compare against Binary except the explicit GroupOT minus KL-Binary row. Bold marks positive 95\% intervals (5,000 paired resamples, crossed over seeds and problems for three seeds). L0 scores raw code; L1 removes wrappers and L2 also normalizes pure input reads on both sides.}\label{tab:wrapper-control}
\begin{tabular*}{\linewidth}{@{\extracolsep{\fill}}lrrr@{}}\toprule
Model and reward & L0 (Original) & L1 & L2 \\\midrule
\multicolumn{4}{@{}l}{\itshape Single-seed uncentered GroupOT ($\beta{=}0$, seed 17)}\\
Qwen3-8B GroupOT ($\beta{=}0$, seed 17) & $\boldsymbol{+3.04}\,[+0.30, +5.89]$ & $+2.59\,[-0.15, +5.44]$ & $+2.19\,[-0.41, +4.93]$ \\
Qwen3-4B GroupOT ($\beta{=}0$, seed 17) & $\boldsymbol{+2.56}\,[+0.22, +5.00]$ & $+1.30\,[-1.04, +3.67]$ & $+1.89\,[-0.52, +4.33]$ \\
Gemma-3-12B GroupOT ($\beta{=}0$, seed 17) & $\boldsymbol{+5.96}\,[+3.33, +8.82]$ & $+1.15\,[-1.07, +3.52]$ & $+1.11\,[-1.15, +3.59]$ \\
Llama-3.1-8B GroupOT ($\beta{=}0$, seed 17) & $-0.37\,[-2.67, +2.04]$ & $-0.30\,[-2.59, +2.11]$ & $-0.67\,[-2.89, +1.56]$ \\
Ministral-3-8B GroupOT ($\beta{=}0$, seed 17) & $\boldsymbol{+12.56}\,[+8.67, +16.67]$ & $\boldsymbol{+12.70}\,[+8.85, +16.74]$ & $\boldsymbol{+11.30}\,[+7.44, +15.37]$ \\
\midrule
\multicolumn{4}{@{}l}{\itshape Three-seed Qwen3-8B, Ministral-3-8B and unified GroupOT ($w{=}1$)}\\
Qwen3-8B KL-Binary $.0005^\dagger$ (3-seed) & $-0.27\,[-1.89, +1.48]$ & $-0.05\,[-1.63, +1.84]$ & $-0.46\,[-2.00, +1.10]$ \\
Qwen3-8B DAPO-Div (3-seed) & $-0.91\,[-3.90, +2.04]$ & $-1.32\,[-4.10, +1.48]$ & $-1.04\,[-3.68, +1.70]$ \\
Qwen3-8B DIVER (3-seed) & $-2.52\,[-6.46, +1.15]$ & $-2.31\,[-6.12, +1.33]$ & $-2.72\,[-6.48, +0.48]$ \\
Qwen3-8B GroupOT ($\beta{=}0$, 3-seed) & $\boldsymbol{+5.81}\,[+2.33, +9.10]$ & $\boldsymbol{+5.22}\,[+1.85, +8.37]$ & $\boldsymbol{+4.69}\,[+1.40, +7.85]$ \\
Qwen3-8B GroupOT ($w{=}1,\beta{=}.002$, seed 17) & $\boldsymbol{+2.85}\,[+0.11, +5.74]$ & $\boldsymbol{+2.74}\,[+0.04, +5.56]$ & $+1.26\,[-1.48, +4.07]$ \\
Qwen3-8B GroupOT ($w{=}1,\beta{=}.0005$, 3-seed) & $\boldsymbol{+8.30}\,[+2.67, +13.93]$ & $\boldsymbol{+7.43}\,[+2.18, +12.75]$ & $\boldsymbol{+6.83}\,[+0.85, +12.46]$ \\
Qwen3-8B GroupOT ($w{=}1,\beta{=}.0005$, 3-seed) $-$ KL-Binary$^\dagger$ & $\boldsymbol{+8.57}\,[+3.18, +13.90]$ & $\boldsymbol{+7.48}\,[+2.85, +12.38]$ & $\boldsymbol{+7.28}\,[+1.26, +12.78]$ \\
Ministral-3-8B GroupOT ($\beta{=}0$, 3-seed) & $\boldsymbol{+8.69}\,[+4.22, +13.63]$ & $\boldsymbol{+9.15}\,[+4.91, +13.84]$ & $\boldsymbol{+8.54}\,[+4.81, +12.78]$ \\
Ministral-3-8B GroupOT ($w{=}1,\beta{=}.0005$, 3-seed) & $\boldsymbol{+11.68}\,[+7.79, +15.81]$ & $\boldsymbol{+12.15}\,[+8.07, +16.38]$ & $\boldsymbol{+11.21}\,[+7.51, +15.04]$ \\
\midrule
\multicolumn{4}{@{}l}{\itshape Additional Qwen3-8B controls and ablations (seed 17, over Binary)}\\
Distance (seed 17) & $-4.19\,[-6.52, -2.04]$ & $-4.33\,[-6.85, -2.07]$ & $-4.52\,[-6.89, -2.30]$ \\
Guided GroupOT (seed 17) & $+1.15\,[-1.19, +3.67]$ & $+1.41\,[-0.96, +4.00]$ & $+0.85\,[-1.26, +3.19]$ \\
Diversity Prompt (seed 17) & $-3.48\,[-5.41, -1.70]$ & $-3.30\,[-5.30, -1.41]$ & $-3.04\,[-5.22, -0.93]$ \\
Verbalized (seed 17) & $\boldsymbol{+4.37}\,[+1.41, +7.37]$ & $\boldsymbol{+5.52}\,[+2.41, +8.78]$ & $\boldsymbol{+3.89}\,[+0.96, +6.89]$ \\
Human SFT (seed 17) & $+4.70\,[-0.07, +9.41]$ & $+3.37\,[-1.48, +8.37]$ & $+3.00\,[-1.63, +7.70]$ \\
GroupOT ($w{=}.25,\beta{=}.002$, seed 17) & $-0.78\,[-2.41, +0.85]$ & $-0.78\,[-2.59, +1.11]$ & $-1.67\,[-3.37, +0.07]$ \\
\bottomrule\end{tabular*}
\end{table*}

\begin{table*}[tb!]\centering\fontsize{7.8}{9.4}\selectfont\setlength{\tabcolsep}{2.5pt}\renewcommand{\arraystretch}{1.10}
\caption{Passing draws per problem (180 APPS tasks, seed 17). Rows index Binary, columns index each GroupOT policy. Percentages condition on rows.}\label{tab:transitions}
\begin{tabular*}{\linewidth}{@{\extracolsep{\fill}}lrrr@{\hspace{14pt}}rrr@{}}\toprule
 & \multicolumn{3}{c}{GroupOT ($\beta{=}0$, seed 17)} & \multicolumn{3}{c@{}}{GroupOT ($\beta{=}.0005$, seed 17)}\\
\cmidrule(lr){2-4}\cmidrule(l){5-7}
Binary passes & 0 passes & 1--6 passes & 7--8 passes & 0 passes & 1--6 passes & 7--8 passes\\\midrule
0 ($n{=}59$) & 47 (79.7\%) & 12 (20.3\%) & 0 (0.0\%) & 47 (79.7\%) & 12 (20.3\%) & 0 (0.0\%) \\
1--6 ($n{=}54$) & 7 (13.0\%) & 42 (77.8\%) & 5 (9.3\%) & 8 (14.8\%) & 42 (77.8\%) & 4 (7.4\%) \\
7--8 ($n{=}67$) & 1 (1.5\%) & 4 (6.0\%) & 62 (92.5\%) & 0 (0.0\%) & 7 (10.4\%) & 60 (89.6\%) \\
\bottomrule\end{tabular*}\end{table*}

\begin{exhibitprose}\small
On 180 APPS problems (seed 17), GroupOT ($\beta{=}.0005$) solves 12 of the 59 problems Binary misses. Binary solves 8 that GroupOT misses (Table~\ref{tab:transitions}).
\paragraph{Deduplication on APPS.}
On the 120 held-out problems, we keep the first passing program per distinct Python AST (including identifiers, excluding source locations) or per distinct L2 vector. Rematching within each problem and seed retains all 360 pairs, with both sides scoring zero at a zero budget. Against KL-Binary at $\beta{=}.0005$, GroupOT gains $+5.17\,[1.11,10.24]$~pp after AST deduplication and $+5.15\,[1.36,9.84]$~pp after L2 deduplication (5,000 crossed resamples).

\paragraph{Decoding controls.}
We adapt Verbalized Sampling (\S\ref*{sec:1}) to single-answer verification on Folk-Scale and APPS. The model considers and weights alternatives internally, then returns one sampled answer in the required format.
We evaluate each of three checkpoints per policy (seeds 17, 42, 103) with and without Verbalized sampling. We reuse archived direct draws and decode both Verbalized arms with vLLM. At seed 17, rerunning Binary with Verbalized changes L2@8 on all 180 problems from 24.59\% (Table~\ref{tab:prompt-controls}A) to 24.33\% ($-0.26$~pp $[-2.52,1.96]$, paired by problem). Comparisons across prompts therefore include possible decoding effects.
\end{exhibitprose}
\Needspace{24\baselineskip}
\begin{table*}[tb!]\centering\fontsize{7.6}{9.0}\selectfont\renewcommand{\arraystretch}{1.04}
\caption{Qwen3-8B prompt controls (A and B, seed 17). A. Folk-Scale uses 137 rhythms for counts, 124 for Pitch / Melody Cov@8, 43 matched passes for Pitch / Melody and 47 for CLaMP~3. APPS reports AST / L0 and matches six policies for L2. Prompt variants use KL-Binary $.002$ on folk and Binary on code. B uses 40 rhythms for counts and 30 for Pitch / Melody Cov@8. C crosses training and prompting on APPS (GroupOT $\beta{=}.0005$, seeds 17, 42, 103). All use eight draws per prompt.}\label{tab:prompt-controls}
\setlength{\tabcolsep}{2.2pt}\begin{tabular*}{\linewidth}{@{\extracolsep{\fill}}llrrrrrrr@{}}\toprule
\textbf{A.} Task & Prompt or policy & Valid & Trunc. & Solved & Uncond. I / II & Matched I / II & CLaMP~3 & FD $\downarrow$\\\midrule
Folk & KL-Binary ($.002$) & 620 & 0 & 92 & 22.55 / 32.03 & 76.37 / 83.61 & 74.31 & 0.329 \\
Folk & Diversity Prompt & 603 & 0 & 92 & 22.16 / 30.20 & 77.65 / 83.72 & 74.10 & 0.327 \\
Folk & Verbalized & 634 & 0 & 92 & 21.73 / 28.50 & 74.14 / 83.42 & 72.77 & 0.336 \\
Folk & GroupOT ($.005$) & 453 & 0 & 93 & 26.81 / 30.15 & 84.13 / 81.71 & 92.87 & 0.216 \\
\midrule
APPS & Binary & 676 & 40 & 121 & 19.07 / 21.48 & 74.88 / 77.65 & \multicolumn{2}{c}{n/a} \\
APPS & Diversity Prompt & 684 & 36 & 120 & 19.26 / 18.00 & 72.29 / 72.93 & \multicolumn{2}{c}{n/a} \\
APPS & Verbalized & 759 & 135 & 135 & 23.93 / 25.85 & 79.66 / 83.37 & \multicolumn{2}{c}{n/a} \\
APPS & GroupOT ($\beta{=}0$) & 693 & 41 & 125 & 20.37 / 24.52 & 76.93 / 80.67 & \multicolumn{2}{c}{n/a} \\
APPS & GroupOT ($\beta{=}.002$) & 692 & 44 & 120 & 21.15 / 24.33 & 76.11 / 82.27 & \multicolumn{2}{c}{n/a} \\
APPS & GroupOT ($\beta{=}.0005$) & 706 & 35 & 125 & 21.00 / 23.96 & 77.05 / 81.95 & \multicolumn{2}{c}{n/a} \\
\midrule
\multicolumn{9}{@{}l}{\itshape A (continued). APPS independent L2 coverage (\%), eight draws per problem}\\
\multicolumn{2}{@{}l}{Policy or difference} & \multicolumn{3}{c}{Uncond. (60 / 120 / 180)} & \multicolumn{2}{c}{Matched (22 / 46 / 68)} & \multicolumn{2}{c@{}}{Trunc. / 1,440}\\
\cmidrule(lr){3-5}\cmidrule(lr){6-7}\cmidrule(l){8-9}
\multicolumn{2}{@{}l}{Verbalized} & \multicolumn{3}{c}{23.89 / 24.94 / 24.59} & \multicolumn{2}{c}{83.40 / 79.28 / 80.61} & \multicolumn{2}{c@{}}{135}\\
\multicolumn{2}{@{}l}{GroupOT .0005} & \multicolumn{3}{c}{20.67 / 21.61 / 21.30} & \multicolumn{2}{c}{86.46 / 79.72 / 81.90} & \multicolumn{2}{c@{}}{35}\\
\multicolumn{2}{@{}l}{Pooled difference (pp)} & \multicolumn{3}{c}{$+3.30\,[+0.70,+6.04]$} & \multicolumn{2}{c}{$-1.29\,[-5.09,+1.88]$} & \multicolumn{2}{c@{}}{+100 draws}\\
\bottomrule\end{tabular*}\par\medskip
\setlength{\tabcolsep}{2.2pt}\begin{tabular*}{\linewidth}{@{\extracolsep{\fill}}llrrrrrr@{}}\toprule
\textbf{B.} Policy & Wording & Valid/320 & Trunc. & Pitch Cov@8 (\%) & Melody Cov@8 (\%) & FD $\downarrow$ & Prefix reuse (\%)\\\midrule
Initial & Original & 1 & 319 & n/a & n/a & n/a & 31.6 \\
Initial & A & 0 & 320 & n/a & n/a & n/a & 30.0 \\
Initial & B & 1 & 319 & n/a & n/a & n/a & 21.9 \\
KL-Binary ($.002$) & Original & 201 & 0 & 26.21 & 35.42 & 0.378 & n/a \\
KL-Binary ($.002$) & A & 10 & 3 & 0.00 & 0.62 & 0.641 & n/a \\
KL-Binary ($.002$) & B & 20 & 2 & 1.81 & 3.89 & 0.605 & n/a \\
KL-Binary ($.002$) & C & 21 & 13 & 2.15 & 6.13 & 0.499 & n/a \\
GroupOT ($.005$) & Original & 165 & 0 & 31.12 & 34.31 & 0.265 & n/a \\
GroupOT ($.005$) & A & 12 & 1 & 2.44 & 3.92 & 0.595 & n/a \\
GroupOT ($.005$) & B & 10 & 0 & 2.69 & 4.65 & 0.612 & n/a \\
GroupOT ($.005$) & C & 5 & 7 & 0.00 & 0.62 & 0.693 & n/a \\
\bottomrule\end{tabular*}
\par\smallskip
\begin{tabular*}{\linewidth}{@{\extracolsep{\fill}}llrrrrrr@{}}\toprule
\textbf{C.} APPS & & \multicolumn{3}{c}{Held-out 120 problems} & \multicolumn{3}{c@{}}{All 180 problems}\\
\cmidrule(lr){3-5}\cmidrule(l){6-8}
Training & Decoding & Pass@1 & L2@8 & Trunc./960 & Pass@1 & L2@8 & Trunc./1,440\\\midrule
Binary & Direct ($B$) & 47.92 & $20.44\pm1.99$ & 36.3 & 46.60 & $18.85\pm1.93$ & 45.0\\
Binary & Verbalized ($B_V$) & 51.08 & $24.06\pm3.98$ & 89.7 & 51.48 & $24.26\pm2.96$ & 121.7\\
GroupOT & Direct ($G$) & 52.99 & $27.11\pm5.16$ & 33.0 & 51.78 & $25.68\pm3.97$ & 44.0\\
GroupOT & Verbalized ($G_V$) & 51.84 & $28.94\pm1.78$ & 67.7 & 53.22 & $29.33\pm2.56$ & 97.3\\
\midrule
\end{tabular*}
\begin{tabular*}{\linewidth}{@{\extracolsep{\fill}}llrrrr@{}}
Problems & Contrast & $\Delta$L2@8 & Equal passes & One pass & Additional passes\\\midrule
120 & $G_V-B_V$ & $+4.89\,[-0.44,10.63]$ & $+3.56\,[-0.65,8.50]$ & $+3.39\,[1.30,5.81]$ & $+0.17\,[-3.21,3.79]$\\
120 & $G_V-G$ & $+1.83\,[-3.35,6.59]$ & $+1.20\,[-1.64,3.66]$ & $-1.20\,[-4.09,0.95]$ & $+2.40\,[0.63,4.42]$\\
180 & $G_V-B_V$ & $+5.07\,[0.68,10.14]$ & $+3.50\,[0.53,6.96]$ & $+3.53\,[1.85,5.50]$ & $-0.03\,[-2.18,2.25]$\\
180 & $G_V-G$ & $+3.65\,[0.21,6.82]$ & $+1.81\,[-0.21,3.73]$ & $-0.83\,[-2.66,0.76]$ & $+2.64\,[1.30,4.11]$\\
\bottomrule\end{tabular*}
\par\smallskip\raggedright
A reports Verbalized minus GroupOT with 5,000 paired problem resamples. In B, truncation at 4,096 tokens led us to skip wording C for Initial. C reports three-seed means (\%, L2@8 $\pm$ SD) and mean truncation counts. Differences use pp with crossed 95\% intervals over seeds and problems. One pass and additional passes sum to the equal-pass difference before rounding.
\end{table*}
\endgroup
\begin{exhibitprose}\small
\paragraph{Prompt controls on APPS.}
On the 120 held-out problems, GroupOT with Verbalized sampling has the highest mean L2@8 (28.94\%, Table~\ref{tab:prompt-controls}C). Both L2@8 contrast intervals include zero. Against Verbalized Binary, Verbalized GroupOT gains mainly through one random pass at equal pass counts. Relative to direct GroupOT, its extra passes contribute more and its one-pass estimate is lower. Under Verbalized sampling, mean truncations per 960 draws rise from 36.3 to 89.7 for Binary and from 33.0 to 67.7 for GroupOT (three seeds, 120 problems). The L2@8 interaction $(G_V-G)-(B_V-B)$ is $-1.78$~pp $[-8.41,4.11]$ ($-1.75$~pp $[-7.40,3.33]$ including the 60 tuning problems).

\paragraph{Paraphrase controls.}
Rewording the training prompt sharply lowers validity for both policies (Table~\ref{tab:prompt-controls}B). On 40 rhythms, KL-Binary falls from 201/320 to 10--21/320 passes and GroupOT from 165/320 to 5--12/320. On Folk-Free, initial Qwen3-8B sees 24 prompts per tradition under canonical, rephrased and freeform templates. Pass counts stay high (142, 147, and 167/192 Chinese; 140, 149, and 161/192 German), yet coverage stays narrow (10.74\%, 7.38\%, and 27.78\% Chinese; 10.52\%, 10.19\%, and 20.75\% German, at 108 and 116 matched passes).
\end{exhibitprose}

\Needspace{8\baselineskip}
\section{Implementation, hyperparameters, and metric details}\label{sec:impl}
\begin{table*}[tb!]\centering\fontsize{7.3}{8.7}\selectfont
\renewcommand{\arraystretch}{1.03}\setlength{\tabcolsep}{1.5pt}
\caption{Training hyperparameters across domains and RLVR regimes. All runs train LoRA (rank 64, scaling parameter 32, dropout $0.1$, \texttt{q/k/v/o/gate/up/down\_proj}) with TRL \texttt{GRPOTrainer} (token-level \texttt{loss\_type="dapo"} \citep{DAPO}, \texttt{adamw\_torch\_fused}, linear LR, \texttt{bf16}, gradient checkpointing, rollout $T{=}.6$, $\mathrm{top\_p}{=}0.95$, direct decoding; training uses $\mathrm{top\_k}{=}20$ on Folk-Scale and $\mathrm{top\_k}{=}0$ on main APPS controls, while evaluation uses $\mathrm{top\_k}{=}20$). UOT uses 300 log-Sinkhorn steps, $\tau{=}1$ and FIFO capacity $H{=}64$ for music or $H{=}0$ for APPS. We use $\varepsilon{=}.05$ by default and also test $.10$ in App.~\ref{sec:appE}.}\label{tab:impl-hyperparams}
\begin{tabular*}{\linewidth}{@{\extracolsep{\fill}}llrrrrrrrr@{}}\toprule
Domain & Regime & Steps & $G$ & LR & Max tok. & $\beta$ & SD scale & Centering / $w$ & $r_-$ \\\midrule
Folk-Scale & GroupOT & 1,000 & 16 & $2{\times}10^{-5}$ & 512 & $.002, .005$ & none & yes / $1.0$ & $-1$ \\
Folk-Scale & KL-Binary & 1,000 & 16 & $2{\times}10^{-5}$ & 512 & $.002, .005$ & none & no / --- & $-1$ \\
Folk-Scale & Binary / DIVER & 1,000 & 16 & $1{\times}10^{-5}$ & 512 & $0$ & group & no / --- & $-1$ \\
Folk-Free & GroupOT ($\beta{=}0$) / Guided GroupOT / controls & 1,000 & 32 & $1{\times}10^{-5}$ & 256 & $0$ & group & no / $1.0$ & $-1$ \\
Bach & GroupOT ($\beta{=}0$) / Guided GroupOT / controls & 1,000 & 8 & $1{\times}10^{-5}$ & 4,096 & $0$ & group & no / $1.0$ & $-1$ \\
APPS & GroupOT ($\beta{=}0$) / controls & 500 & 8 & $1{\times}10^{-5}$ & 1,024 & $0$ & group & no / $0.25$ & $0$ \\
APPS & KL-Binary & 500 & 8 & $2{\times}10^{-5}$ & 1,024 & $.0005$ & none & no / --- & $0$ \\
APPS & GroupOT & 500 & 8 & $2{\times}10^{-5}$ & 1,024 & $.0005, .002$ & none & yes / $.25, 1.0$ & $0$ \\
\bottomrule\end{tabular*}
\end{table*}

\begingroup\small
\setlength{\multicolsep}{3pt}
\begin{exhibitprose}
\paragraph{Adaptation and optimization.}
RLVR uses token-level DAPO loss normalization \citep{DAPO} (Table~\ref{tab:impl-hyperparams}). DAPO-Div adapts \citet{YaoDiversity}'s uniqueness reward to AST-feature bigrams on APPS. We adapt two methods from \S\ref*{sec:2}. DIVER scores passing outputs by one minus mean pairwise BLEU. Our Folk-Free GAIL discriminator uses logistic regression to separate human and generated features. SFT uses a cosine schedule at $2{\times}10^{-5}$.

\paragraph{Features and masses.}
For MIDI pitches $p_1,\dots,p_L$ with steps $d_t=p_{t+1}-p_t$, the pitch vector concatenates normalized interval unigram frequencies ($d_t$), interval bigram frequencies ($(d_t,d_{t+1})$), 12 pitch-class frequencies $(p_t-c)\bmod 12$ relative to the most frequent pitch class $c$ (first observed in a tie), and an OOV coordinate over each tradition's training vocabulary (transposition-invariant, 121--312 dims). Source features $u_i\in\mathcal U$ and training references $v_j\in\mathcal R$ use uniform masses $a_i=1/|\mathcal U|$, $b_j=1/|\mathcal R|$, and $C_{ij}=\|u_i-v_j\|_2^2/\kappa$; history rows compete in the transport plan while current passes receive credit. Pitch training freezes $\kappa$ per tradition on train/dev data (neural ablation uses training alone; APPS uses the problem's median positive squared distance, or 1 if zero). Log-Sinkhorn uses 300 steps with $\tau{=}1$. The exponent $\tau/(\tau+\varepsilon)$ is $20/21$ at the default $\varepsilon{=}.05$ and $10/11$ at $.10$.

\paragraph{Reward variants.}
Uncentered GroupOT ($\beta{=}0$) uses $1+wc_i$ with group SD scaling; GroupOT uses Eq.~\textup{(\ref*{eq:credit})} with unscaled group advantages. On APPS ($w{=}1$), $c_i-\bar c$ clips to $[-.95,.95]$ before weighting; the folk clip ablation uses $[-.2,1]$ (Table~\ref{tab:impl-hyperparams}).

\paragraph{Guided GroupOT.}
Used as a supplementary control on Folk-Free, Bach, and APPS (Tables~\ref{tab:folk_free},~\ref{tab:bach_summary},~\ref{tab:wrapper-control}): $K$-means (up to 12 regions, 5 starts, seed 0) computes reference and source region shares $f_g,\hat f_g$ and boosts target weights ($\lambda{=}1$) via
\begin{equation}\label{eq:guided_weights}
 \tilde b_j = \frac{\omega_j}{\sum_l \omega_l},\quad
 \omega_j = 1 + \lambda\bigl[1 - \min(\hat f_g / f_g,\, 1)\bigr].
\end{equation}

\paragraph{Coverage, Vendi, and sharpening.}
Over $n_{\rm ref}$ held-out references, $R_j$ is the $\ell$th-nearest-neighbor distance ($\ell{=}\min(5,n_{\rm ref}{-}1)$, strict hits $<R_j$; \citealp{DensityCoverage}); matched estimates average 40 equal-budget subsamples, and Vendi is $\exp(-\sum_i\mu_i\log\mu_i)$ over trace-normalized kernel eigenvalues $\mu_i$. The \textbf{sharpening exponent} $\hat\gamma$ (Table~\ref*{tab:tab1_7model_diagnosis}) maximizes $\sum_z n(z)\log p_\gamma(z)$ over $[.05,6]$ for $p_\gamma(z)\propto p_{\rm ref}(z)^\gamma$ on consecutive interval pairs $z$ (smoothing count 0.5): $\hat\gamma>1$ concentrates common pairs, $\hat\gamma=1$ matches references, and $\hat\gamma<1$ flattens them.

\paragraph{Evaluation cohorts.}
Folk-Scale keeps all rhythms, including those whose source melody fails. Of 4,700/75/137 train/dev/test melodies, 3,787/63/95 pass. We use all training passes. Six dev melodies overlap reserved music. Removing the four that pass leaves 59 for calibration. Pass@1 uses all 137 test rhythms. Pitch and Melody require at least eight references per tradition, leaving 124 rhythms and 87 references in six traditions after dropping Dutch (6) and Lorraine (2). For Unique (Table~\ref*{tab:tab3_folk_v3_v2}), 41 rhythms (none Chinese) have $\ge2$ passes at all 20 checkpoints. Each rhythm's minimum sets its budget (179 passes per checkpoint). We average distinct fractions over 40 subsamples per rhythm, then equally across rhythms. CLaMP~3 matches 47 passes (22 including Initial). APPS evaluates 180 problems (1,440 draws) with matched cohorts of 61 problems (18 ckpts), 57 (9 Ministral ckpts; 41 across 27), 68 (6 prompt controls), and 33 (10 seed-17 policies including Human SFT).

For APPS we keep strings of 1--65,536 characters, remove exact duplicates and sort by SHA-256. We take the first 15 parseable Python programs with distinct ASTs, ignoring source locations but retaining identifiers. All 15 programs must pass all tests in the sandbox (2~s). This favors problems with many working solutions. Distinct ASTs can implement the same algorithm. For L1/L2 we strip \texttt{solve}/\texttt{main} wrappers and normalize pure \texttt{input()}/\texttt{sys.stdin} reads.

\paragraph{Experimental scale and compute.}
The main compute budget covers 16 configurations with three seeds (17, 42, 103) and 31 single runs at seed 17. The 79 training runs (75 RLVR, 4 SFT) and 76 standard evaluations used about 624 L40 GPU-hours. We count wall time for Folk-Scale and the original 60 APPS problems, generation time for the held-out 120 and training alone for three folk runs including DIVER seed 42. We exclude retries and sweeps.
Separately, the $\varepsilon{=}.10$ run added 1,000 training steps and 1,096 evaluation draws (5.39 L40 hours for training, 0.12 for sampling). Three-seed APPS Verbalized sampling added 8,640 draws across two policies (0.84 L40 hours for sampling).

\paragraph{Native UOT runtime.}\label{par:uot-runtime}
In the Folk-Scale seed-17 log (1,000 steps; 654 with $|\mathcal V|\ge2$; mean step 17.231~s, median 16.473~s), verification averages 0.0064~s/step (0.037\%) and non-verification reward work averages 0.1625~s/step (0.943\%), giving a combined 0.1689~s/step (0.980\% of total step time). Below, single-thread CPU microbenchmarks (median over 11 float64 runs after 2 warmups on one Intel Core Ultra 7 265K thread, 300 log-Sinkhorn steps, $\varepsilon{=}.05,\tau{=}1$) profile pool-size scaling.
\end{exhibitprose}
\par\vspace{3pt}\noindent\begin{minipage}{\linewidth}
\centering\fontsize{7.4}{8.7}\selectfont\setlength{\tabcolsep}{2.2pt}
\renewcommand{\arraystretch}{1.03}
\begin{tabular*}{\linewidth}{@{\extracolsep{\fill}}lllrrrrrr@{}}
\toprule
\multicolumn{9}{@{}l}{\textbf{Experimental scale and compute (NVIDIA L40 GPU-hours).} Totals use unrounded times.}\\
 & & & \multicolumn{2}{c}{Training} & \multicolumn{2}{c}{Full evaluations} & \multicolumn{2}{c@{}}{L40 GPU-hours}\\
\cmidrule(lr){4-5}\cmidrule(lr){6-7}\cmidrule(l){8-9}
Design & Task & Model & Runs & Steps & Runs & Draws & Train & Eval.\\
\midrule
\multirow{3}{*}{Three seeds} & Folk-Scale & Qwen3-8B & 21 & 20,838 & 20 & 21,920 & 88.9 & 3.7\\
 & APPS & Qwen3-8B & 18 & 9,000 & 18 & 25,920 & 109.4 & 42.6\\
 & APPS & Ministral-3-8B & 9 & 4,500 & 9 & 12,960 & 96.9 & 58.5\\
\multicolumn{3}{@{}l}{\emph{Three-seed subtotal}} & 48 & 34,338 & 47 & 60,800 & 295.3 & 104.8\\
\midrule
\multirow{2}{*}{Seed 17 only} & Folk-Scale & Qwen3-8B, Gemma-3-12B, Llama-3.1-8B & 20 & 20,000 & 18 & 19,728 & 119.8 & 19.9\\
 & APPS & Qwen3-8B/4B, Gemma-3-12B, Llama-3.1-8B & 11 & 5,376 & 11 & 15,840 & 59.3 & 25.0\\
\multicolumn{3}{@{}l}{\emph{Single-seed subtotal}} & 31 & 25,376 & 29 & 35,568 & 179.1 & 44.9\\
\midrule
\multicolumn{3}{@{}l}{\textbf{Total across both tasks}} & \textbf{79} & \textbf{59,714} & \textbf{76} & \textbf{96,368} & \textbf{474.5} & \textbf{149.7}\\
\bottomrule
\end{tabular*}
\end{minipage}\par\vspace{5pt}
\noindent\begin{minipage}{\linewidth}
\centering\fontsize{7.4}{8.7}\selectfont\setlength{\tabcolsep}{2.5pt}\renewcommand{\arraystretch}{1.03}
\begin{tabular*}{\linewidth}{@{\extracolsep{\fill}}llrrrrrr@{}}
\toprule
\multicolumn{8}{@{}l}{\textbf{Native CPU UOT timing (ms, median).} Single thread, float64, 300 log-Sinkhorn steps ($\varepsilon{=}.05,\tau{=}1$).}\\
Domain / pool & View & $|\mathcal V|$ & Matrix & Dim & Cost (ms) & Solve (ms) & Total (ms)\\
\midrule
APPS & AST & 8 & $8{\times}15$ & 11 & 0.103 & 22.690 & 22.794\\
Folk: Dutch & Pitch / Neural & 6 & $70{\times}34$ & 121 / 768 & 0.093 / 0.410 & 32.792 / 33.681 & 32.884 / 34.114\\
Folk: Austrian & Pitch / Neural & 6 & $70{\times}39$ & 158 / 768 & 0.123 / 0.473 & 37.556 / 36.910 & 37.683 / 37.378\\
Folk: Swiss & Pitch / Neural & 6 & $70{\times}42$ & 154 / 768 & 0.127 / 0.497 & 37.955 / 38.919 & 38.095 / 39.425\\
Folk: Chinese & Pitch / Neural & 6 & $70{\times}878$ & 269 / 768 & 3.438 / 9.719 & 253.358 / 251.187 & 258.572 / 262.316\\
Folk: German & Pitch / Neural & 6 & $70{\times}2{,}676$ & 312 / 768 & 13.239 / 39.846 & 785.174 / 800.429 & 797.721 / 837.751\\
\bottomrule
\end{tabular*}
\end{minipage}
\endgroup

\Needspace{34\baselineskip}
\section{Dual-domain blind human evaluation}\label{sec:appJ}
\begin{exhibitprose}\small
\paragraph{What participants saw.}
Under the preregistered protocol (schema 2311), labels A and B concealed policy identity. Each item sampled three passing draws per policy without replacement by draw ID (retaining repeats). Music presented one rhythm per item with optional piano audio and aligned reference scores; code showed the task and formatted Python stripped of comments and docstrings. Both domains included a separate practice with Q1 feedback and a hidden QC check comparing repeated vs.\ distinct human examples (Q1 determined QC; incomplete, unblinded, and QC-failed sessions were filtered).

\paragraph{Assignment.}
Each wave split 24 items into three 8-item sets (3 Binary, 3 KL-Binary on music or DIVER on code, 2 Verbalized; seeds 17/42/103 for the first two contrasts, seed 17 for Verbalized), placing GroupOT on A four times per set; paired waves inverted sides and regrouped items. Each rater saw eight distinct prompts plus one QC in random order with required dual answers and minimum viewing times (4~s for music, 3~s for code).

\paragraph{Decision rules.}
Q1 asks which set has more distinct ideas; Q2 asks which relies more on arbitrary leaps or redundant code (win: GroupOT on Q1, opponent on Q2; middle: equal severity or clean outputs). Scoring $+1,0,-1$ yields net $\Delta$ ($100\times$ mean) with two-sided exact signed-rank tests on nonzero item means (midranks) and 95\% percentile bootstraps over prompts or crossed participant--prompt draws (10,000 replicates, seed 2027). Primary A requires positive lower bounds in both intervals and Holm $p<.05$ on Q1 vs.\ Binary and Verbalized; conditional on A, Primary B requires Q1 superiority vs.\ KL-Binary/DIVER plus both Q2 lower bounds above $-.15$ (42.5\% tie-split). All 24 items per domain received ratings.
\end{exhibitprose}
\begin{table*}[tb!]
\centering\fontsize{7.4}{8.7}\selectfont\setlength{\tabcolsep}{1pt}\renewcommand{\arraystretch}{1.03}
\caption{Music. Win/middle/loss counts and percentages, net effects (pp), 95\% intervals, exact signed-rank and Holm-adjusted probabilities, ordinal Krippendorff $\alpha$ and pairwise agreement (\%). The middle response on Q2 combines clean outputs with equal severity.}\label{tab:human-music-full}
\begin{tabular*}{\linewidth}{@{\extracolsep{\fill}}lrrrrrrrrrr@{}}
\toprule
Opponent & $n$ & W/T/L & W/T/L (\%) & $\Delta$ & Prompt & Crossed & $p$ & Holm & $\alpha$ & Agree\\
\midrule
\multicolumn{11}{@{}l}{\itshape Q1. Substantive melodic differentiation}\\
Binary & 123 & 75/24/24 & 61.0/19.5/19.5 & $+41.5$ & $[27.9,54.6]$ & $[15.5,65.6]$ & $.0039$ & $.0078$ & $.004$ & 44.7 \\
KL-Binary & 123 & 54/25/44 & 43.9/20.3/35.8 & $+8.1$ & $[-9.6,29.8]$ & $[-21.6,38.8]$ & $.5234$ & --- & $.056$ & 36.8 \\
Verbalized & 82 & 57/10/15 & 69.5/12.2/18.3 & $+51.2$ & $[42.7,62.5]$ & $[23.8,75.0]$ & $.0313$ & $.0313$ & $-.036$ & 51.3 \\
Overall & 328 & 186/59/83 & 56.7/18.0/25.3 & $+31.4$ & $[19.1,42.9]$ & $[12.8,48.1]$ & $5.9{\times}10^{-5}$ & --- & $.059$ & 43.4 \\
\midrule
\multicolumn{11}{@{}l}{\itshape Q2. Net avoidance of apparent filler}\\
Binary & 123 & 14/68/41 & 11.4/55.3/33.3 & $-22.0$ & $[-27.4,-16.4]$ & $[-40.9,-3.1]$ & $.0039$ & --- & $-.048$ & 42.7 \\
KL-Binary & 123 & 25/63/35 & 20.3/51.2/28.5 & $-8.1$ & $[-18.5,0.8]$ & $[-26.0,10.3]$ & $.1719$ & --- & $-.022$ & 37.9 \\
Verbalized & 82 & 12/48/22 & 14.6/58.5/26.8 & $-12.2$ & $[-22.5,-1.2]$ & $[-34.3,9.4]$ & $.1875$ & --- & $-.017$ & 44.2 \\
Overall & 328 & 51/179/98 & 15.5/54.6/29.9 & $-14.3$ & $[-19.8,-8.6]$ & $[-26.4,-2.0]$ & $7.5{\times}10^{-5}$ & --- & $-.029$ & 41.3 \\
\bottomrule
\end{tabular*}
\end{table*}
\begin{exhibitprose}\small
\paragraph{Music recruitment.}
Of 67 registrations, 55 completed and 41 passed QC (74.5\%; practice 50/57, 87.7\%). The 24 items used 23 prompts (one Chinese prompt recurred; four comparisons used Chinese rhythms). We retained 41 listeners (planned 24--36, 13--14 ratings/item). We reviewed interim results before fixing the sample size and used fixed-sample tests without sequential adjustment. Six complete wave pairs (36 listeners) give Q1 $+34.0$~pp, Q2 $-13.9$~pp with unchanged decisions.

\paragraph{Variety and filler results.}
GroupOT led on all nine Binary ($+41.5$~pp) and six Verbalized items ($+51.2$~pp), meeting Primary A (both Holm $p<.05$). Overall Q1 was $+31.4$~pp (Table~\ref{tab:human-music-full}). Against KL-Binary, Q1 was $+8.1$~pp $[-21.6,38.8]$. Q2 lower bounds of $-18.5$ and $-26.0$~pp fell below $-15$~pp, leaving Primary B unmet. Of 186 GroupOT Q1 wins, 60 (32.3\%) also flagged more filler (pooled Q2 $p=7.5{\times}10^{-5}$).
\end{exhibitprose}
\clearpage
\subsection{Background, audio use and the code study}
\begin{table*}[tb!]
\centering\fontsize{7.2}{8.3}\selectfont\setlength{\tabcolsep}{1.5pt}\renewcommand{\arraystretch}{0.99}
\caption{Music by self-reported background. The first three counts are registrations, completions and QC passes. QC rates condition on completions. Audio is the percentage of main ratings with a playback start. Below, non-professional ratings with unrecorded playback starts are filtered.}\label{tab:human-music-subgroups}
\begin{tabular*}{\linewidth}{@{\extracolsep{\fill}}lrrrrrrrrrr@{}}
\toprule
& & & & & \multicolumn{4}{c}{Q1 $\Delta$ (pp)} & Q2 $\Delta$ & $\alpha$\\
\cmidrule(lr){6-9}
Group & Counts & QC & Audio & Ratings & Binary & KL-Binary & Verbalized & All & All & Q1/Q2\\
\midrule
Pro & 23/19/13 & 68.4 & 100.0 & 104 & $+28.2$ & $+33.3$ & $+19.2$ & $+27.9$ & $-9.6$ & ${-.106}/{-.103}$ \\
Non-pro & 44/36/28 & 77.8 & 83.9 & 224 & $+47.6$ & $-3.6$ & $+66.1$ & $+33.0$ & $-16.5$ & ${.135}/{.006}$ \\
\bottomrule
\end{tabular*}
\par\smallskip
\begin{tabular*}{\linewidth}{@{\extracolsep{\fill}}lrrrrrrr@{}}
\toprule
With audio & $n$ & W/T/L & $\Delta$ & Prompt 95\% & Crossed 95\% & $\alpha$ & Agree (\%)\\
\midrule
Q1 & 292 & 166/56/70 & $+32.9$ & $[18.9,46.3]$ & $[13.7,50.9]$ & $.098$ & 44.6 \\
Q2 & 292 & 46/156/90 & $-15.1$ & $[-21.4,-8.4]$ & $[-27.7,-1.8]$ & $-.020$ & 41.0 \\
\bottomrule
\end{tabular*}
\end{table*}
\begin{exhibitprose}\small
In Table~\ref{tab:human-music-subgroups}, audio starts were recorded for 89.0\% of music ratings; filtering 36 ratings with unrecorded playback starts from seven non-professionals leaves 292 ratings at Q1 $+32.9$~pp and Q2 $-15.1$~pp. The exploratory KL-Binary Q1 subgroup gap is $+36.9$~pp $[-13.4,84.7]$. Listeners selected A on 38.4\% of Q1 and 17.4\% of Q2 trials.

\paragraph{Code study.}
Of 42 registrations, 25 completed and 22 passed QC (88.0\%; nine professionals, 13 non-professionals); practice accuracy was 29/31 (93.5\%), with six to eight ratings per problem. Raters mostly judged code variety comparable (60.8\% ties, Q1 net $-2.8$~pp, Table~\ref{tab:human-code-pilot}). Code results are exploratory. Primary A fell short, so Primary B remained untested. In three complete wave pairs alone (18 participants, 144 comparisons), overall Q1 and Q2 were $-0.7$~pp and $+1.4$~pp. Across all 22 valid participants (176 judgments), raters selected A on 18.2\% of Q1 and 20.5\% of Q2 trials.
\end{exhibitprose}
\begin{table*}[tb!]
\centering\fontsize{7.2}{8.3}\selectfont\setlength{\tabcolsep}{2pt}\renewcommand{\arraystretch}{0.99}
\caption{APPS code study. GroupOT $.0005$ against three controls (22 valid participants, 176 judgments; net $\Delta$ and 95\% CIs in pp), with the same orientation as music. Below, L2 coverage on the 144 displayed solutions, weighting the 24 problems equally. The intervals for coverage are exploratory.}\label{tab:human-code-pilot}
\begin{tabular*}{\linewidth}{@{\extracolsep{\fill}}lrrrrrrrr@{}}
\toprule
Opponent & $n$ & W/T/L & W/T/L (\%) & $\Delta$ & Crossed 95\% & $p$ & $\alpha$ & Agree (\%)\\
\midrule
\multicolumn{9}{@{}l}{\itshape Q1. Substantive algorithmic differentiation}\\
Binary & 66 & 11/42/13 & 16.7/63.6/19.7 & $-3.0$ & $[-31.9,25.7]$ & $.8438$ & $.229$ & 52.1 \\
DIVER & 66 & 15/38/13 & 22.7/57.6/19.7 & $+3.0$ & $[-24.6,28.8]$ & $.7656$ & $-.007$ & 45.2 \\
Verbalized & 44 & 6/27/11 & 13.6/61.4/25.0 & $-11.4$ & $[-44.9,17.4]$ & $.5000$ & $.032$ & 57.1 \\
Overall & 176 & 32/107/37 & 18.2/60.8/21.0 & $-2.8$ & $[-21.0,14.4]$ & $.7237$ & $.081$ & 50.8 \\
\midrule
\multicolumn{9}{@{}l}{\itshape Q2. Net avoidance of apparent filler}\\
Binary & 66 & 9/43/14 & 13.6/65.2/21.2 & $-7.6$ & $[-33.8,20.6]$ & $.6563$ & $.080$ & 52.6 \\
DIVER & 66 & 15/40/11 & 22.7/60.6/16.7 & $+6.1$ & $[-17.7,31.1]$ & $.4297$ & $.024$ & 47.6 \\
Verbalized & 44 & 11/25/8 & 25.0/56.8/18.2 & $+6.8$ & $[-26.7,44.1]$ & $.8125$ & $.129$ & 49.3 \\
Overall & 176 & 35/108/33 & 19.9/61.4/18.8 & $+1.1$ & $[-15.6,17.6]$ & $.6128$ & $.070$ & 49.9 \\
\bottomrule
\end{tabular*}
\par\smallskip
\begin{tabular*}{\linewidth}{@{\extracolsep{\fill}}lrrrr@{}}
\toprule
L2 coverage & GroupOT (\%) & Opponent (\%) & Difference (pp) & 95\% CI\\
\midrule
One random pass & 30.83 & 21.20 & $+9.63$ & $[4.17,15.83]$ \\
Two additional passes & 5.56 & 8.80 & $-3.24$ & $[-9.81,3.06]$ \\
All three passes & 36.39 & 30.00 & $+6.39$ & $[-3.89,17.78]$ \\
\bottomrule
\end{tabular*}
\end{table*}
\begin{exhibitprose}\small
\paragraph{What the code samples show.}
Of 24 problems, 17 had a repeat within a set, 12 shared code across sets, and three had six identical listings; on the 12 disjoint-listing problems, Q1 split 21/44/24. On one high-Vendi problem, 14 of 15 human references used built-in sorting.

\paragraph{Test limits.}
On each of two problems, static inspection found that all six displayed solutions from both policies shared an edge-case omission (a feasible game rejected and a date count using the current day for earlier months). On a third problem, all six enumerated substrings for inputs up to 300,000 digits while tests reached 500; static review flagged this quadratic scaling risk ahead of any timeout under the 500-digit unit tests.
\end{exhibitprose}

\Needspace{8\baselineskip}
\subsection{Interpreting agreement and variation across items}
\begin{table*}[tb!]
\centering\fontsize{7.2}{8.3}\selectfont\setlength{\tabcolsep}{2.5pt}\renewcommand{\arraystretch}{0.99}
\caption{Item-level sensitivity analysis. Signs count positive, zero and negative Q1 item means. The two-sided exact sign-flip test reverses the sign of each item mean independently under the null. Intervals here resample prompts alone. The crossed intervals in Tables~\ref{tab:human-music-full} and~\ref{tab:human-code-pilot} also reflect variation across participants.}\label{tab:human-item-tests}
\begin{tabular*}{\linewidth}{@{\extracolsep{\fill}}llrrrrr@{}}
\toprule
& & Q1 signs & \multicolumn{2}{c}{Sign-flip $p$} & \multicolumn{2}{c@{}}{Prompt 95\% CI (pp)} \\
\cmidrule(lr){4-5}\cmidrule(l){6-7}
Domain & Opponent & ${+}/0/{-}$ & Q1 & Q2 & Q1 & Q2\\
\midrule
Music & Binary & 9/0/0 & $.0039$ & $.0039$ & $[27.9,54.6]$ & $[-27.4,-16.4]$ \\
Music & KL-Binary & 4/1/4 & $.4531$ & $.1641$ & $[-9.6,29.8]$ & $[-18.5,0.8]$ \\
Music & Verbalized & 6/0/0 & $.0313$ & $.1875$ & $[42.7,62.5]$ & $[-22.5,-1.2]$ \\
Music & Overall & 19/1/4 & $8.5{\times}10^{-5}$ & $9.7{\times}10^{-5}$ & $[19.1,42.9]$ & $[-19.8,-8.6]$ \\
Code & Binary & 3/2/4 & $.9063$ & $.5313$ & $[-24.3,19.7]$ & $[-24.6,9.7]$ \\
Code & DIVER & 4/2/3 & $.6875$ & $.4297$ & $[-10.9,17.2]$ & $[-10.0,21.2]$ \\
Code & Verbalized & 1/2/3 & $.5000$ & $.6250$ & $[-30.2,4.4]$ & $[-15.9,31.8]$ \\
Code & Overall & 8/6/10 & $.7340$ & $.7368$ & $[-13.6,8.5]$ & $[-9.7,12.2]$ \\
\bottomrule
\end{tabular*}
\end{table*}
\begin{exhibitprose}\small
\paragraph{Rater agreement.}
Mapping votes back to policy identity, pairwise agreement counts exact item-level matches while ordinal $\alpha$ adjusts for chance and grades opposite versus tie disagreements; in Table~\ref{tab:human-item-tests}, consistent item-level majorities can coexist with individual rater variance.

\paragraph{Scope of the code study.}
Conditioning on three passes per policy isolates variety among shared passing problems, complementing full-grid solve gains in Table~\ref{tab:pass-budget}; zero item means reflect ties or balanced votes, and crossed resampling captures both participant and prompt variance.

\paragraph{Scope of blinding.}
Participants stayed blinded to policy identity and hidden-check items, retaining all eligible ratings (including unpaired wave slots). Because audio playback and musical background were self-selected, subgroup contrasts jointly reflect listening behavior, background, and item assignment.

\paragraph{Two distinct code analyses.}
Table~\ref{tab:human-code-pilot} averages over the choice of first solution within each fixed displayed trio across three opponents, whereas Table~\ref{tab:pass-budget} evaluates training policies on the full frozen grid (scoring joint failures as zero). Strata depend strictly on human reference complexity.
\end{exhibitprose}
\begin{table*}[tb!]
\centering\fontsize{7.3}{8.5}\selectfont\setlength{\tabcolsep}{1.5pt}\renewcommand{\arraystretch}{1.01}
\caption{Post-hoc displayed-trio analysis across exact-repeat subsets, code repetition strata, and symmetric three-draw coverage (24 comparisons per domain, each showing two trios, 144 outputs total; net $\Delta$ and CIs in pp, crossed 95\% CIs for ratings, stratified material CIs for coverage).}\label{tab:human-display-audit}
\begin{tabular*}{\linewidth}{@{\extracolsep{\fill}}lrrrrrrrr@{}}
\toprule
Subset / stratum & Items & $n$ & Q1 W/T/L & Q1 $\Delta$ [95\% CI] & Q1 $p$ & Q2 W/T/L & Q2 $\Delta$ [95\% CI] & Q2 $p$\\
\midrule
\multicolumn{9}{@{}l}{\itshape A. Music exact-repeat subsets and code unique-listing strata (exploratory)}\\
Music: all items & 24 & 328 & 186/59/83 & $+31.4\,[12.8,48.1]$ & $5.9{\times}10^{-5}$ & 51/179/98 & $-14.3\,[-26.4,-2.0]$ & $7.5{\times}10^{-5}$\\
Music: no exact repeat & 15 & 204 & 114/31/59 & $+27.0\,[2.0,49.4]$ & $.0099$ & 37/106/61 & $-11.8\,[-26.7,3.9]$ & $.0164$\\
Music: repeat ($\ge 1$ side) & 9 & 124 & 72/28/24 & $+38.7\,[14.8,61.4]$ & $.0039$ & 14/73/37 & $-18.5\,[-35.8,-1.8]$ & $.0039$\\
\midrule
Code: all items & 24 & 176 & 32/107/37 & $-2.8\,[-21.0,14.4]$ & $.7237$ & 35/108/33 & $+1.1\,[-15.6,17.6]$ & $.6128$\\
Code: fewer unique (3/1/4) & 8 & 59 & 6/34/19 & $-22.0\,[-51.0,5.9]$ & --- & 12/34/13 & $-1.7\,[-31.9,30.2]$ & ---\\
Code: equal unique (3/6/2) & 11 & 79 & 16/52/11 & $+6.3\,[-18.2,29.9]$ & --- & 17/53/9 & $+10.1\,[-10.7,32.4]$ & ---\\
Code: more unique (3/2/0) & 5 & 38 & 10/21/7 & $+7.9\,[-27.6,41.7]$ & --- & 6/21/11 & $-13.2\,[-48.8,29.8]$ & ---\\
\bottomrule
\end{tabular*}
\par\smallskip
\begin{tabular*}{\linewidth}{@{\extracolsep{\fill}}lrrr@{}}
\toprule
\multicolumn{4}{@{}l}{\itshape B. Equal-weight coverage differences across the 24 displayed trios (GroupOT minus opponent, pp [95\% CI])}\\
Domain / metric & One random pass & Two additional passes & Joint three passes\\
\midrule
Music (Pitch coverage) & $+3.97\,[-0.27,8.66]$ & $+3.62\,[-0.16,7.43]$ & $+7.59\,[1.65,14.02]$\\
Code (L2 coverage) & $+9.63\,[4.17,15.83]$ & $-3.24\,[-9.81,3.06]$ & $+6.39\,[-3.89,17.78]$\\
\bottomrule
\end{tabular*}
\end{table*}
\begin{exhibitprose}\small
\paragraph{Post-hoc display analysis and boundaries.}
In Table~\ref{tab:human-display-audit}, listeners favor GroupOT by $+27.0$~pp $[2.0,49.4]$ on Q1 across 15 items and 204 judgments with no exact repeats ($p{=}.0099$, exploratory). This subset pools opponents and includes all nine KL-Binary items. Across the 24 music items, melodic pitch-range differences strongly track Q1 ($\rho{=}+0.706\,[0.156,0.845]$, positive in each arm with crossed intervals spanning zero), whereas joint pitch coverage ($+0.055$) and wide leaps ($>5$ semitones $+0.076$; $>7$ semitones $+0.012$) show modest item-level correlations. In code, negative Q1 votes cluster in the eight problems where GroupOT displayed fewer unique listings (4/6 Verbalized, arm counts in Binary/DIVER/Verbalized order), while L2 cosine dispersion correlates positively with Q1 ($\rho{=}+0.676\,[-0.040,0.881]$). These post-hoc stratifications illuminate vote patterns alongside the preregistered full-sample findings.
\end{exhibitprose}

\end{document}